\documentclass[final,3p,times,twocolumn]{elsarticle}

\usepackage{packages}
\usepackage{natbib}
\biboptions{authoryear,round}

\title{Unsupervised Tissue Segmentation of Histopathological Whole Slide Images}

\begin{document}

\begin{frontmatter}

\author[label1,label2]{Daniel~Menges\corref{cor1}}

\cortext[cor1]{Corresponding author}

\author[label3]{Etienne~Gaucher}

\author[label4,label5]{Lars~Andreas~Akslen}

\author[label6,label7]{Hanne~Sorger}

\author[label3,label6]{Erik~Smistad}

\author[label1,label2]{Marit~Valla}

\affiliation[label1]{organization={Department of Clinical and Molecular Medicine, Norwegian University of Science and Technology (NTNU)}, 
city={Trondheim},
country={Norway}}

\affiliation[label2]{organization={Clinic of Laboratory Medicine, St. Olavs Hospital, Trondheim University Hospital},
city={Trondheim},
country={Norway}}

\affiliation[label3]{organization={Department of Health Research, SINTEF Digital}, 
city={Trondheim},
country={Norway}}

\affiliation[label4]{organization={Department of Clinical Medicine, Centre for Cancer Biomarkers CCBIO, University of Bergen},
city={Bergen},
country={Norway}}

\affiliation[label5]{organization={Department of Pathology, Haukeland University Hospital},
city={Bergen},
country={Norway}}

\affiliation[label6]{organization={Department of Circulation and Medical Imaging, Norwegian University of Science and Technology (NTNU)},
city={Trondheim},
country={Norway}}

\affiliation[label7]{organization={Clinic of Medicine, Levanger Hospital, Nord-Trøndelag Health Trust},
city={Levanger},
country={Norway}}

\begin{abstract}
Whole slide images (WSIs) provide highly detailed microscopic information but typically reach gigapixel resolution, requiring subdivision into smaller patches for downstream machine learning tasks. In practice, WSIs also contain extensive background regions
%, such as glass areas with no tissue, which have no diagnostic information,
and possibly artefacts arising from slide borders, dust, smearing, or sectioning and staining variability. Effective tissue segmentation is therefore a critical preprocessing step to remove non-informative regions, thereby reducing computational burden and improving the robustness of subsequent analyses. However, existing approaches often fail in low-contrast tissue areas, such as adipose breast tissue, where tissue appearance closely resembles background.
We present a robust, unsupervised tissue segmentation framework that requires no manual annotations and generalizes well across tissue types and staining methods. The method integrates principal component analysis (PCA), local Shannon entropy, multi-Otsu thresholding, and geodesic reconstruction. PCA is used to extract the dominant color correlations into a compact representation, while local entropy emphasizes textural heterogeneity and enhances weakly contrasted tissue regions, including adipose tissue. Multi-Otsu thresholding provides adaptive seed and support regions for geodesic reconstruction and morphological post-processing to produce coherent tissue masks. 
%Using a dataset of X WSIs, a qualitative and quantitative evaluation of the method demonstrates 
The proposed approach demonstrates robust performance across hematoxylin and eosin (H\&E)-stained and Ki-67-stained slides, the latter posing additional challenges due to reduced contrast. The results demonstrate strong generalization across staining protocols and tissue characteristics without reliance on annotated training data, achieving a Dice score of $0.989 \pm 0.009$, precision of $0.983 \pm 0.014$, and recall of $0.995 \pm 0.009$. Owing to its core components, PCA, Entropy, Multi-Otsu thresholding, and Geodesic reconstruction, we refer to the method as PEMOG.
%A runtime analysis using X WSIs demonstrated the efficiency of the method with a runtime of $X\pm X$ milliseconds using only the CPU.
\end{abstract}

\begin{keyword}
Tissue Segmentation, WSI, Unsupervised, PCA, Entropy, Multi-Otsu, Geodesic Reconstruction
\end{keyword}

\end{frontmatter}

\pagenumbering{arabic}

\section{Introduction}
Whole-slide imaging has become central to modern digital pathology by enabling high-resolution analysis across diverse histological stains and tissue types. In this context, thin tissue sections are placed on glass slides, processed through routine staining protocols, and digitally scanned for downstream analysis. 
Scanned at $40\times$ magnification, these whole-slide images (WSIs) can reach resolutions exceeding $200{,}000 \times 100{,}000$ pixels, amounting to over 50~GB of data and posing significant challenges for digital image analysis and storage.
Furthermore, these scans typically include substantial non-tissue background (e.g. glass regions), which increases storage demands for high-resolution images and may negatively affect runtime and performance of downstream analyses or machine learning tasks by processing irrelevant information. While some images of tissue are relatively easy to segment due to pronounced contrast differences between tissue and background, others such as breast cancer specimens often contain large amounts of adipose tissue, which exhibits brightness properties similar to the white glass background. Similarly, hematoxylin and eosin (H\&E) staining, which is used for routine histopathological diagnostics, typically produces strong staining and high contrast, whereas immunohistochemistry (IHC) staining, such as Ki-67, results in pale tissue resembling glass areas.
In addition, slide preparation procedures and scanner-dependent variability frequently introduce unwanted artefacts, such as uneven illumination, debris, and staining inhomogeneities. Summarized, these factors make it challenging to develop a robust algorithmic framework for reliable tissue segmentation across different organs, staining protocols, and imaging platforms.

Several deep learning (DL) image analysis pipelines rely on a tissue segmentation computed on a downsampled slide by applying Otsu thresholding to either the grayscale intensity or the saturation channel in HSV space to exclude glass background \citep{Khened2021agd, Marcolini2022hap, Munoz_Aguirre2020pah}. However, this simplified color-based prefiltering often rejects low-contrast structures such as adipose regions while retaining artefacts. 
%The tissue mask determines where patches are sampled and which pixels contribute to spatial features, thereby defining the data processed by downstream models. 
Since tumor can occur within adipose tissue \citep{Lee2021cso, Ueno2023tdi, Kim2017ees}, excluding these regions risks removing diagnostically relevant tumor information. 

Beyond simple global thresholding (e.g., Otsu on downsampled images), more advanced classical image-processing approaches have been proposed for higher-resolution tissue segmentation. For example, the method developed by \citet{Kleczek2020anm} combines color statistical analysis, CIELAB thresholding, and binary morphology to accurately segment sparsely cellular dermal regions and adipose tissue in H\&E-stained skin WSIs. However, the method remains explicitly designed to a single tissue type and staining protocol.
Similarly, an artefact-aware H\&E tissue segmentation method based on RGB manipulation and Otsu thresholding was proposed by \citet{Schreiber2024rar} to suppress pen marks and scanner noise. However, its reliance on color-based assumptions restricts applicability to H\&E slides and limits performance in low-contrast settings where tissue and artefacts exhibit similar chromatic properties. Furthermore, \citet{Song2023aae} introduced an unsupervised entropy-based tissue segmentation approach that computes local Shannon entropy on grayscale intensities to separate tissue from background. While demonstrating improvements over classical thresholding methods, the approach remains sensitive to staining heterogeneity and illumination artefacts, leading to oversegmentation of textured background artefacts and failures in low-contrast slides.

In comparison, there also exist supervised methods such as the one presented by \citet{Clark2023sot}, based on hand-crafted features and random forest classification, which performs well on selected data but is evaluated on only ten WSIs, five for training and five for testing, a strong limitation that is prone to overfitting and inadequate for demonstrating robustness or generalizability.
Since their feature design depends strongly on color and texture contrast, they do not address more difficult settings where these features are weakened, such as adipose tissue or WSIs with reduced stain contrast, leaving performance under real variability untested. 

In recent years, deep learning-based approaches, in particular convolutional neural networks (CNNs), have been explored for tissue segmentation in WSIs. A representative example is the resolution-agnostic convolutional neural network proposed by \citet{Bandi2019rat}, which achieved high segmentation accuracy across multiple resolutions and staining types, but relies on supervised training with carefully annotated datasets. Consequently, its generalizability beyond the distributions represented in the training data cannot be guaranteed. More specialized supervised approaches, such as U-Net-inspired CNNs for joint segmentation of tissue and pen markings, report further accuracy improvements but remain fundamentally constrained by annotation availability and quality and have so far been validated only on limited settings, such as H\&E-stained skin tissue \citep{Lucassen2024tcs}. In addition, reported errors in these methods still arise in adipose tissue regions and other underrepresented cases, highlighting persistent challenges in handling tissue and staining diversity. In general, supervised segmentation methods require large amounts of diverse training data to produce a model that generalizes well to any new data. 
%Obtaining such annotations is labor-intensive, costly, and difficult to scale, while the associated deep learning models introduce substantial computational demands typically requiring a graphic processing unit (GPU) for efficient computations. 

In this work, we propose an unsupervised tissue segmentation framework that enhances the entropy-based concept \citep{Song2023aae} by operating in a data-adaptive feature space derived from the first principal component (PC1) of the color distribution. Our method constructs a low-dimensional representation that captures the dominant variation between tissue and background. Local entropy is subsequently computed on the PC1 image to reveal structural complexity, followed by multi-Otsu thresholding and geodesic reconstruction to produce coherent tissue masks. The resulting unsupervised and mathematically transparent pipeline is fully explainable, does not require annotated data or a graphic processing unit (GPU) for efficient computation, and enables robust tissue segmentation across diverse staining conditions and specimen types.

\section{Datasets}
This study uses data from three sources. A project-specific, non-public clinical cohort, a large public repository of unannotated WSIs, and a manually annotated set of publicly available WSIs with pixel-level tissue annotations. These datasets enable evaluation of tissue segmentation capability across staining protocols, organs, and performance metrics.

\subsection{EMIT Data}
\label{subsec:data_emit}
The EMIT dataset, where EMIT stands for Establishment of Molecular Profiling for Individual Treatment decisions in early breast cancer, is derived from the Norwegian national EMIT trial (2018-2022), a prospective, multi-center study that investigates the clinical utility of molecular profiling to support individualized treatment decisions in patients with early-stage breast cancer \citep{Ohnstad2024iop}. 
For the present study, a subset of H\&E- and Ki-67-stained breast cancer slides from the EMIT study were scanned at 40$\times$ at Stavanger University Hospital using Leica Aperio GT 450 DX (Leica Biosystems, USA) and Hamamatsu NanoZoomer S60 (Hamamatsu Photonics, Japan) whole-slide scanners. These slides were derived from routine diagnostic and biomarker assessment workflows.
In total, 345 whole-slide images (WSIs) from 166 unique patients were available, and their tissue segmentation masks were qualitatively assessed independently by two pathologists and a data scientist. Of these, 175 WSIs are H\&E-stained and 170 WSIs are Ki-67-stained.

\subsection{Digital Slide Archive Data}
\label{subsec:data_digitalSlideArchive}
Additional unannotated WSIs (five in total) were obtained from publicly available collections from The Cancer Genome Atlas (TCGA), accessed via the Digital Slide Archive \citep{Gutman2017tds}.
Four WSIs, representing different organ types (brain, breast, kidney, and lung), were used for qualitative assessment of organ-specific tissue segmentation behavior. An additional breast cancer WSI\footnote{\scriptsize ID: TCGA-A1-A0SP-01Z-00-DX1.20D689C6-EFA5-4694-BE76-24475A89ACC0} was selected for robustness analysis under controlled photometric perturbations. This slide was chosen due to its open-source availability and the presence of adipose tissue, which provides a challenging and reproducible benchmark for evaluating segmentation stability in low-contrast settings.

\subsection{Annotated Dataset}
\label{subsec:data_annotated}
Quantitative evaluation was performed using a publicly available WSI dataset comprising H\&E-stained slides from multiple organs, including breast, colon, lung, ovary, pancreas, prostate, and uterus. 
The 21 WSIs used in this study were selected from multiple datasets hosted by The Cancer Imaging Archive (TCIA) \citep{Clark2013tci, FarahmandSaman2022hat,NationalCancerInstituteClinicalProteomicTumorAnalysisConsortiumCPTAC2020tcp,CancerMoonshotBiobank2022cmb,CancerMoonshotBiobank2022cmba,NationalCancerInstituteClinicalProteomicTumorAnalysisConsortiumCPTAC2020tcpa,NationalCancerInstituteClinicalProteomicTumorAnalysisConsortiumCPTAC2018tcp,CancerMoonshotBiobank2022cmbb,NationalCancerInstituteClinicalProteomicTumorAnalysisConsortiumCPTAC2019tcp}. The same pixel-level tissue annotations of these WSIs were used as in \citet{Hoibo2026dlb}, across different organs, image sizes, and magnifications.

We benchmark against a supervised deep learning-based tissue segmentation approach \citep{Hoibo2026dlb} as well as against the EntropyMasker proposed by \citet{Song2023aae}. In contrast to supervised approaches, the proposed method, PEMOG, does not require annotated training data and was applied directly to all WSIs without prior exposure. The annotated dataset was used exclusively for metric-based evaluation and benchmarking, enabling quantitative assessment of segmentation performance across diverse tissue morphologies.

\section{Methodology}

Considering an image being expressed by $\mathbf{I} \in \mathbb{N}^{m \times n \times 3}$ with $N = m\times n$ pixels. In this algorithmic pipeline, $\mathbf{I}$ corresponds to a selected magnification level of a WSI, which is stored as a multi-resolution pyramid. In this study, the tissue segmentation is mainly performed at the coarsest pyramid level (lowest magnification).
The stacked pixel vectors with three RGB channels are transformed to a matrix given by
\begin{equation}
\mathbf{X}=
\begin{bmatrix}
\mathbf{x}_1^\top \\
\vdots \\
\mathbf{x}_N^\top
\end{bmatrix}
\in \mathbb{R}^{N \times 3},
\ \
\bar{\mathbf{x}} = \frac{1}{N}\sum_{i=1}^{N} \mathbf{x}_i\in \mathbb{R}^{3},
\ \
\tilde{\mathbf{X}} = (\mathbf{X} - \mathbf{1}\,\bar{\mathbf{x}}^\top)\boldsymbol{\Sigma}^{-1},
\end{equation}
where $\bar{\mathbf{x}}$ denotes the channel-wise mean vector and $\boldsymbol{\Sigma} = \operatorname{diag}(\sigma_\text{R},\sigma_\text{G},\sigma_\text{B})$ contains the per-channel standard deviations, such that $\tilde{\mathbf{X}}$ represents the mean-centered and normalized (z-score normalized) data matrix.

% ----------------------------------------
\subsection{Photometric Transformations}
\label{subsec:robustification}

To increase robustness against scanner variation and stain intensity,
we optionally apply controlled photometric transformations to $\mathbf{I}$:
brightness scaling $b$, saturation scaling $s$, and gamma correction $\gamma$ \citep{Gonzalez2018dip}. For computation, RGB intensities are rescaled to $[0,1]$ and the transformed values are subsequently clipped to the valid image range.

The brightness is adjusted by multiplicative scaling
\begin{equation}
\mathcal{B}_b(\mathbf{I}) = b \cdot \mathbf{I},
\end{equation}
where the parameter $b$ controls the overall image brightness ($b>1$ increases brightness, $b<1$ decreases brightness).

Gamma correction is implemented as a pointwise power-law transformation
\begin{equation}
\mathcal{G}_\gamma(\mathbf{I}) = \mathbf{I}^{\gamma},
\end{equation}
where $\gamma$ controls the nonlinear remapping of intensities, with $\gamma>1$ compressing low-intensity values and $\gamma<1$ expanding them.

Saturation is adjusted by linearly interpolating between the RGB image $\mathbf{I}$ and its luminance component $L(\mathbf{I})$, thereby modulating chroma while preserving perceived brightness. The luminance is computed using perceptual weights defined in ITU-R BT.601 \citep{InternationalTelecommunicationUnion_RadiocommunicationSector2011rir}
\begin{align}
L(\mathbf{I})_{i,j} &= 0.299\,R + 0.587\,G + 0.114\,B.
\end{align}
Based on this luminance, saturation is scaled according to
\begin{align}
\mathcal{S}_s(\mathbf{I}) &= (1-s)\,L + s\,\mathbf{I},
\end{align}
where the parameter $s$ controls the degree of saturation, with $s=1$ leaving the image unchanged and $s=0$ yielding a grayscale image.

As a result, the composed operator is expressed by
\begin{equation}
\mathcal{P}_{b,s,\gamma} = \mathcal{G}_\gamma \circ \mathcal{S}_s \circ \mathcal{B}_b,
\end{equation}
where $\mathcal{P}_{b,s,\gamma}$ denotes the whole transformation, and the augmented image is given by
\begin{equation}
\mathbf{I}' = \mathcal{P}_{b,s,\gamma}(\mathbf{I}).
\end{equation}
If photometric transformations are disabled, then $\mathbf{I}' = \mathbf{I}$.
All subsequent steps operate on $\mathbf{I}'$.

% ----------------------------------------
\subsection{First Principal Component (PC1)}
Principal component analysis (PCA) linearly transforms the feature space into orthogonal components ranked by explained variance \citep{Jolliffe2016pca}. In WSIs, we assume that the first component primarily reflects the dominant color and brightness contrast and can therefore be used to approximate tissue-background separation by projecting the three-dimensional RGB space onto a single principal component.
For this purpose, we compute the reduced (computationally efficient) singular value decomposition (SVD) of $\tilde{\mathbf{X}}$, given by
\begin{equation}
\tilde{\mathbf{X}} = \mathbf{U}\,\boldsymbol{\Sigma}\,\mathbf{V}^\top,
\end{equation}
where $\mathbf{U} \in \mathbb{R}^{N\times 3}$ and $\mathbf{V} \in \mathbb{R}^{3\times 3}$ have orthonormal columns, and $\boldsymbol{\Sigma} \in \mathbb{R}^{3\times 3}$ is diagonal and contains the singular values.
Subsequently, the leading right singular vector defines the first principal component (PC1) direction, which leads to PC1 scores expressed by
\begin{equation}
\mathbf{s} = \tilde{\mathbf{X}}\, \mathbf{V}_{:,1} \in \mathbb{R}^{N}.
\end{equation}
Reshaping yields a PC1 image given by
\begin{equation}
\mathbf{S} \in \mathbb{R}^{m \times n}.
\end{equation}
Before use, $\mathbf{S}$ is normalized to $[0,1]$ using min-max normalization, given by
\begin{equation}                                  \mathbf{S} \leftarrow \frac{\mathbf{S} - S_{\min}}{S_{\max} - S_{\min}}, \label{eq:min_max_norm}
\end{equation}
where $S_{\min}$ and $S_{\max}$ denote the minimum and maximum of~$\mathbf{S}$.
An illustration of the PC1 for a WSI is shown in Fig.~\ref{fig:segmentation_pipeline}.

% ----------------------------------------
\subsection{Local Entropy of PC1}
Clustering on PC1 alone may fail to cleanly separate tissue from bright background, particularly in slides dominated by weakly textured adipose regions.
To emphasize texture, we compute entropy over local neighborhoods in the PC1 image $\mathbf{S}$.

For each pixel location in $\mathbf{S}$, let $\mathbf{W}(\mathbf{x})$ denote a disk neighborhood of radius $r_E$
and let $p_k(\mathbf{x})$ be the empirical probability mass function (obtained by binning the PC1 values
within $W(\mathbf{x})$).
The local Shannon entropy \citep{Shannon1948amt} is defined by
\begin{equation}
E(\mathbf{x})
=
-\sum_{k} p_k(\mathbf{x})\,\log p_k(\mathbf{x}),
\end{equation}
producing an entropy image
\begin{equation}
\mathbf{E} \in \mathbb{R}^{m \times n}.
\end{equation}
To ensure consistent scaling across slides, $\mathbf{E}$ is min-max normalized to $[0,1]$ using \eqref{eq:min_max_norm}, in the same manner as $\mathbf{S}$. This enhances the separation between textured tissue and smooth background as illustrated in Fig.~\ref{fig:segmentation_pipeline}.

% ----------------------------------------
\subsection{Multi-Otsu Thresholding}
The segmentation problem can be viewed as a three-class problem, with the background class expressing low entropy, the low-contrast tissue class expressing medium entropy, and the dominant cellular and stromal tissue class expressing high entropy values.
We use the intensity histogram of $\mathbf{E}$ to automatically determine
two thresholds for seed generation and region growth. The single-level thresholding method was originally proposed by \cite{Otsu1979ats} and later extended to multilevel thresholding by \cite{LiaoBingSong2001afa}.

Consider the histogram of $\mathbf{E}$ with $L$ bins, having normalized masses
$w_i$ and bin means $\mu_i$. For two binned thresholds $t_1 < t_2$, the class weights are
\begin{align}
\omega_0 &= \sum_{i=0}^{t_1} w_i, \\
\omega_1 &= \sum_{i=t_1+1}^{t_2} w_i, \\
\omega_2 &= \sum_{i=t_2+1}^{L-1} w_i ,
\end{align}
while the corresponding class means are
\begin{align}
\mu_0 &= \frac{1}{\omega_0}\sum_{i=0}^{t_1} w_i \mu_i, \\
\mu_1 &= \frac{1}{\omega_1}\sum_{i=t_1+1}^{t_2} w_i \mu_i, \\
\mu_2 &= \frac{1}{\omega_2}\sum_{i=t_2+1}^{L-1} w_i \mu_i .
\end{align}
With the global mean expressed as
\begin{equation}
\mu_T = \sum_{i=0}^{L-1} w_i \mu_i,
\end{equation}
the optimal thresholds are obtained by maximizing the between-class variance
\begin{equation}
\sigma_B^2(t_1,t_2)
=
\sum_{k=0}^{2} \omega_k\, (\mu_k - \mu_T)^2.
\end{equation}
The maximizing pair
\begin{equation}
(t_1^\star, t_2^\star)
=
\arg\max_{t_1 < t_2} \sigma_B^2(t_1,t_2)
\end{equation}
determines the corresponding intensity thresholds via
\begin{equation}
\tau_1 = b_{t_1^\star}, \qquad \tau_2 = b_{t_2^\star},
\end{equation}
where $b_i$ denotes the intensity represented by histogram bin $i$.
The entropy image is then partitioned into
\begin{equation}
\mathbf{M} = \mathbf{1}\{\mathbf{E} \ge \tau_2\},
\qquad
\mathbf{G} = \mathbf{1}\{\mathbf{E} \ge \tau_1\},
\end{equation}
where $\mathbf{M}$ contains high-confidence tissue seeds (pixels used to initialize region growth) and $\mathbf{G}$ the relaxed support region (the region within which the growth is allowed). 
Prior to geodesic reconstruction, we remove all connected components of $\mathbf{M}$ that touch the image boundary. This prevents border-touching artefacts from acting as seeds and propagating into the image interior during reconstruction, improving robustness in tiles where the image boundary intersects tissue regions.
An illustration of multi-Otsu thresholding is shown in Fig.~\ref{fig:segmentation_pipeline}, with high-confidence seeds $\mathbf{M}$ presented as yellow pixels and the relaxed support region $\mathbf{G}$ visualized as green pixels.

% ----------------------------------------
\subsection{Geodesic Reconstruction}

Tissue regions are extracted by geodesic reconstruction as described by \cite{Vincent1993mgr}, analogous to
hysteresis thresholding used in edge detection but applied to the entropy map.

Let $\delta(\cdot)$ denote one iteration of binary dilation under 8-connectivity (i.e., a $3\times3$ flat structuring element), and $\wedge$ the logical AND operator.
Starting from the seed mask $\mathbf{M}$, the reconstruction is obtained by iterating
\begin{align}
\mathbf{R}^{(0)} &= \mathbf{M}, \\
\mathbf{R}^{(k+1)} &= \delta(\mathbf{R}^{(k)}) \wedge \mathbf{G},
\end{align}
until convergence. The reconstruction is obtained as the limit of the iterative masked dilations given by
\begin{equation}
\mathbf{R} = \operatorname{Rec}^{\delta}_{\mathbf{G}}(\mathbf{M})
= \bigvee_{n \ge 0} \left( \delta^{(n)}(\mathbf{M}) \wedge \mathbf{G} \right),
\end{equation}
where $\operatorname{Rec}^{\delta}_{\mathbf{G}}(\mathbf{M})$ denotes geodesic reconstruction by
dilation, obtained by iteratively expanding the seed mask $\mathbf{M}$ while forcing
growth to remain inside $\mathbf{G}$. 
The result $\mathbf{R}$ consists of tissue regions grown from confident seeds but
restricted to the relaxed support region $\mathbf{G}$.

% ----------------------------------------
\subsection{Edge-Fragment Suppression}

Erroneous tissue detections near slide borders, typically caused by scanning or compression artifacts, are removed by analyzing the orthogonal extent of tissue along each border. This step is applied to the reconstructed binary mask $\mathbf{R} \subset \Omega$ obtained after geodesic reconstruction, where
\begin{equation}
\Omega = \{1,\ldots,m\} \times \{1,\ldots,n\}
\end{equation}
denotes the image domain. For each position along a border (row position for vertical borders, column position for horizontal borders), we measure the depth as the maximum number of consecutive tissue pixels in $\mathbf{R}$ extending orthogonally inward from that border position.

For a border position $p$, the depth is computed by scanning perpendicular to
the border. Let $M(p, j)$ denote the binary mask value at position $p$ and orthogonal
distance $j$ from the border. The depth is then defined as
\begin{equation}
d(p) = \max\{k \in \mathbb{N}_0 : M(p, j) = 1 \;\forall\; j \leq k\}.
\end{equation}
Tissue strips with insufficient depth are removed according to the criterion
\begin{equation}
d(p) < \theta \, D,
\end{equation}
where $\theta \in (0,1)$ is a user-defined threshold fraction and $D \in \{m, n\}$ denotes the image dimension orthogonal to the border. As a result, the tissue mask is updated as
\begin{equation}
\mathbf{R} \leftarrow
\mathbf{R}\setminus
\bigcup_{p:\, d(p)<\theta D}\{\mathbf{x}(p,j)\in\Omega : 0\le j \le d(p)\}.
\end{equation}

\begin{figure*}[b]
      \centering
      \includegraphics[width=\textwidth]{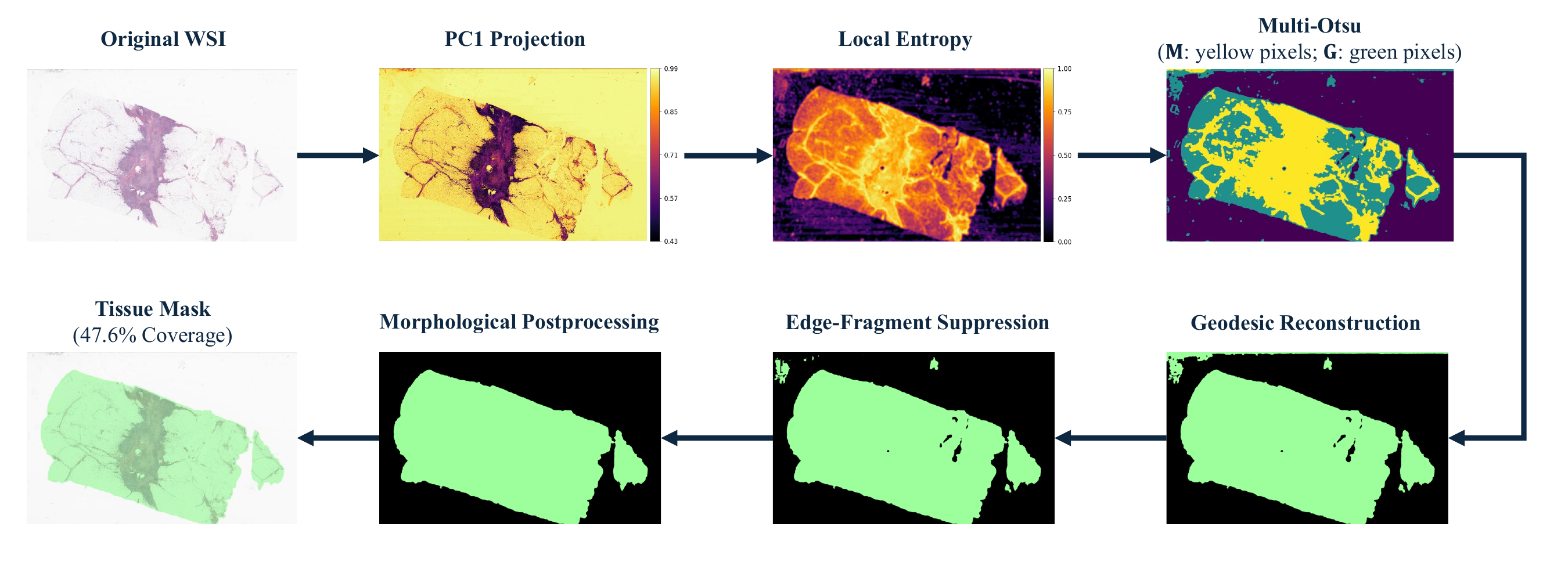}
      \caption{\textbf{Tissue segmentation pipeline.} Visual demonstration of the processing stages of PEMOG. Here, a representative WSI is selected in which each individual processing step, including edge fragment suppression and morphological post-processing, contributes to illustrating their role in improving the robustness of the method. In many segmentation cases, the main processing stages comprising PCA, entropy computation, multi-Otsu thresholding, and geodesic reconstruction already produce an accurate tissue mask without requiring additional post-processing.}
      \label{fig:segmentation_pipeline}
\end{figure*}

% ----------------------------------------
\subsection{Morphological Post-Processing}

To obtain a spatially coherent tissue mask and suppress small irregular artifacts,
morphological post-processing is applied to the binary mask obtained.

Connected components of $\mathbf{R}$ under the chosen connectivity are denoted by
$\{C_j\}_{j=1}^{K}$, while connected components of the complement
$\mathbf{R}^c = \Omega \setminus \mathbf{R}$ (i.e., holes) are denoted by
$\{H_k\}_{k=1}^{L}$.
The area of a component $C \subset \Omega$ is measured by
\begin{equation}
|C| = \sum_{\mathbf{x} \in C} 1.
\end{equation}

Morphological post-processing proceeds in three steps. First, boundary smoothing and gap
bridging are achieved through binary closing
\begin{equation}
\mathbf{R} \leftarrow (\mathbf{R} \oplus B) \ominus B,
\end{equation}
where $B$ denotes a disk-shaped structuring element, $\oplus$ dilation, and
$\ominus$ erosion.
The structuring element $B$ is defined as
\begin{equation}
B = \{\mathbf{p} \in \mathbb{Z}^2 : \|\mathbf{p}\|_2 \le r_B\},
\end{equation}
where $\mathbf{p} = (p_1, p_2)$ denotes the integer offset from the element center and $r_B$ specifies the radius of the structuring element.

Subsequently, small connected components with area below a minimum threshold
$A_{\min}$ are suppressed
\begin{equation}
\mathbf{R} \leftarrow \bigcup_{j : |C_j| \ge A_{\min} \cdot N} C_j,
\end{equation}
and finally, small holes with area below a threshold $H_{\min}$ are filled
\begin{equation}
\mathbf{R} \leftarrow \mathbf{R} \cup \bigcup_{k : |H_k| < H_{\min} \cdot N} H_k.
\end{equation}
To ensure that thresholds scale with image resolution, $A_{\min}$ and $H_{\min}$ are specified as fractions of the total image area $N$ (see Table~\ref{tab:pemog_parameters}).
In sum, these operations remove small isolated false positives and false negatives,
improve spatial coherence, and yield a smooth and robust final tissue mask.

\subsection{Tissue Segmentation Workflow}

The complete segmentation pipeline of the proposed PEMOG method is:

\begin{enumerate}
    \item Load WSI at a chosen pyramid level and optionally apply photometric transformations.
    \item Compute the PC1 image $\mathbf{S}$ from standardized RGB pixel values.
    \item Compute the local entropy image $\mathbf{E}$ from $\mathbf{S}$.
    \item Apply multi-Otsu to $\mathbf{E}$ to obtain $(\tau_1,\tau_2)$.
    \item Generate seed mask $\mathbf{M}$ and support mask $\mathbf{G}$.
    \item Perform geodesic reconstruction to obtain $\mathbf{R}$.
    \item Remove edge artifacts of $\mathbf{R}$.
    \item Morphologically refine the mask $\mathbf{R}$.
\end{enumerate}

The final output $\mathbf{R}$ is the binary tissue mask used for visualization and for computing tissue coverage.
To illustrate the main components of the algorithmic pipeline and their reasoning clearly, the different stages of PEMOG are shown in Fig.~\ref{fig:segmentation_pipeline}.
To compactly describe the method, a concise algorithmic instruction is given in Algorithm~\ref{alg:pemog_compact}.

\begin{algorithm}[h]
\caption{PEMOG tissue segmentation (compact)}
\label{alg:pemog_compact}
\begin{algorithmic}[1]
\Require RGB image $\mathbf{I}\in[0,1]^{m\times n\times 3}$ (WSI pyramid level); entropy radius $r_E$; edge fragment suppression $\theta$; morphological post-processing: $r_B$, $A_{\min}$, $H_{\min}$;  optional $(b,s,\gamma)$.
\Ensure Tissue mask $\mathbf{R}\in\{0,1\}^{m\times n}$.

\State \textbf{Optional transformations:} $\mathbf{I}' \gets \mathcal{P}_{b,s,\gamma}(\mathbf{I})$ \Comment{else $\mathbf{I}'\gets\mathbf{I}$}
\State $\mathbf{S} \gets \mathrm{PC1}(\mathbf{I}')$; normalize to $[0,1]$
\State $\mathbf{E} \gets \mathrm{LocalEntropy}(\mathbf{S}, r)$; normalize to $[0,1]$
\State $(\tau_1,\tau_2) \gets \mathrm{MultiOtsu}(\mathbf{E}, \text{classes}=3)$ \Comment{two thresholds}
\State $\mathbf{M} \gets \mathbf{1}\{\mathbf{E}\ge\tau_2\}$ \Comment{seed mask}
\State $\mathbf{G} \gets \mathbf{1}\{\mathbf{E}\ge\tau_1\}$ \Comment{support mask}
\State $\mathbf{R} \gets \mathrm{GeodesicRec}(\mathbf{M},\mathbf{G})$ \Comment{masked dilation until convergence}
\State $\mathbf{R} \gets \mathrm{SuppressEdgeFragments}(\mathbf{R})$
\State $\mathbf{R} \gets \mathrm{MorphPostProcess}(\mathbf{R})$ \Comment{fill small holes, remove small artefacts}
\State \Return $\mathbf{R}$
\end{algorithmic}
\end{algorithm}

  \begin{table*}[b!]
  \centering
  \caption{Per-WSI tissue segmentation performance (Dice, Precision, Recall) for DL~(CV), EntropyMasker~(EntMasker), and PEMOG across all 21 annotated WSIs. WSI names are abbreviated for readability. The full identifiers are reported in \cite{Hoibo2026dlb}. Horizontal rules separate organ groups.
  The best value per WSI and metric is highlighted in bold. DL results are derived from proper 5-fold cross-validated test-set predictions. The unsupervised methods (PEMOG and EntropyMasker) operate without prior exposure to the dataset and can therefore be applied immediately, without requiring annotated training data.}
  \label{tab:quantitative_analysis}
  \vspace{0.4em}
  \small
  \setlength{\tabcolsep}{4.5pt}
  \renewcommand{\arraystretch}{1.1}
  \resizebox{0.9\textwidth}{!}{%
  \begin{tabular}{@{}ll@{\hspace{4pt}}!{\color{gray!30}\vrule width 0.4pt}@{\hspace{4pt}}ccc@{\hspace{4pt}}!{\color{gray!30}\vrule width 0.4pt}@{\hspace{4pt}}ccc@{\hspace{4pt}}!{\color{gray!30}\vrule
  width 0.4pt}@{\hspace{4pt}}ccc@{}}
  \toprule
  \multirow{2}{*}{\textbf{Organ}} & \multirow{2}{*}{\textbf{WSI}} &
  \multicolumn{3}{c@{\hspace{4pt}}!{\color{gray!30}\vrule width 0.4pt}@{\hspace{4pt}}}{\textbf{Dice}} &
  \multicolumn{3}{c@{\hspace{4pt}}!{\color{gray!30}\vrule width 0.4pt}@{\hspace{4pt}}}{\textbf{Precision}} &
  \multicolumn{3}{c}{\textbf{Recall}} \\
  \cmidrule(lr){3-5}\cmidrule(lr){6-8}\cmidrule(lr){9-11}
  & & \scriptsize DL (CV) & \scriptsize EntMasker & \scriptsize PEMOG & \scriptsize DL (CV) & \scriptsize EntMasker & \scriptsize PEMOG & \scriptsize DL (CV) & \scriptsize EntMasker & \scriptsize
  PEMOG \\
  \midrule
  Breast & Her2Pos\_Case\_37  & \textbf{0.997} & 0.980 & 0.995          & \textbf{0.999} & 0.969 & 0.990          & 0.994          & 0.991          & \textbf{1.000} \\
  Breast & Her2Neg\_Case\_03  & 0.955          & 0.970 & \textbf{0.980} & 0.928          & 0.948 & \textbf{0.962} & 0.984          & 0.994          & \textbf{0.998} \\
  Breast & Her2Neg\_Case\_22  & 0.968          & 0.600 & \textbf{0.980} & 0.963          & \textbf{0.999} & 0.981 & 0.974 & 0.429          & \textbf{0.980} \\
  \midrule
  Colon  & 05CO060            & 0.996          & 0.993 & \textbf{0.997} & \textbf{0.995} & 0.987 & 0.994          & 0.996          & 0.999          & \textbf{1.000} \\
  Colon  & MSB-01771-01-02    & 0.981          & 0.984 & \textbf{0.987} & 0.964          & 0.976 & \textbf{0.980} & \textbf{0.999} & 0.991          & 0.994          \\
  Colon  & 05CO004            & 0.980          & \textbf{0.994} & 0.984 & 0.961          & \textbf{0.991} & 0.968 & \textbf{1.000} & 0.998          & \textbf{1.000} \\
  \midrule
  Lung   & MSB-00556-04-06    & \textbf{0.990} & 0.987 & \textbf{0.990} & 0.982          & 0.983 & \textbf{0.991} & \textbf{0.998} & 0.991          & 0.989          \\
  Lung   & MSB-02118-01-07    & 0.972          & 0.992 & \textbf{0.995} & 0.945          & 0.989 & \textbf{0.992} & \textbf{1.000} & 0.995          & 0.998          \\
  Lung   & MSB-02151-02-13    & 0.948          & 0.859 & \textbf{0.964} & 0.909          & 0.766 & \textbf{0.934} & 0.991          & 0.978          & \textbf{0.995} \\
  \midrule
  Ovary  & 02OV005            & \textbf{0.997} & 0.989 & 0.995          & \textbf{0.995} & 0.979 & 0.989          & 0.998          & \textbf{1.000} & \textbf{1.000} \\
  Ovary  & 20OV005            & 0.977          & 0.977 & \textbf{0.989} & 0.958          & 0.963 & \textbf{0.978} & 0.997          & 0.991          & \textbf{1.000} \\
  Ovary  & 22OV001            & 0.992          & 0.987 & \textbf{0.996} & 0.986          & 0.979 & \textbf{0.993} & 0.998          & 0.995          & \textbf{0.999} \\
  \midrule
  Pancreas & C3L-02897-21     & 0.991          & 0.977 & \textbf{0.992} & 0.982          & 0.955 & \textbf{0.985} & \textbf{1.000} & \textbf{1.000} & 0.999          \\
  Pancreas & C3N-00513-23     & 0.768          & 0.993 & \textbf{0.996} & 0.624          & 0.988 & \textbf{0.992} & 0.997          & 0.997          & \textbf{1.000} \\
  Pancreas & C3L-00395-23     & 0.993          & 0.984 & \textbf{0.995} & 0.988          & 0.976 & \textbf{0.993} & \textbf{0.998} & 0.992          & 0.997          \\
  \midrule
  Prostate & MSB-01956-01-20  & 0.951          & 0.935 & \textbf{0.968} & 0.914          & 0.890 & \textbf{0.978} & \textbf{0.991} & 0.985          & 0.959          \\
  Prostate & MSB-06184-07-02  & 0.981          & 0.969 & \textbf{0.989} & \textbf{0.985} & 0.941 & 0.983          & 0.977          & \textbf{1.000} & 0.995          \\
  Prostate & MSB-08965-01-02  & 0.985          & 0.973 & \textbf{0.991} & 0.983          & 0.951 & \textbf{0.984} & 0.987          & \textbf{0.997} & \textbf{0.997} \\
  \midrule
  Uterus & C3L-00781-27       & \textbf{0.994} & 0.407 & 0.992          & \textbf{0.988} & 0.255 & 0.984          & 0.999          & \textbf{1.000} & \textbf{1.000} \\
  Uterus & C3L-01282-26       & 0.989          & 0.990 & \textbf{0.996} & 0.978          & 0.987 & \textbf{0.993} & \textbf{1.000} & 0.993          & \textbf{1.000} \\
  Uterus & C3L-00767-21       & 0.990          & 0.985 & \textbf{0.995} & 0.983          & 0.971 & \textbf{0.990} & 0.998          & 0.998          & \textbf{0.999} \\
  \bottomrule
  \end{tabular}%
  }
  \end{table*}

\section{Results}

To assess the performance of the proposed tissue segmentation algorithm, we compare it quantitatively and qualitatively against several commonly used unsupervised state-of-the-art approaches. Comparisons are made to Otsu thresholding applied in HSV color space, K-means clustering in RGB space, and entropy-based tissue masking computed on grayscale intensity \citep{Song2023aae}. In addition, the proposed method is evaluated against a deep learning-based tissue segmentation model trained on manually annotated WSIs, as described in \citet{Hoibo2026dlb} and implemented in the open-source FAST software package \citep{Smistad2015fff, Smistad2019hpn}.

\subsection{Quantitative Analysis}
A quantitative evaluation was performed on manually annotated WSIs by comparing the proposed method with a supervised deep learning-based segmentation approach using a U-Net architecture \citep{Hoibo2026dlb}, as well as with the EntropyMasker method \citep{Song2023aae}. Performance is assessed using standard overlap and classification metrics. The annotations and the WSIs are further described in Section.~\ref{subsec:data_annotated}. 

\subsubsection{Metrics}
\label{sec:metrics}

Segmentation performance was evaluated using confusion-matrix-based metrics computed from predicted and ground-truth binary tissue masks. Let $\text{TP}$, $\text{FP}$, and $\text{FN}$ denote true positives, false positives, and false negatives, respectively.

\paragraph{Overlap-Based Metrics}
To quantify spatial agreement between predicted and reference tissue regions, we computed the Dice coefficient given by

\begin{align}
\text{Dice} &= \frac{2\,\text{TP}}{2\,\text{TP} + \text{FP} + \text{FN}} \label{eq:dice}
\end{align}

The Dice coefficient ranges from 0 (no overlap) to 1 (perfect agreement) and is a standard measure in medical image segmentation. It is equivalent to the F1-score and provides equal weight to precision and recall.

\paragraph{Classification Metrics}
To characterize different aspects of segmentation quality, we computed standard classification metrics defined as

\begin{align}
\text{Precision} &= \frac{\text{TP}}{\text{TP} + \text{FP}} \label{eq:precision}\\
\text{Recall} &= \frac{\text{TP}}{\text{TP} + \text{FN}} \label{eq:recall}
\end{align}

Precision measures false-positive control, indicating what proportion of predicted tissue is correct. Recall (sensitivity) measures tissue detection completeness, indicating what proportion of true tissue is identified.

\subsubsection{Performance Comparison}
The DL baseline used for comparison was evaluated using 5-fold cross-validation (CV) with splits of $n=13$ training samples, $n=4$ validation samples, and $n=4$ test samples per fold. 

%The complete quantitative results for all annotated WSIs are summarized in Table~\ref{tab:quantitative_analysis}. Here, PEMOG is compared to the DL model, and to the EntropyMasker, where Dice, Precision, and Recall are compared. The results of the method with the best performance metric is highlighted in bold. In addition, Fig.~\ref{fig:violin_quantitative_analysis} presents violin plots showing the cross-validated DL results and its outliers, as well as the ones from the EntropyMasker, while results of PEMOG are demonstrated without individual tuning of the WSIs, but also with tuned parameters to demonstrate what performance PEMOG can achieve without requiring annotated data. While the DL model and the EntropyMasker shows clear outliers with weak metrical scores, PEMOG can reliably achieve a near perfect recall, with high Dice and precision values. 
The complete quantitative results for all annotated WSIs are summarized in Table~\ref{tab:quantitative_analysis}. In this comparison, PEMOG is evaluated against the DL model and the EntropyMasker using Dice, Precision, and Recall as performance metrics. For each metric, the best-performing method is highlighted in bold.

\begin{figure*}[t]
    \centering

    \begin{subfigure}[t]{0.32\linewidth}
        \centering
        \includegraphics[width=\linewidth]{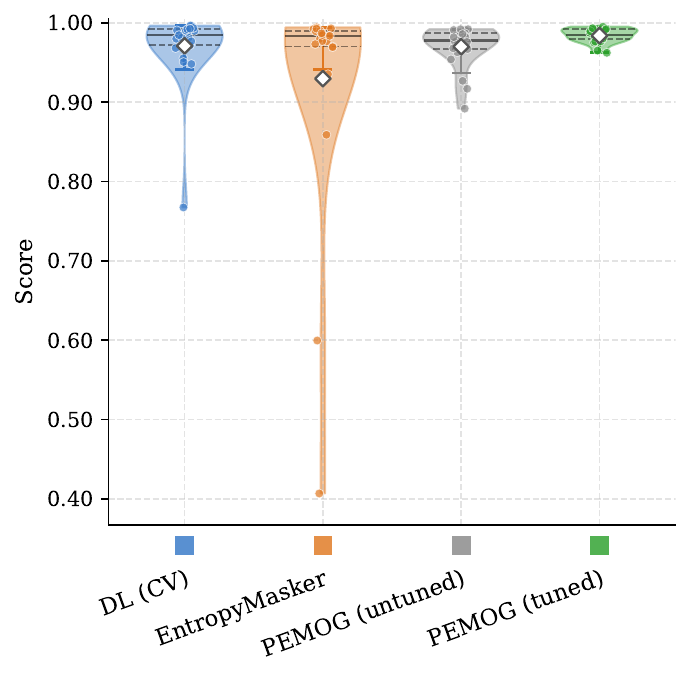}
        \caption{Dice}
        \label{fig:violin:dice}
    \end{subfigure}
    \hfill
    \begin{subfigure}[t]{0.32\linewidth}
        \centering
        \includegraphics[width=\linewidth]{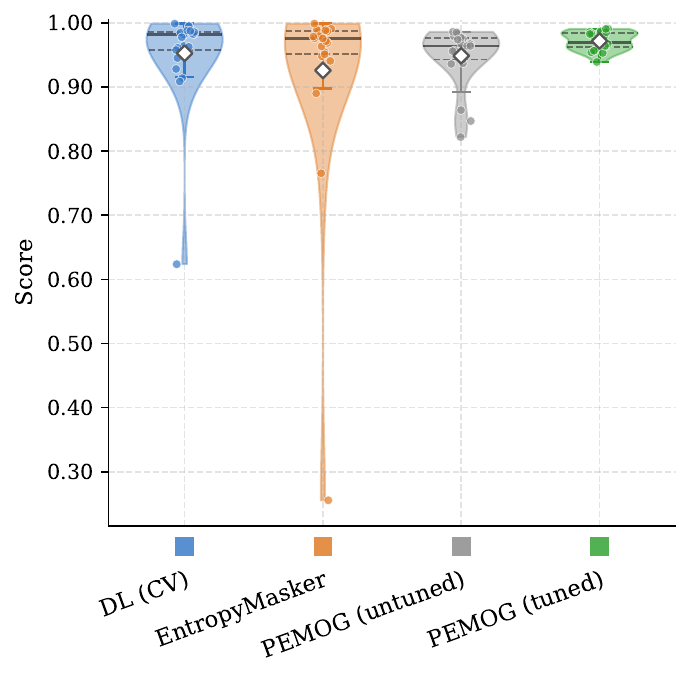}
        \caption{Precision}
        \label{fig:violin:precision}
    \end{subfigure}
    \hfill
    \begin{subfigure}[t]{0.32\linewidth}
        \centering
        \includegraphics[width=\linewidth]{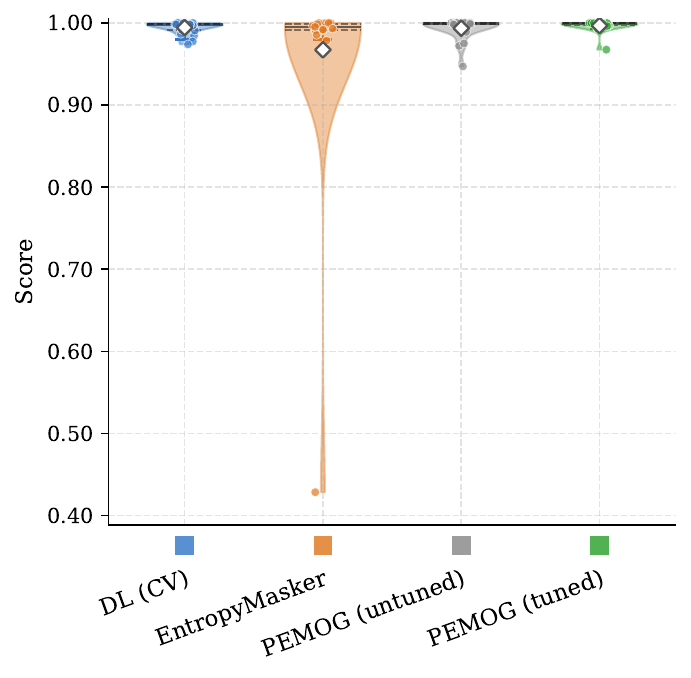}
        \caption{Recall}
        \label{fig:violin:recall}
    \end{subfigure}
    \caption{Tissue segmentation performance of three methods across 21 annotated WSIs. The violin plots show score distributions with median (black line), mean (diamond), first and third
    quartiles (dashed lines), and individual WSI scores (points). \textit{DL~(CV)}: supervised deep-learning model with 5-fold cross-validation \cite{Hoibo2026dlb}; \textit{EntropyMasker}: unsupervised baseline of \cite{Song2023aae}; \textit{PEMOG~(untuned)}: proposed method with fixed global parameters; \textit{PEMOG~(tuned)}: proposed method with per-WSI parameter optimisation. Reduced recall of PEMOG regarding MSB-01956-01-20 is due to erroneous ground-truth background annotations labelled as tissue.}
    \label{fig:violin_quantitative_analysis}
\end{figure*}

\begin{figure*}[b!]
\centering
% First row: Original and error images
\begin{subfigure}[b]{0.285\textwidth}
    \centering
    \includegraphics[trim=0 50pt 0 50pt, clip, width=\textwidth]{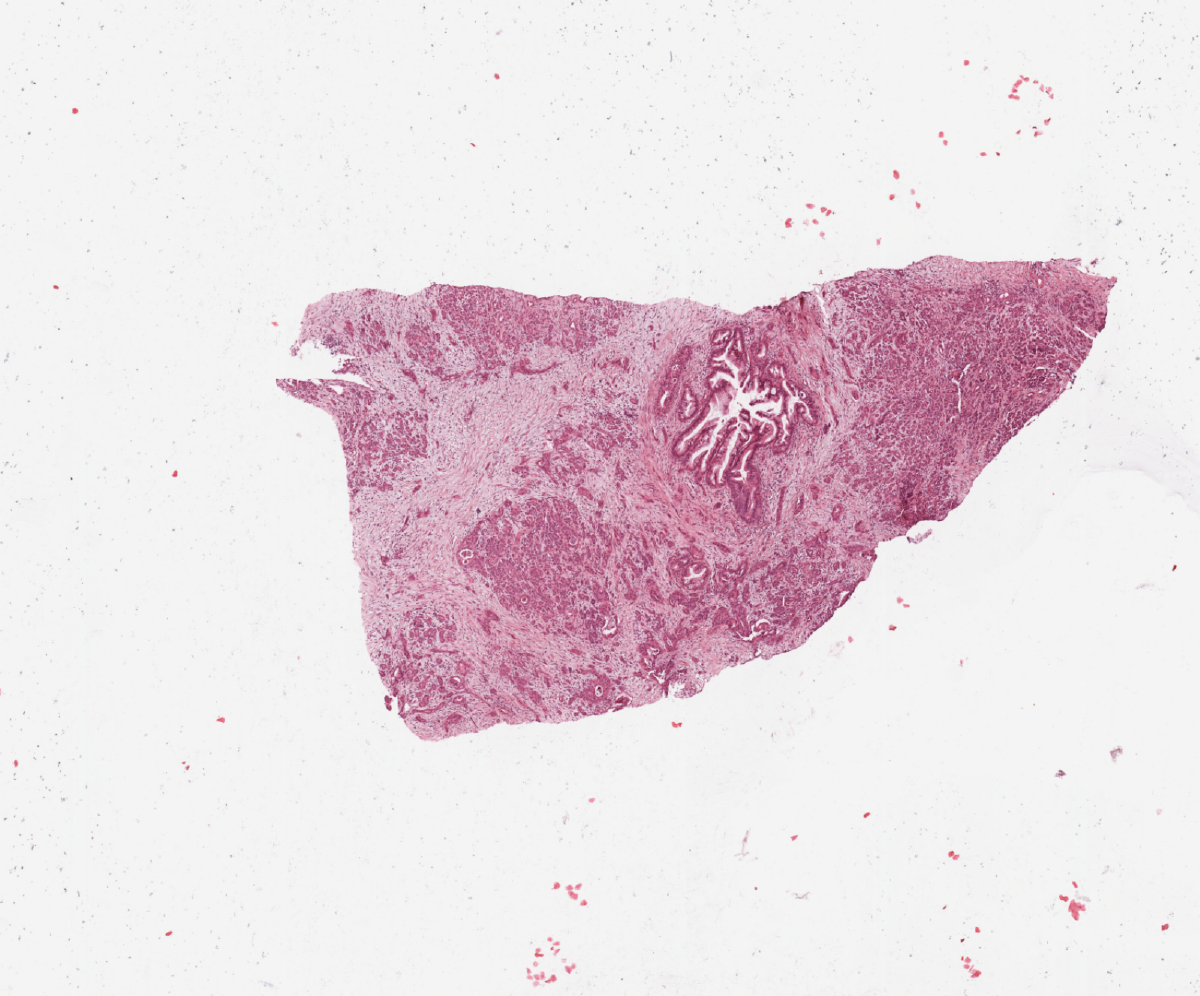}
    \caption{Original image}
    \label{fig:original_1}
\end{subfigure}
\hfill
\begin{subfigure}[b]{0.285\textwidth}
    \centering
    \includegraphics[trim=0 50pt 0 50pt, clip, width=\textwidth]{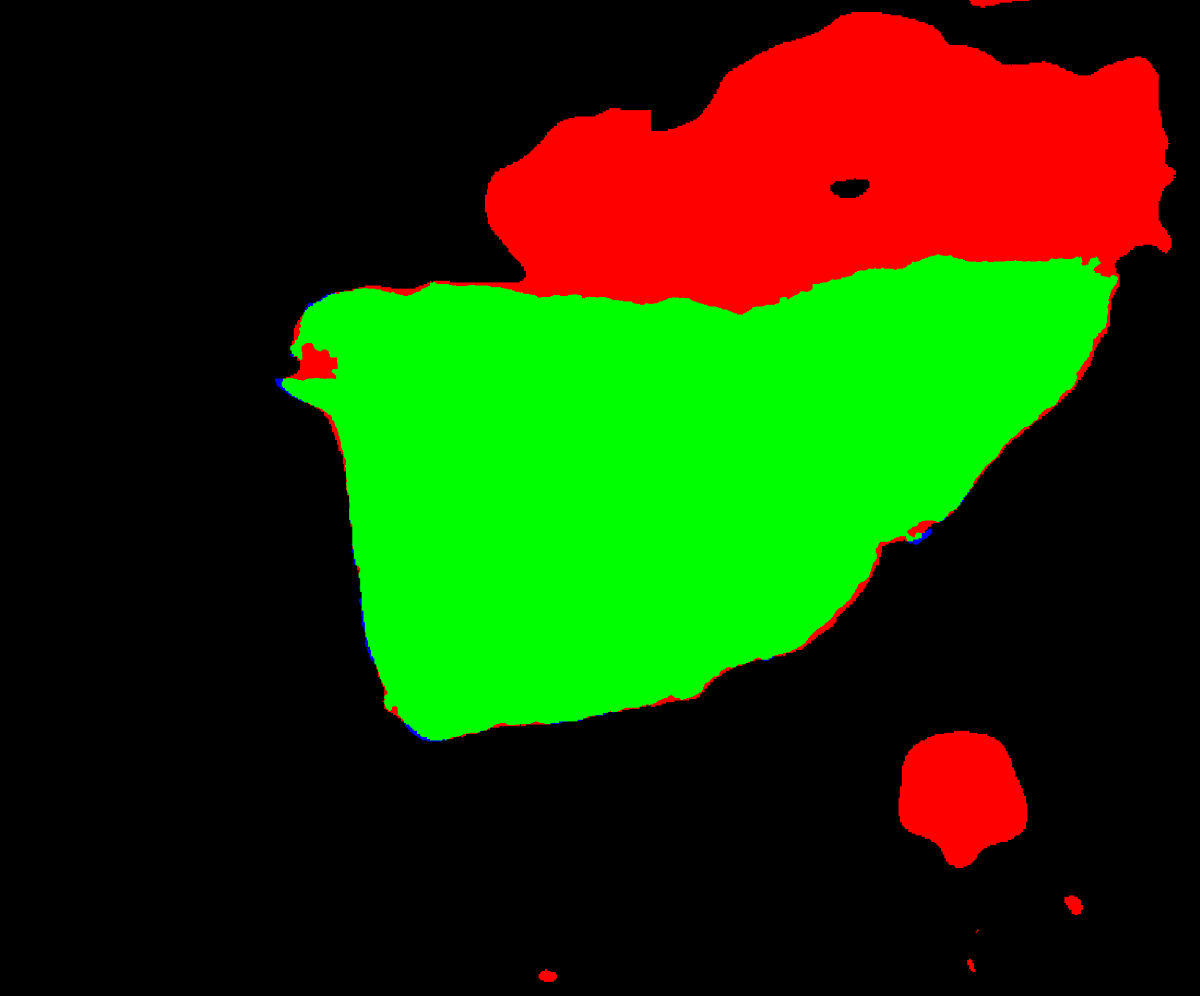}
    \caption{DL error pixels}
    \label{fig:fast_errors_1}
\end{subfigure}
\hfill
\begin{subfigure}[b]{0.285\textwidth}
    \centering
    \includegraphics[trim=0 50pt 0 50pt, clip, width=\textwidth]{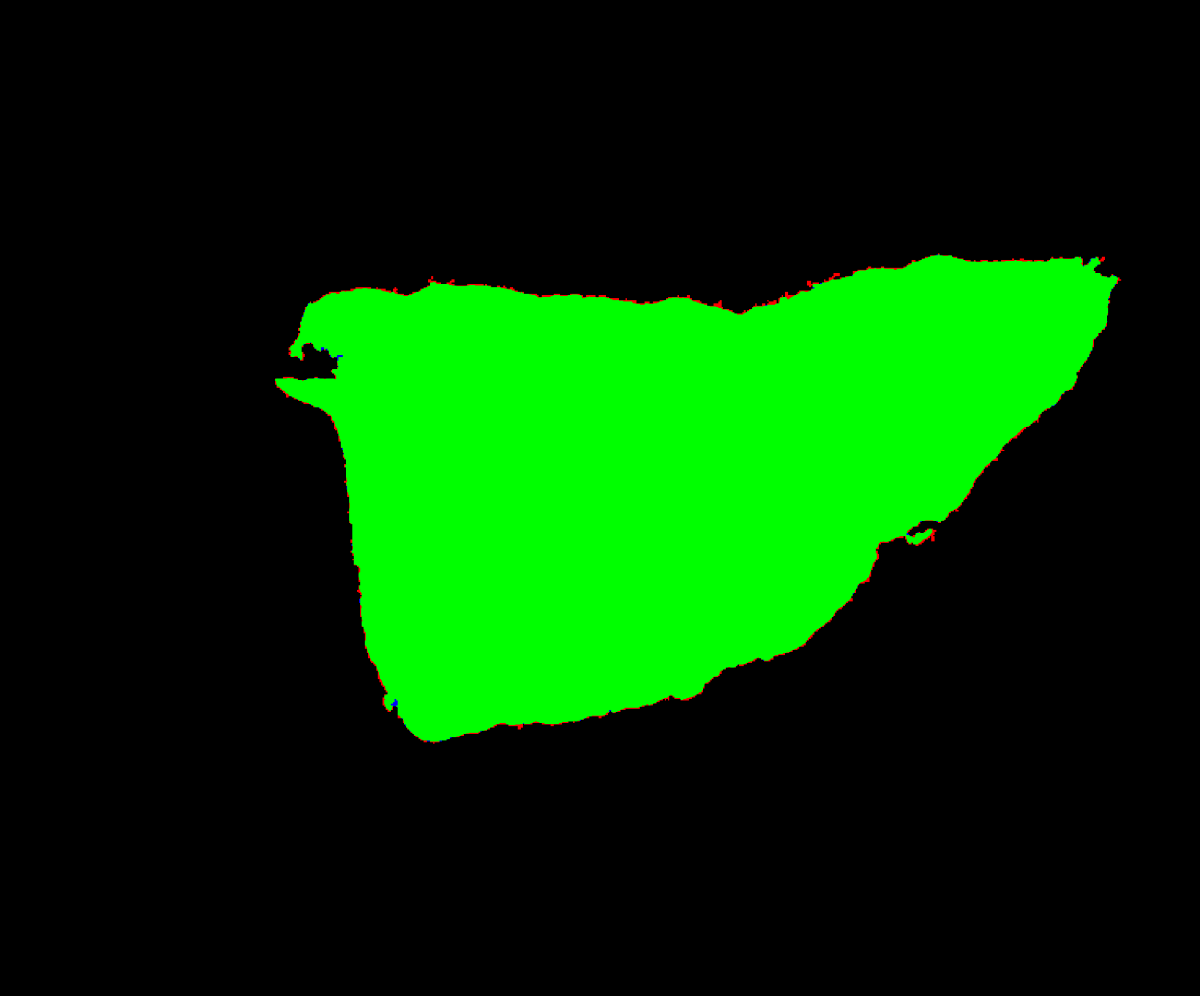}
    \caption{PEMOG error pixels}
    \label{fig:pemog_errors_1}
\end{subfigure}

\vspace{0.5em}

% Second row: Masks with coverage
\begin{subfigure}[b]{0.285\textwidth}
    \centering
    \includegraphics[trim=0 50pt 0 50pt, clip, width=\textwidth]{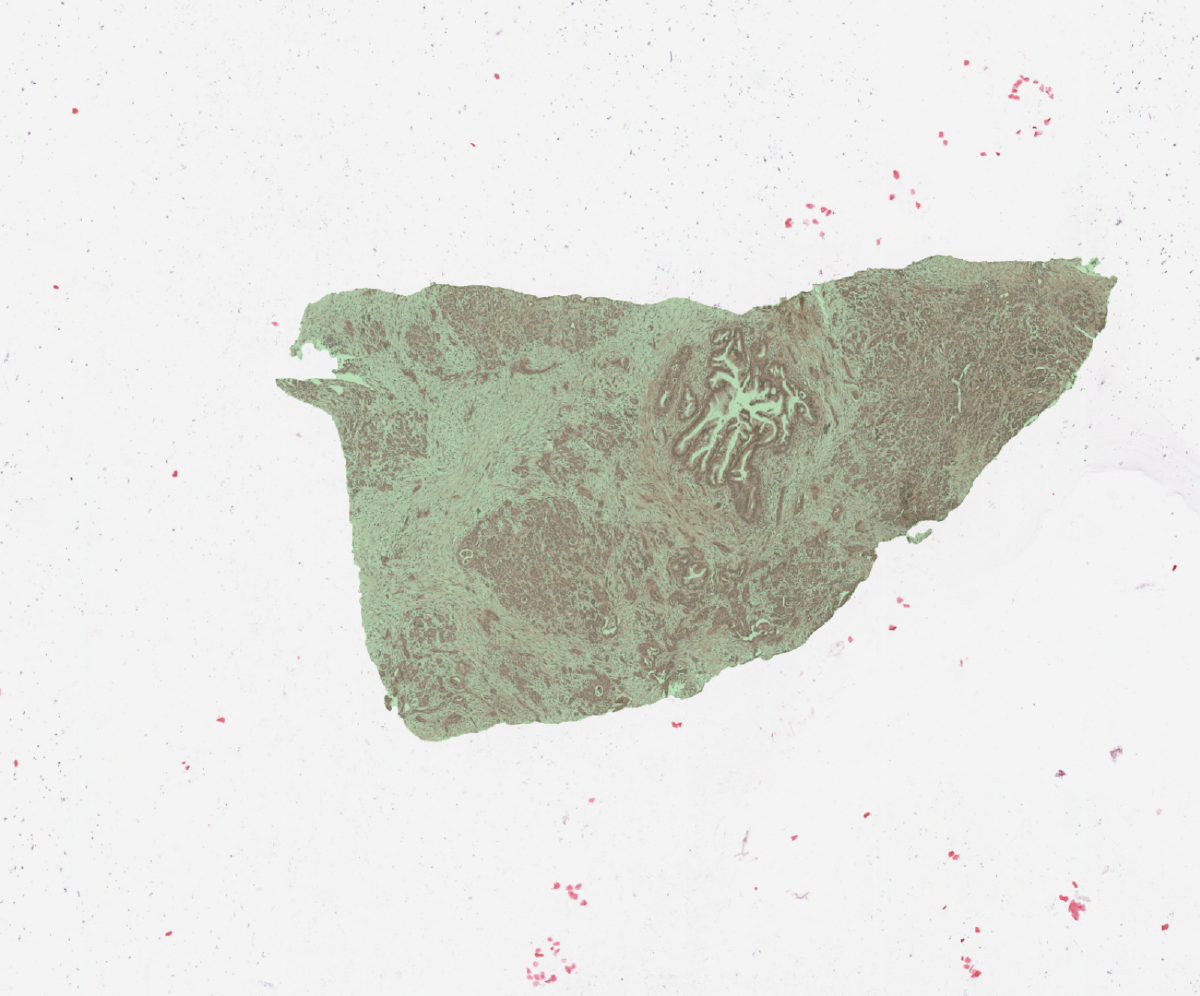}
    \caption{Ground truth mask (coverage: 21.6\%)}
    \label{fig:gt_mask_1}
\end{subfigure}
\hfill
\begin{subfigure}[b]{0.285\textwidth}
    \centering
    \includegraphics[trim=0 50pt 0 50pt, clip, width=\textwidth]{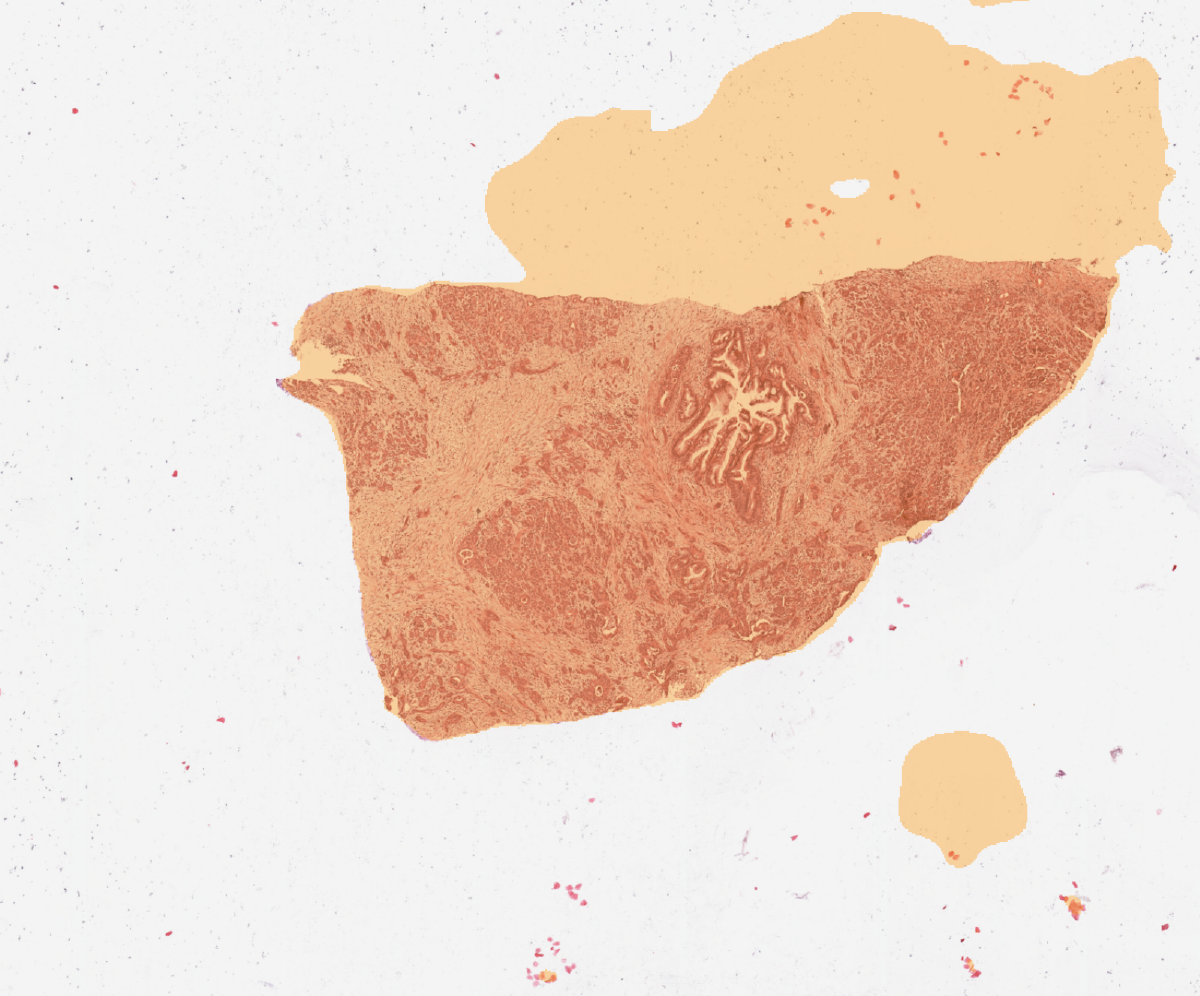}
    \caption{DL mask (coverage: 34.5\%)}
    \label{fig:fast_mask_1}
\end{subfigure}
\hfill
\begin{subfigure}[b]{0.285\textwidth}
    \centering
    \includegraphics[trim=0 50pt 0 50pt, clip, width=\textwidth]{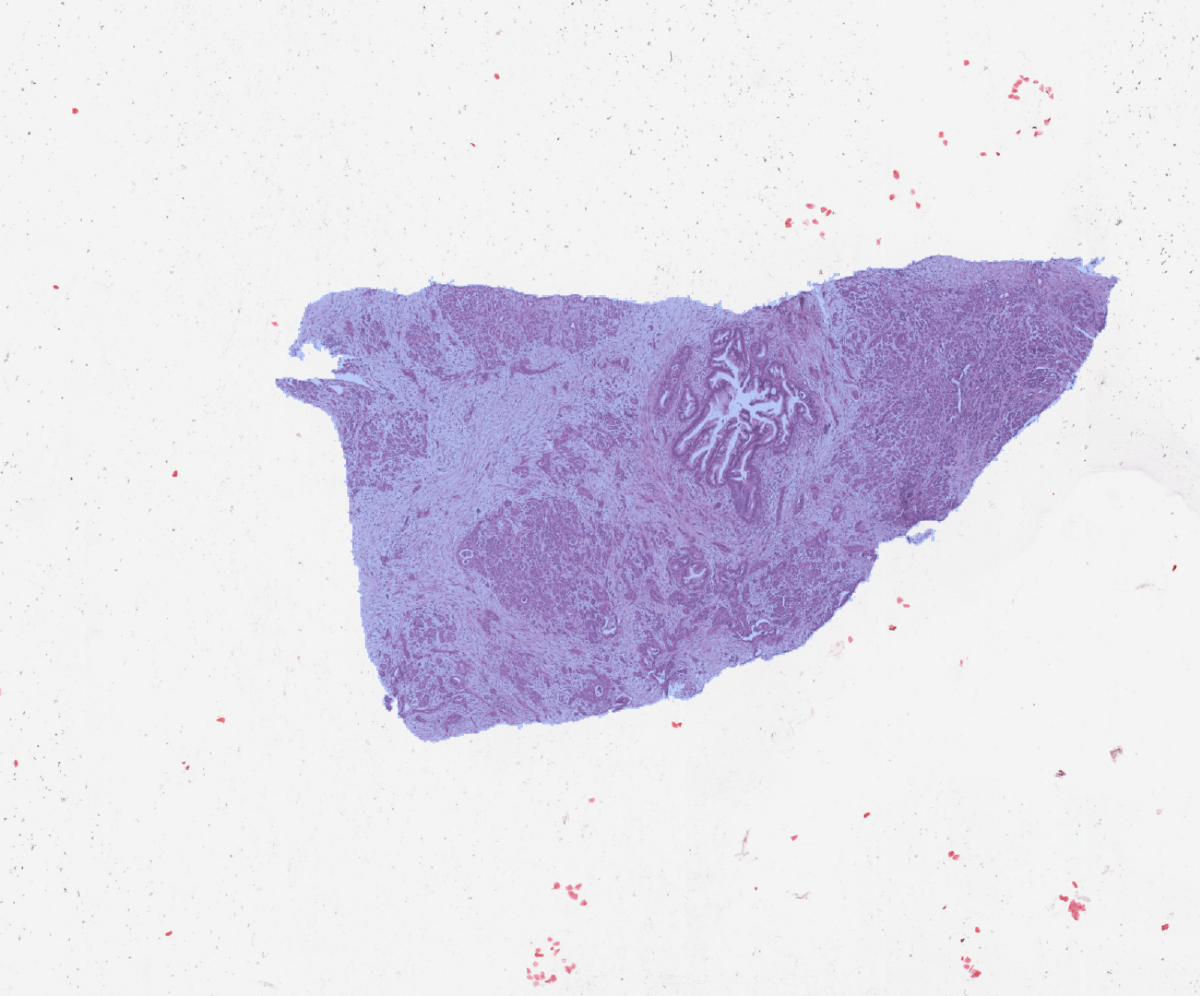}
    \caption{PEMOG mask (coverage: 21.8\%)}
    \label{fig:pemog_mask_1}
\end{subfigure}

\caption{Comparison of segmentation error pixels and masks for slide C3N-00513-23 of Table~\ref{tab:quantitative_analysis}. The top row shows the original image of an H\&E-stained pancreatic tissue slide and the corresponding error maps for the DL and PEMOG methods, with misclassified pixels highlighted in red and blue. Red pixels indicate false positives, while blue pixels denote false negatives (visible upon zooming in). In contrast, green pixels indicate correctly classified pixels according to the annotations. The bottom row displays the corresponding segmentation masks with their respective coverage percentages. While the DL method produces a substantial number of false positives, resulting in a noticeable decrease in performance, PEMOG achieves near-perfect segmentation performance and produces a clean, well-defined tissue mask.}
\label{fig:segmentation_comparison_1}
\end{figure*}

\begin{figure*}[t]
\centering

% First row: Original and error images
\begin{subfigure}[b]{0.285\textwidth}
    \centering
    \includegraphics[width=\textwidth]{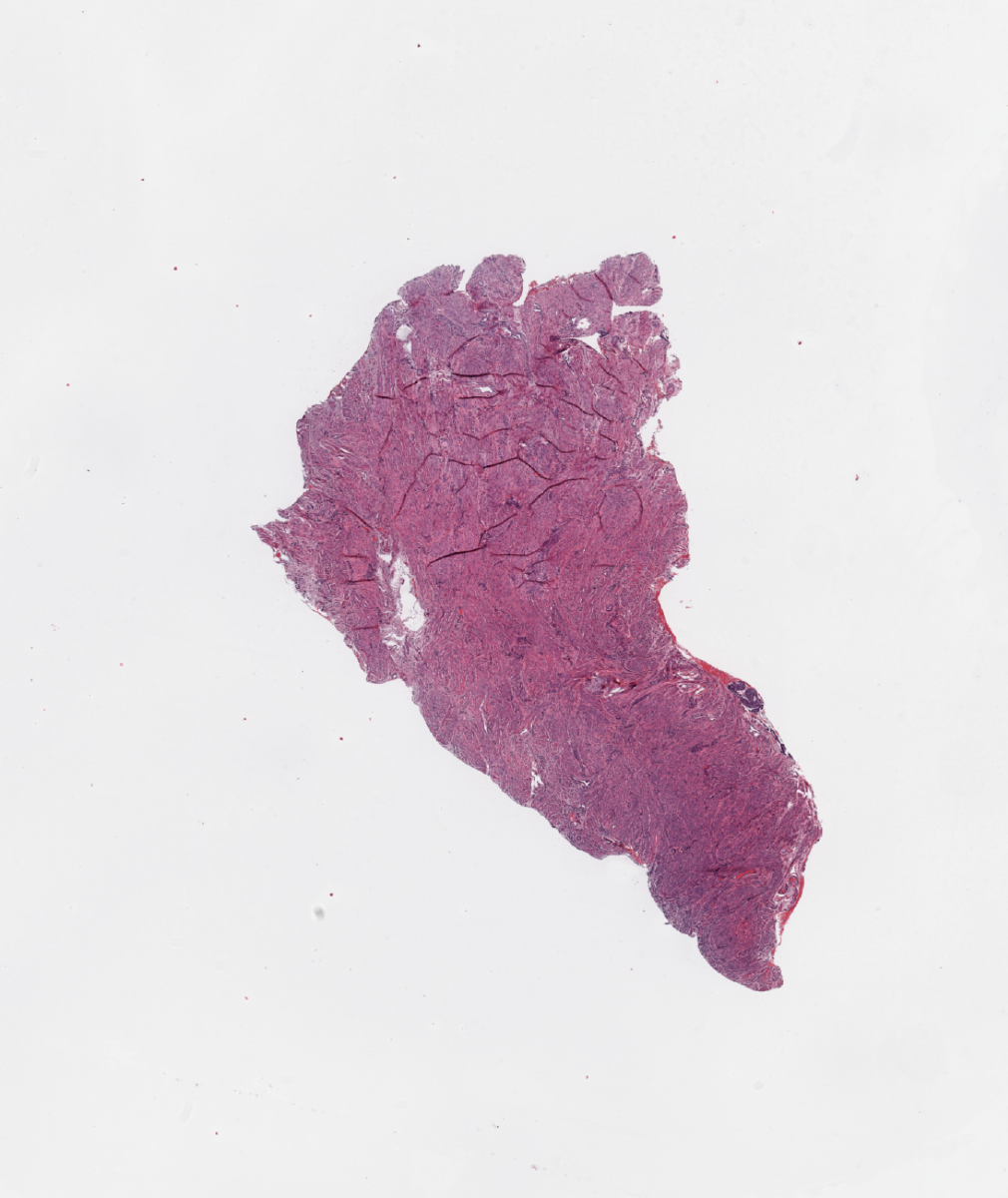}
    \caption{Original image}
    \label{fig:original_2}
\end{subfigure}
\hfill
\begin{subfigure}[b]{0.285\textwidth}
    \centering
    \includegraphics[width=\textwidth]{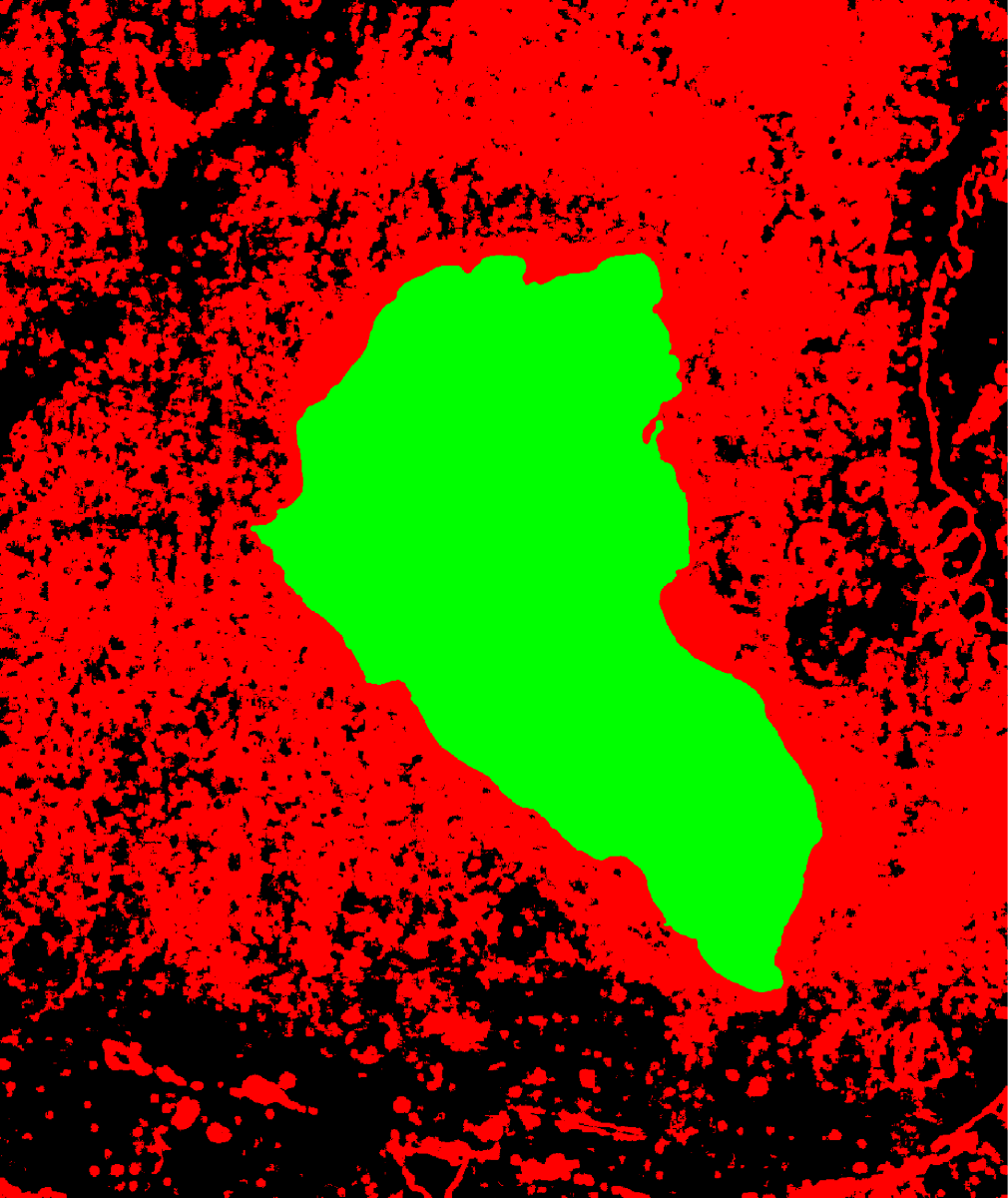}
    \caption{EntropyMasker error pixels}
    \label{fig:fast_errors_2}
\end{subfigure}
\hfill
\begin{subfigure}[b]{0.285\textwidth}
    \centering
    \includegraphics[width=\textwidth]{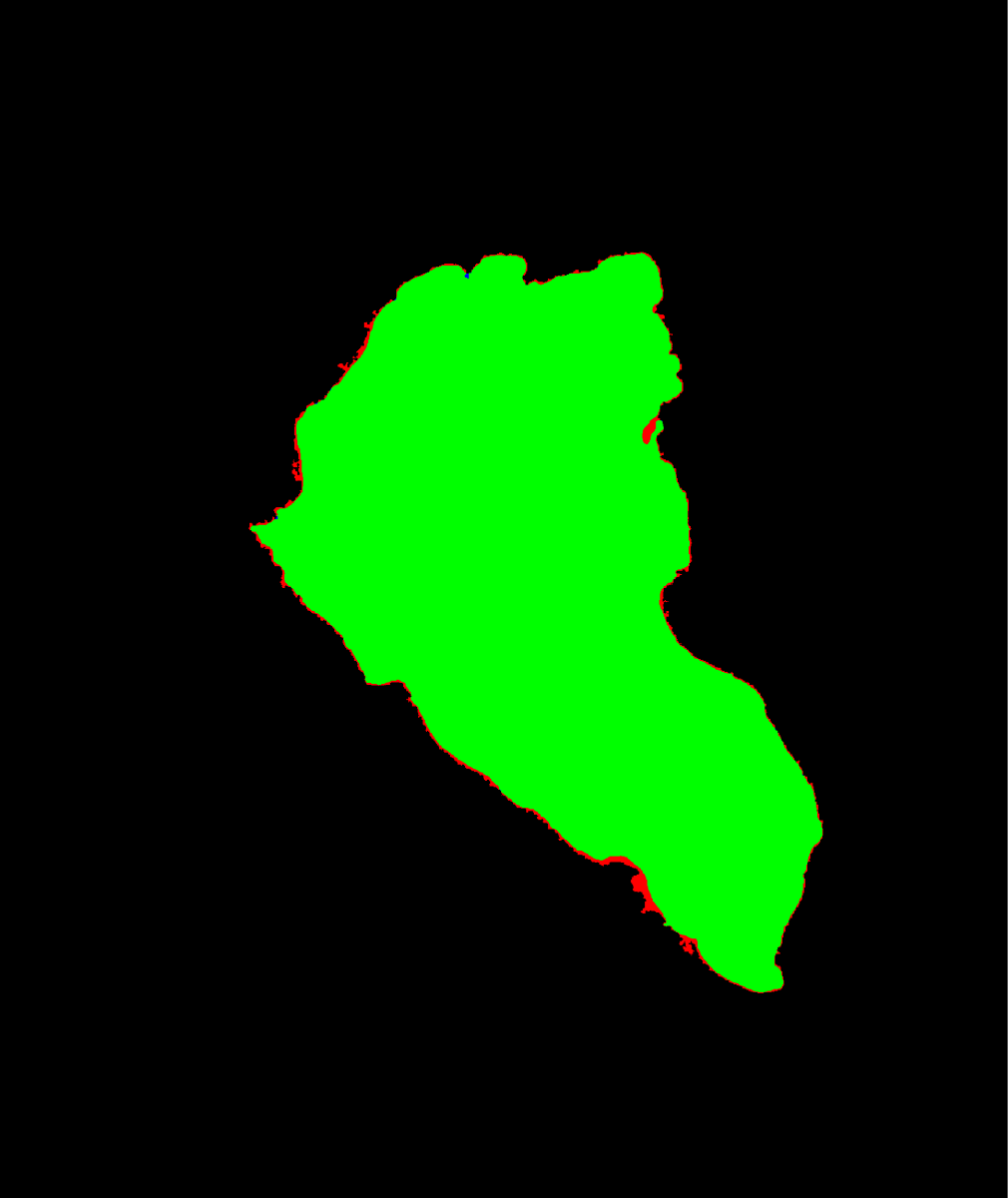}
    \caption{PEMOG error pixels}
    \label{fig:pemog_errors_2}
\end{subfigure}

\vspace{0.5em}

% Second row: Masks with coverage
\begin{subfigure}[b]{0.285\textwidth}
    \centering
    \includegraphics[width=\textwidth]{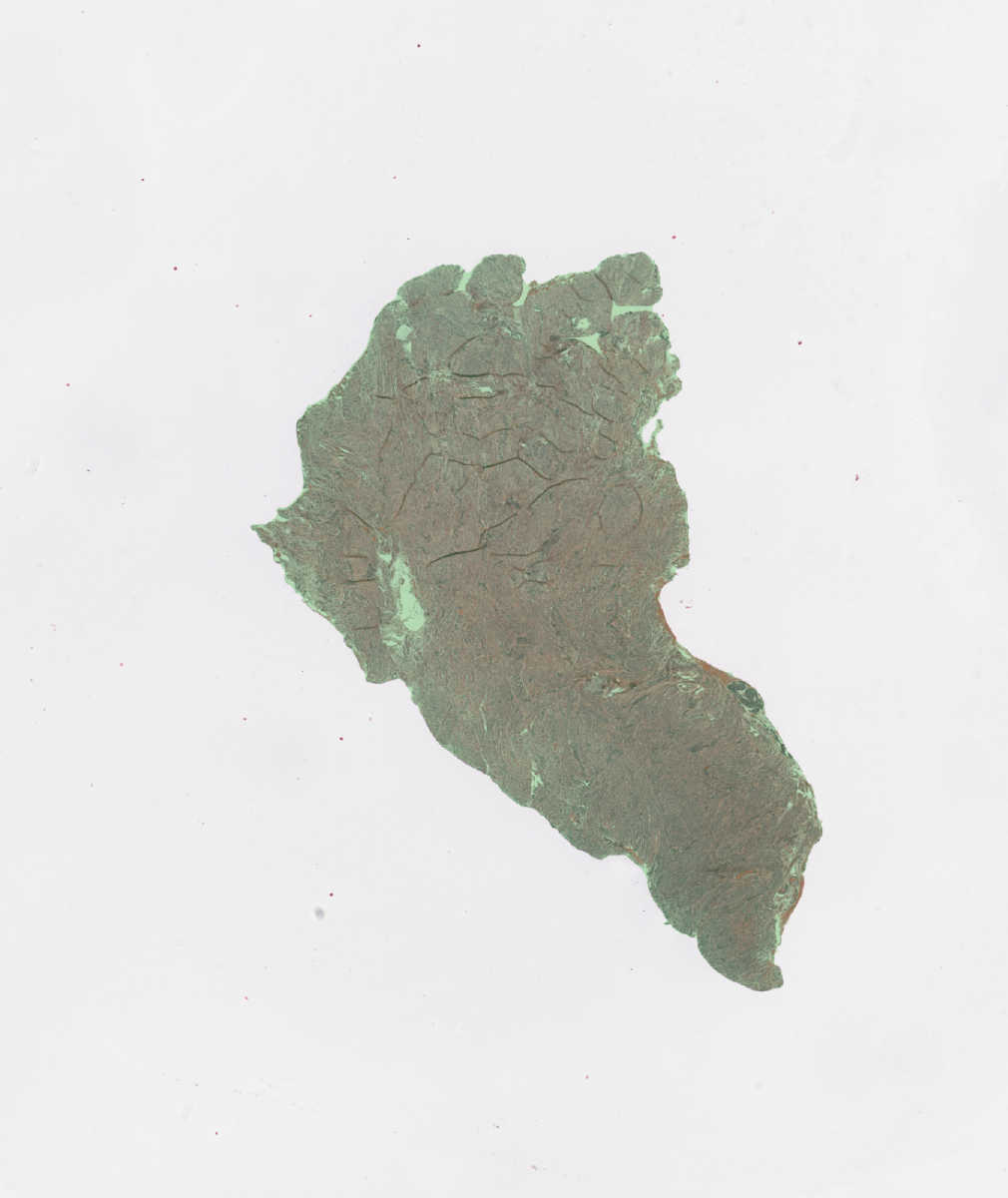}
    \caption{Ground truth mask (coverage: 17.7\%)}
    \label{fig:gt_mask_2}
\end{subfigure}
\hfill
\begin{subfigure}[b]{0.285\textwidth}
    \centering
    \includegraphics[width=\textwidth]{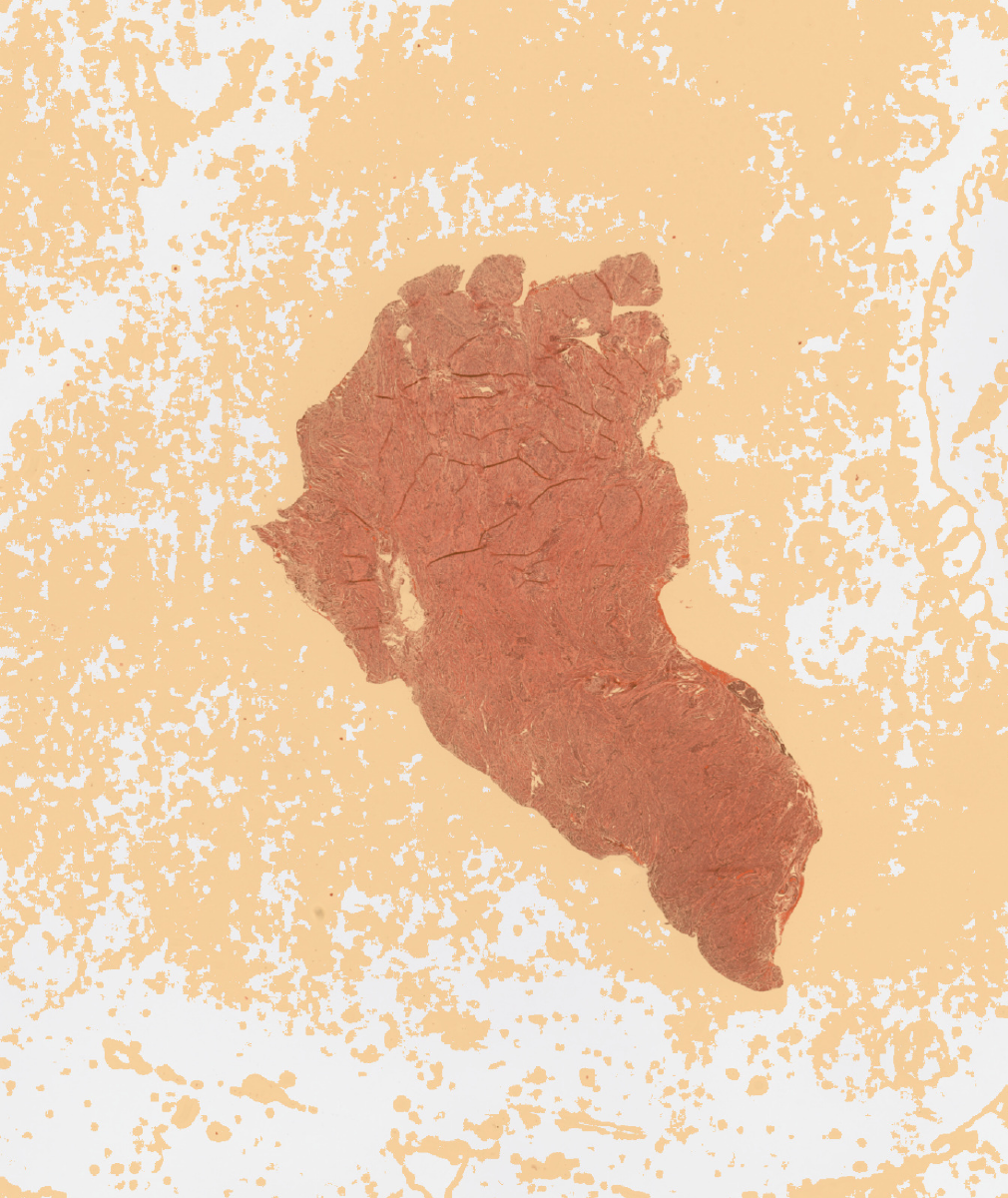}
    \caption{EntropyMasker (coverage: 69.4\%)}
    \label{fig:entropy_mask_2}
\end{subfigure}
\hfill
\begin{subfigure}[b]{0.285\textwidth}
    \centering
    \includegraphics[width=\textwidth]{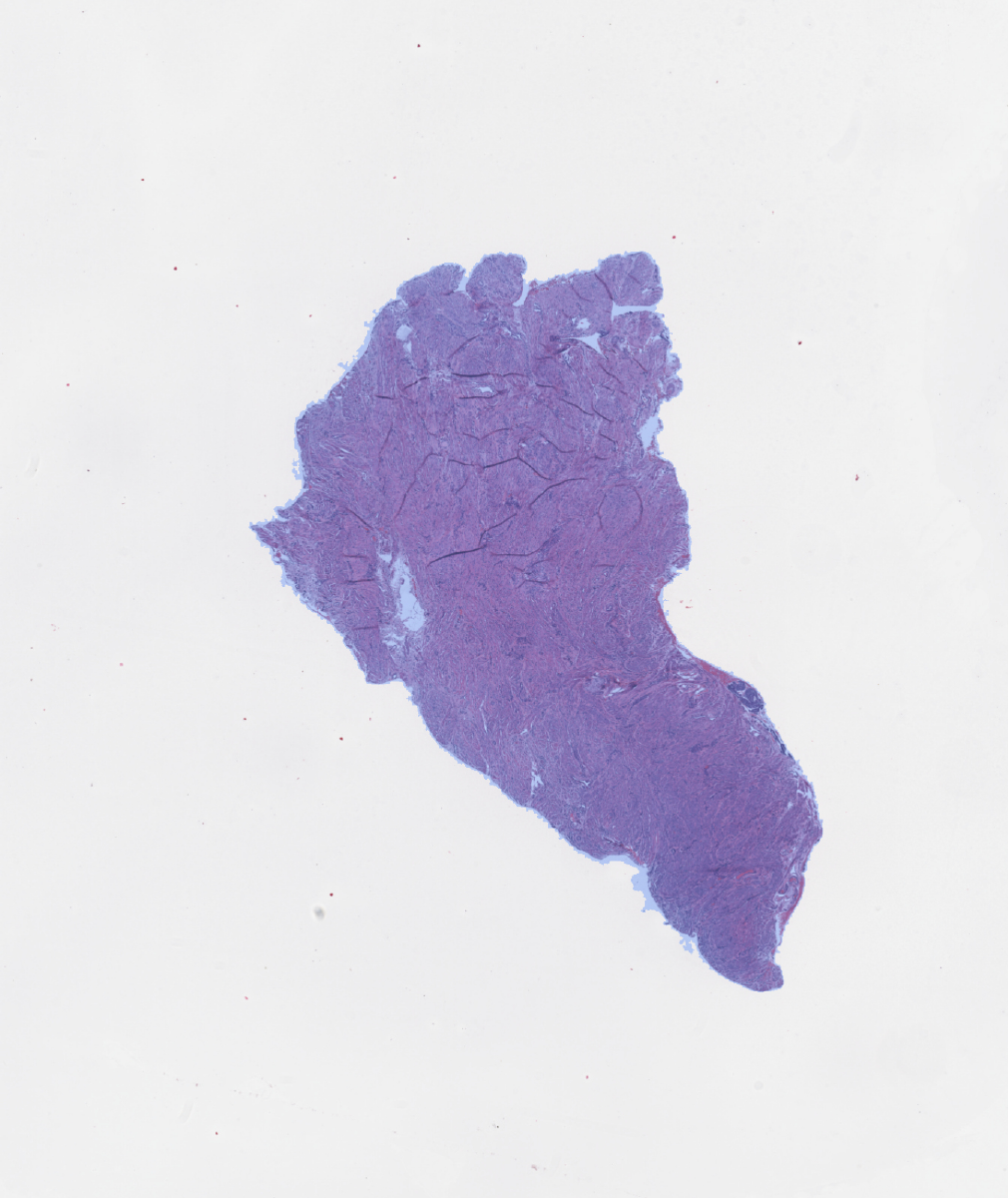}
    \caption{PEMOG mask (coverage: 18.1\%)}
    \label{fig:pemog_mask_2}
\end{subfigure}

\caption{Comparison of segmentation error pixels and masks for slide C3L-00781-27 of Table~\ref{tab:quantitative_analysis}. The top row shows the original image of an H\&E-stained uterine tissue slide and the corresponding error maps for the EntropyMasker and PEMOG methods, with misclassified pixels highlighted in red and blue. Red pixels indicate false positives, while blue pixels denote false negatives (visible upon zooming in). In contrast, green pixels indicate correctly classified pixels according to the annotations. The bottom row displays the corresponding segmentation masks with their respective coverage percentages. While EntropyMasker incorrectly classifies many background pixels as tissue (false positives), PEMOG exhibits only a slight oversegmentation tendency due to morphological post-processing, with negligible impact on overall performance.}
\label{fig:segmentation_comparison_2}
\end{figure*}

In addition, Fig.~\ref{fig:violin_quantitative_analysis} shows violin plots illustrating the cross-validated results of the DL model, including its outliers, as well as the corresponding results of the EntropyMasker. For PEMOG, results are shown without individual tuning of the WSIs and with tuned parameters, in order to demonstrate the achievable performance without requiring annotated training data.
While both the DL model and the EntropyMasker exhibit clear outliers with weak metric scores, PEMOG consistently achieves near-perfect recall and high Dice and precision values.
To provide a compact summary of the overall performance, Table~\ref{tab:quantitative_analysis_compact} presents the mean and standard deviation of all metrics across the full dataset for all three methods.

\begin{table}[h]
  \centering
  \small
  \renewcommand{\arraystretch}{1.2}
  \setlength{\tabcolsep}{6pt}
  \caption{Tissue segmentation performance of DL~(CV), EntropyMasker, and PEMOG across 21 annotated WSIs (mean\,$\pm$\,std) at 1.25$\times$ magnification. Bold: best value per metric.}
  \label{tab:quantitative_analysis_compact}
  \begin{tabular}{lccc}
    \toprule
    \textbf{Method} & \textbf{Dice} & \textbf{Precision} & \textbf{Recall} \\
    \midrule
    DL (CV)       & $0.971\pm0.048$ & $0.953\pm0.078$ & $0.994\pm0.007$ \\
    EntropyMasker & $0.930\pm0.144$ & $0.926\pm0.158$ & $0.967\pm0.121$ \\
    PEMOG         & $\mathbf{0.989\pm0.009}$ & $\mathbf{0.983\pm0.014}$ & $\mathbf{0.995\pm0.009}$ \\
    \bottomrule
  \end{tabular}
\end{table}

To qualitatively illustrate the performance differences, Fig.~\ref{fig:segmentation_comparison_1} shows a representative case in which the DL method produces pronounced oversegmentation compared to PEMOG, resulting in substantial inclusion of non-target regions that may limit its suitability for reliable downstream analysis. Likewise, Fig.~\ref{fig:segmentation_comparison_2} presents an example where the EntropyMasker produces a similarly excessive segmentation mask relative to PEMOG. In both cases, PEMOG achieves highly accurate segmentation results with clear separation between target tissue and background regions.

\begin{table*}[b!]
\caption{Recall-first qualitative segmentation scoring system used for visual assessment of tissue segmentation masks.}
\label{tab:qualitative_scoring}
\centering
\footnotesize
\renewcommand{\arraystretch}{1.25}
\setlength{\tabcolsep}{6pt}
\rowcolors{2}{gray!8}{white}
\begin{tabularx}{\textwidth}{
    >{\centering\arraybackslash}p{0.07\textwidth}
    >{\raggedright\arraybackslash}p{0.19\textwidth}
    >{\centering\arraybackslash}p{0.12\textwidth}
    >{\raggedright\arraybackslash}X
}
\toprule
\rowcolor{gray!20}
\textbf{Score} & \textbf{Category} & \textbf{Estimated overlap} & \textbf{Definition and interpretation} \\
\midrule

0 & Not scorable & -- &
Reliable assessment impossible due to severe preparation or scanning artifacts, including major scanning errors or air bubbles. No segmentation performance judgment is made. \\

1 & Critical miss & $0$--$40\%$ &
Unacceptable loss of target tissue. Only a small fraction of visually identifiable tissue is captured. \\

2 & Major undersegmentation & $40$--$70\%$ &
Substantial omission of target tissue, resulting in clearly inadequate segmentation quality. \\

3 & Acceptable coverage, reduced quality & $70$--$95\%$ &
Most target tissue is captured, but incompleteness remains clearly visible and reduces segmentation quality. \\

4 & High-quality segmentation with minor non-target inclusion & $95$--$100\%$ &
Target tissue is essentially completely represented, but clearly recognizable non-target regions are additionally segmented, such as debris, or unrelated structures. Directly usable for most analyses. \\

5 & Excellent segmentation & $95$--$100\%$ &
Near-complete to complete target tissue capture with anatomically plausible and consistent boundaries. No clearly recognizable non-target regions are segmented. Only minimal border-level oversegmentation may be present. \\

\bottomrule
\end{tabularx}
\end{table*}

\begin{figure*}[b!]
  \centering
  % First row: Original, Otsu HSV, K-means
  \begin{subfigure}[b]{0.32\textwidth}
      \centering
      \includegraphics[trim=0 50pt 0 50pt, clip, width=\textwidth]{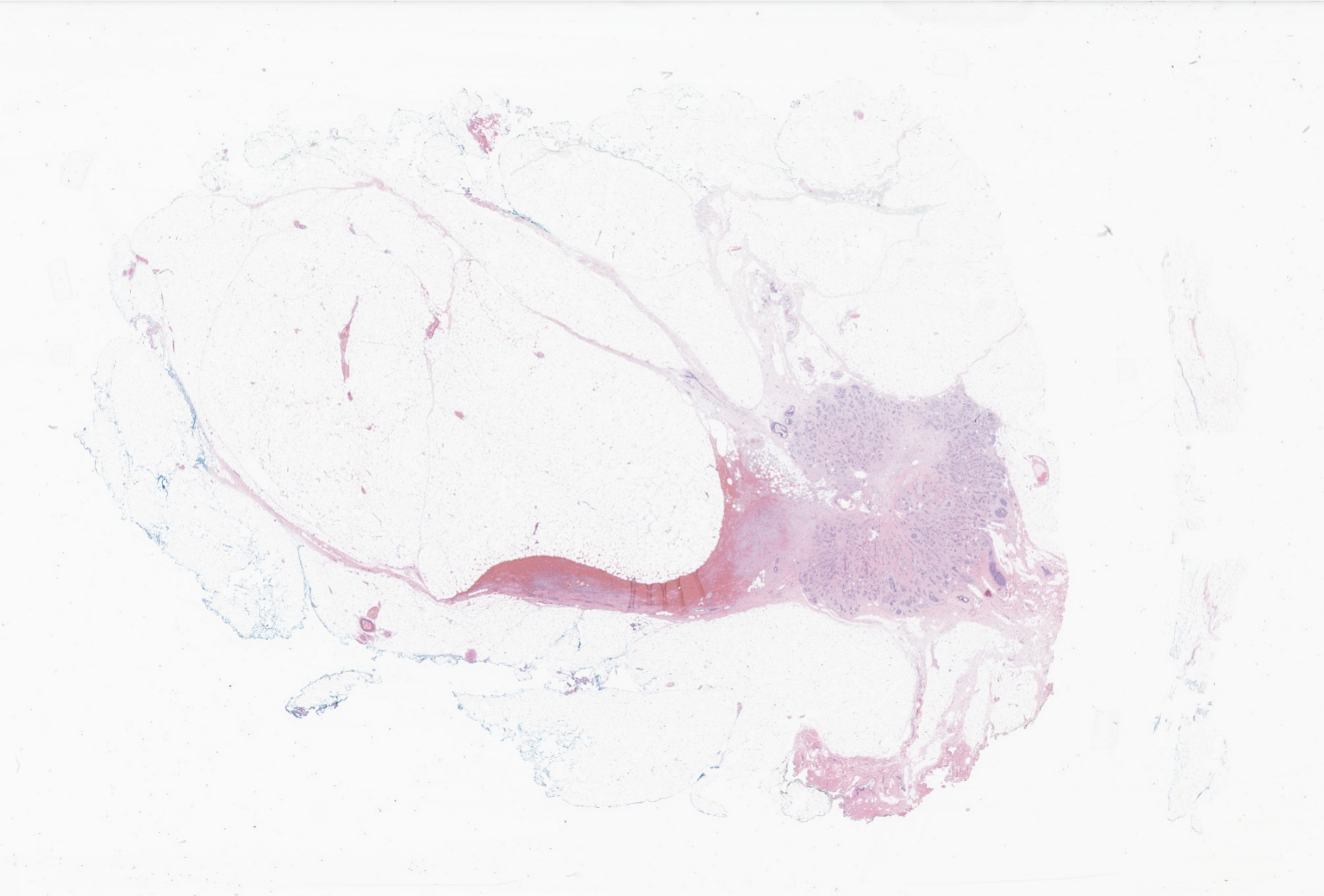}
      \caption{Original image}
      \label{fig:he_original}
  \end{subfigure}
  \hfill
  \begin{subfigure}[b]{0.32\textwidth}
      \centering
      \includegraphics[trim=0 50pt 0 50pt, clip, width=\textwidth]{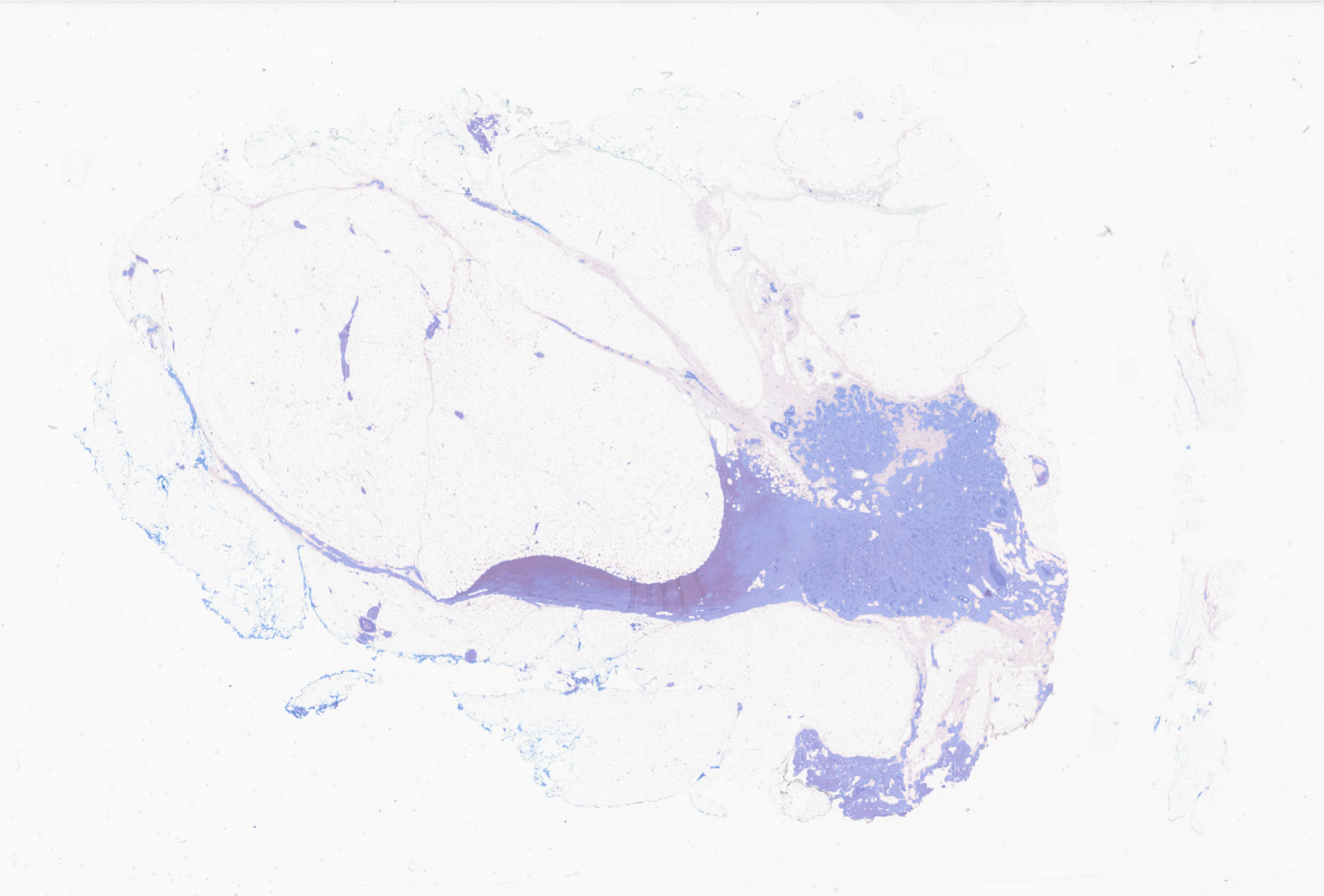}
      \caption{Otsu HSV segmentation}
      \label{fig:he_otsu_hsv}
  \end{subfigure}
  \hfill
  \begin{subfigure}[b]{0.32\textwidth}
      \centering
      \includegraphics[trim=0 50pt 0 50pt, clip, width=\textwidth]{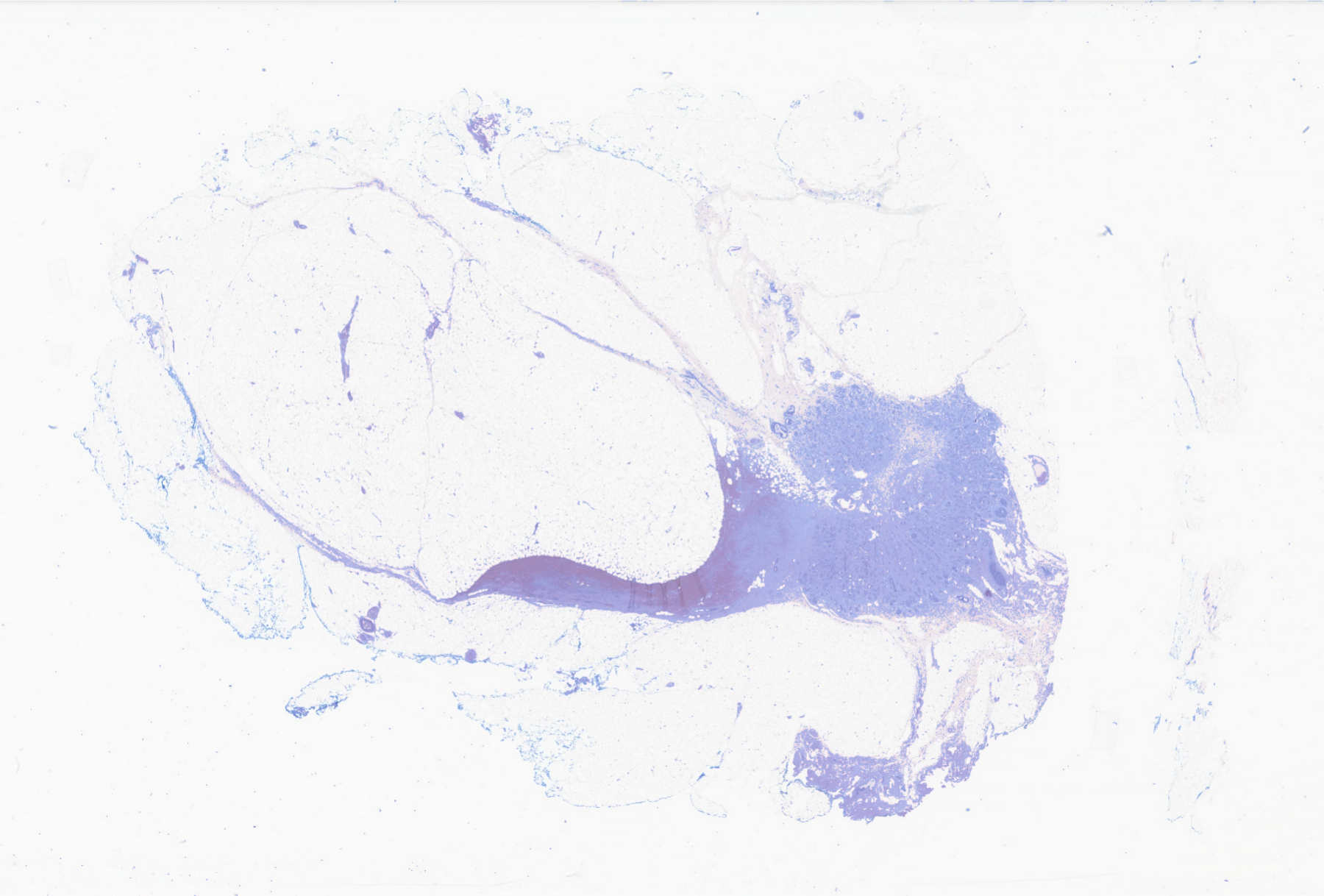}
      \caption{K-means segmentation}
      \label{fig:he_kmeans}
  \end{subfigure}
  \vspace{0.5em}
  % Second row: DL, Entropy, Current pipeline
  \begin{subfigure}[b]{0.32\textwidth}
      \centering
      \includegraphics[trim=0 50pt 0 50pt, clip, width=\textwidth]{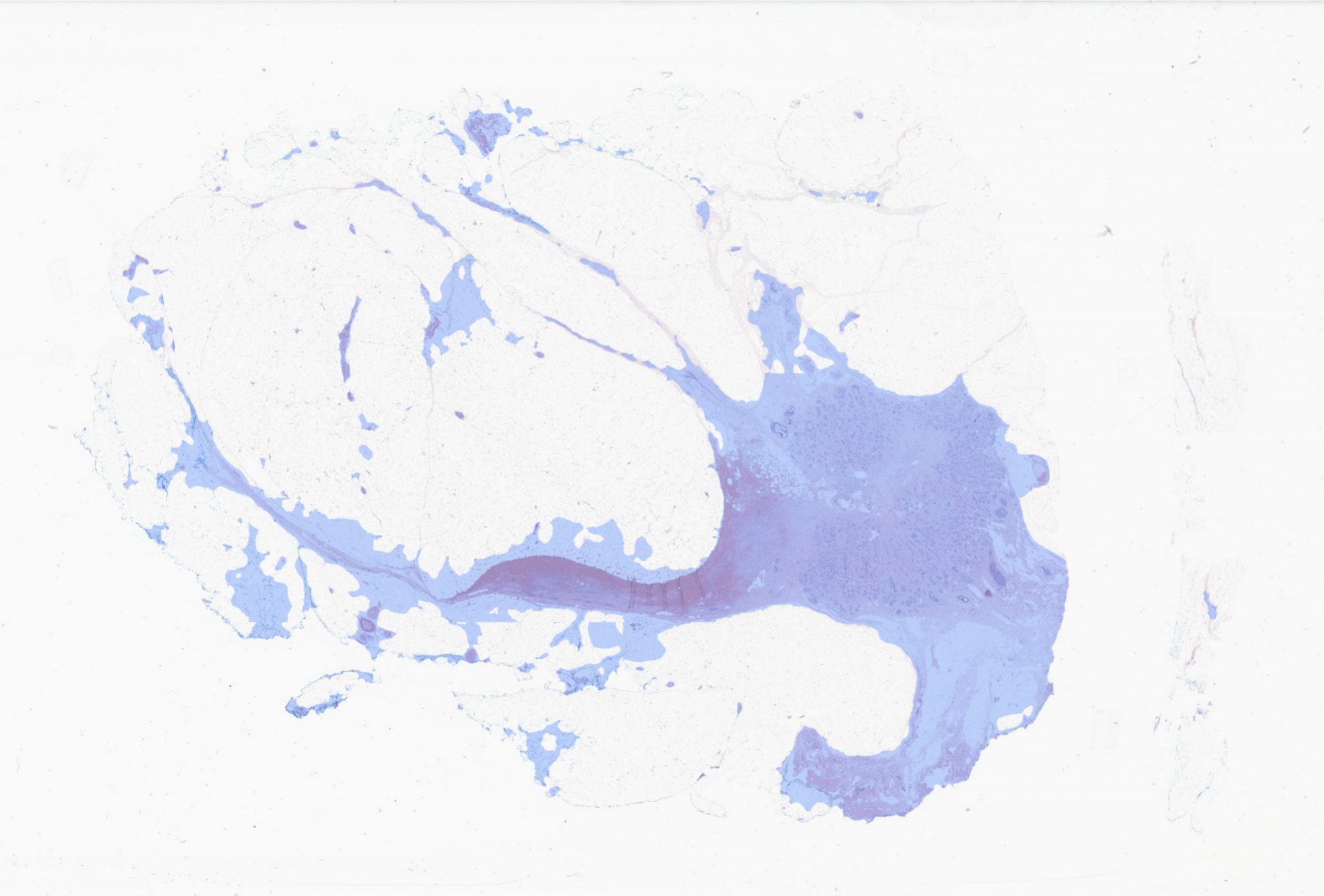}
      \caption{Deep learning-based segmentation \citep{Hoibo2026dlb}}
      \label{fig:he_fast}
  \end{subfigure}
  \hfill
  \begin{subfigure}[b]{0.32\textwidth}
      \centering
      \includegraphics[trim=0 50pt 0 50pt, clip, width=\textwidth]{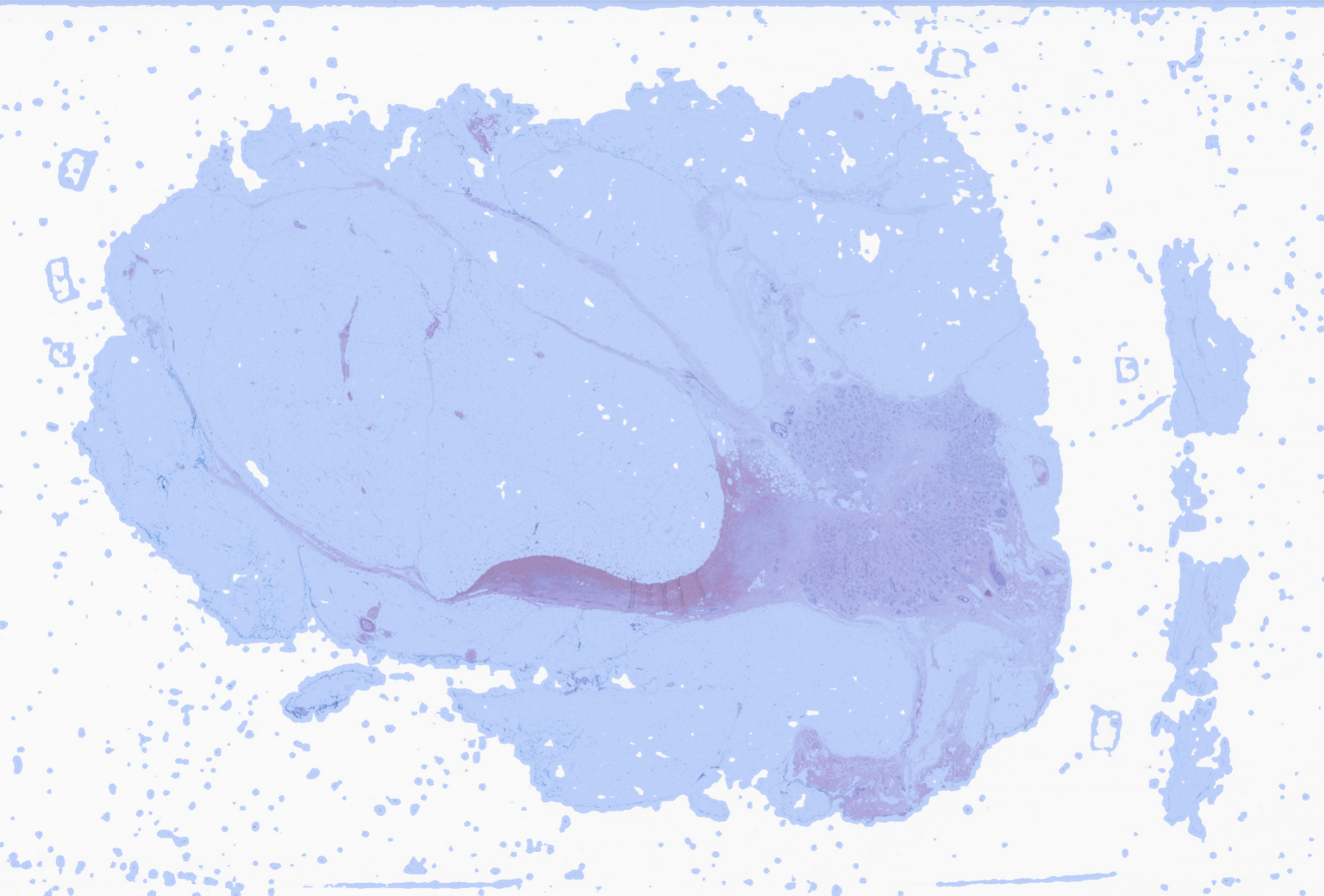}
      \caption{EntropyMasker segmentation \citep{Song2023aae}}
      \label{fig:he_entropy}
  \end{subfigure}
  \hfill
  \begin{subfigure}[b]{0.32\textwidth}
      \centering
      \includegraphics[trim=0 50pt 0 50pt, clip, width=\textwidth]{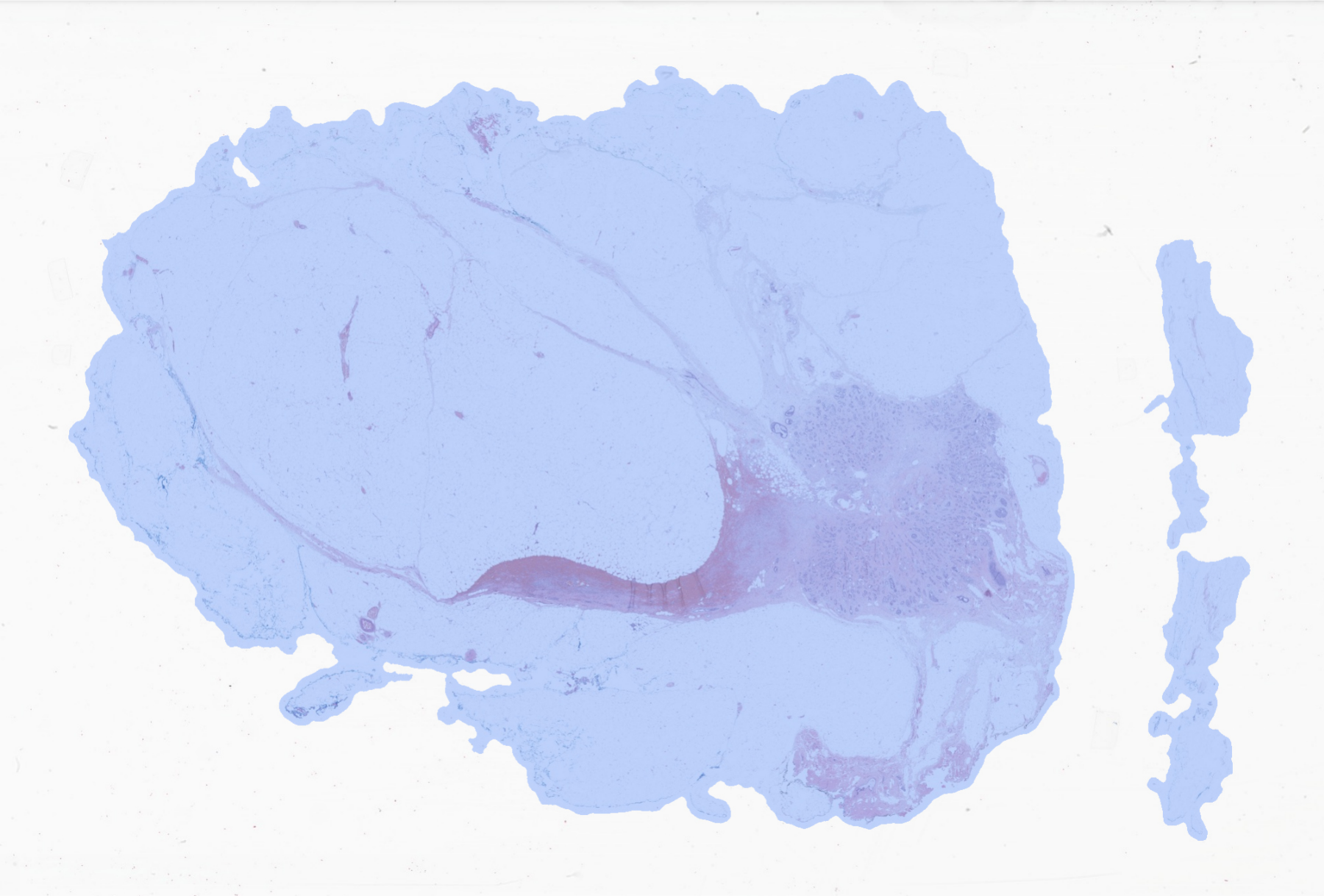}
      \caption{PEMOG segmentation}
      \label{fig:he_current_pipeline}
  \end{subfigure}
  \caption{Comparison of tissue segmentation methods on a WSI from H\&E-stained breast tissue. The first row shows the original image and segmentation results from Otsu HSV and K-means. The second row displays the deep learning-based, EntropyMasker, and PEMOG segmentation results. While the first three methods significantly undersegment in adipose tissue regions (b-d), the EntropyMasker method (e) produces numerous false positives in the form of small, isolated clusters surrounding the main tissue, as well as false-negative gaps within the primary tissue region. In contrast, the PEMOG pipeline (f) enables segmentation of main tissue clusters while successfully filtering  background fragments.}
  \label{fig:he_segmentation_comparison}
  \end{figure*}

\subsection{Qualitative Analysis}

The qualitative analysis was conducted independently by two pathologists and one data scientist with experience in computational pathology and image analysis. For that purpose, all 345 WSIs described in Section~\ref{subsec:data_emit} were assessed.

To enable a structured assessment of segmentation quality, a recall-first qualitative scoring system was used, which is presented in Table~\ref{tab:qualitative_scoring}. The scoring scheme prioritizes complete representation of the target tissue, such that undersegmentation (information loss) is penalized more strongly than limited oversegmentation. Scores were assigned based on the visually estimated proportion of target tissue captured by the segmentation mask and the extent of clearly identifiable non-target inclusion.

All reviewers performed the assessment independently using the same scoring scheme. The distribution of assigned scores for each reviewer and the aggregated summary statistics across reviewers are reported in Table~\ref{tab:qualitative_results_summary}. Since Score~0 denotes non-scorable cases, these instances were excluded from the calculation of summary statistics (mean and standard deviation). Score~0 occurred exclusively in WSIs of Ki-67-stained slides, primarily due to air bubbles and preparation-related artefacts that obscured tissue regions.

\begin{table}[htbp]
\centering
\caption{Distribution of qualitative segmentation scores assigned independently by the reviewers for WSIs of H\&E and Ki-67 stained slides. The last column reports the averages across the three reviewers, where P1 and P2 denote the two pathologists and DS denotes the data scientist.}
\label{tab:qualitative_results_summary}

\renewcommand{\arraystretch}{1.28}
\setlength{\dashlinedash}{1pt}
\setlength{\dashlinegap}{1.5pt}
\arrayrulecolor{gray}

\scriptsize
\begin{tabularx}{\columnwidth}{
    >{\raggedright\arraybackslash}p{0.95cm}
    :>{\centering\arraybackslash}p{0.6cm}
    :>{\centering\arraybackslash}X
    :>{\centering\arraybackslash}X
    :>{\centering\arraybackslash}X
    |>{\centering\arraybackslash}X}
\hline
Stain & Score & P1 & P2 & DS & Avg. \\
\hline
\hline

\multirow{8}{*}{H\&E}
& 0 & 0 & 0 & 0 & 0 \\
\cdashline{2-6}
& 1 & 0 & 0 & 0 & 0 \\
\cdashline{2-6}
& 2 & 0 & 0 & 0 & 0 \\
\cdashline{2-6}
& 3 & 0 & 1 & 0 & 0.33 \\
\cdashline{2-6}
& 4 & 52 & 27 & 32 & 37 \\
\cdashline{2-6}
& 5 & 123 & 147 & 143 & 137.67 \\
\cline{2-6}
& \textbf{Mean} & \textbf{4.70} & \textbf{4.83} & \textbf{4.82} & \textbf{4.78} \\
\cdashline{2-6}
& Std. & 0.46 & 0.39 & 0.39 & 0.41 \\
\hline
\hline

\multirow{8}{*}{Ki-67}
& 0 & 5 & 2 & 2 & 3 \\
\cdashline{2-6}
& 1 & 0 & 0 & 0 & 0 \\
\cdashline{2-6}
& 2 & 0 & 0 & 0 & 0 \\
\cdashline{2-6}
& 3 & 12 & 4 & 5 & 7 \\
\cdashline{2-6}
& 4 & 43 & 34 & 46 & 41 \\
\cdashline{2-6}
& 5 & 110 & 130 & 117 & 119 \\
\cline{2-6}
& \textbf{Mean} & \textbf{4.59} & \textbf{4.69} & \textbf{4.67} & \textbf{4.65} \\
\cdashline{2-6}
& Std. & 0.62 & 0.71 & 0.53 & 0.62 \\
\hline
\end{tabularx}

\arrayrulecolor{black}

\end{table}

\begin{figure*}[t!]
  \centering
  % First row: Original, Otsu HSV, K-means
  \begin{subfigure}[b]{0.32\textwidth}
      \centering
      \includegraphics[trim=0 50pt 0 50pt, clip, width=\textwidth]{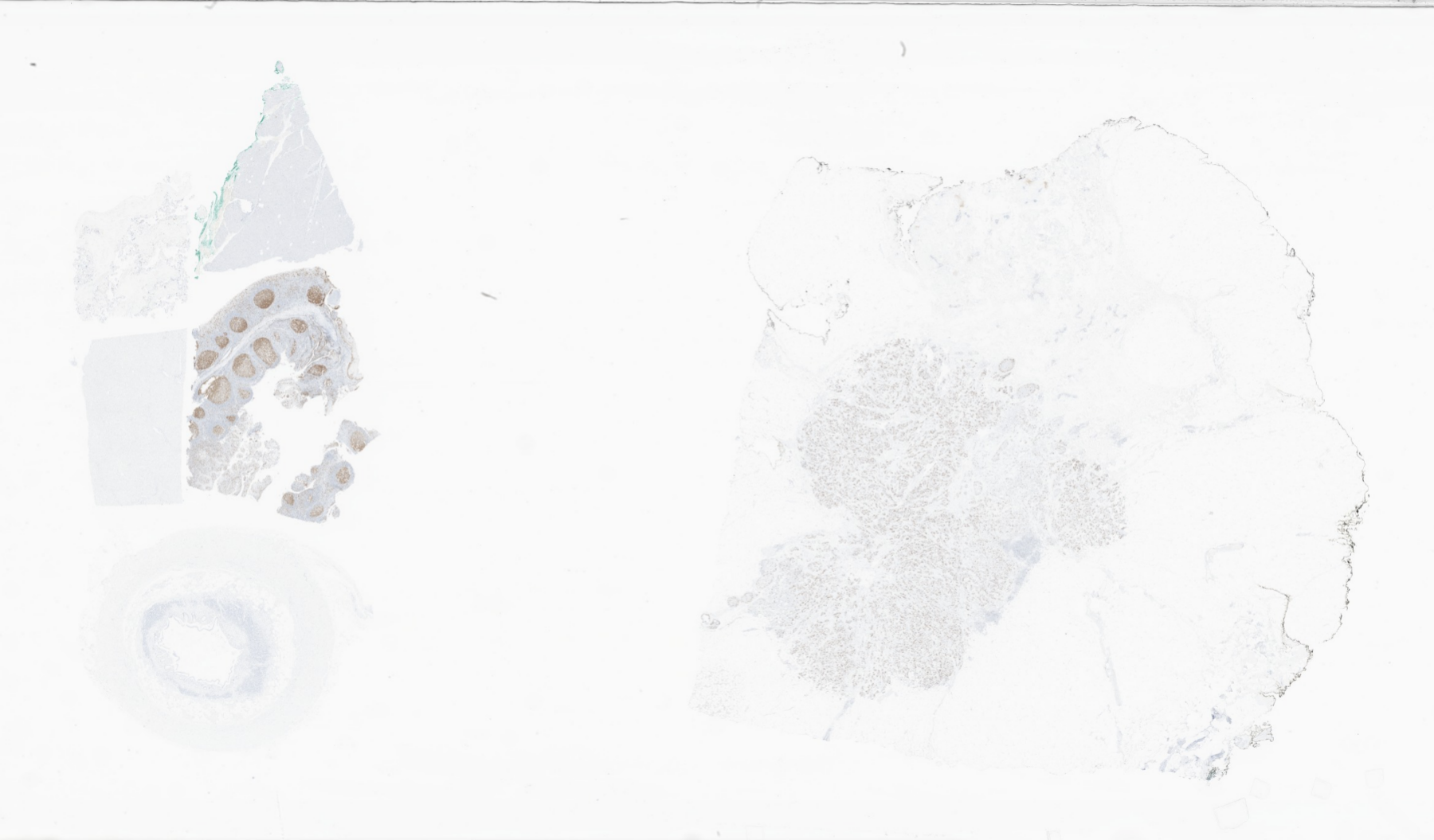}
      \caption{Original image}
      \label{fig:ki67_original}
  \end{subfigure}
  \hfill
  \begin{subfigure}[b]{0.32\textwidth}
      \centering
      \includegraphics[trim=0 50pt 0 50pt, clip, width=\textwidth]{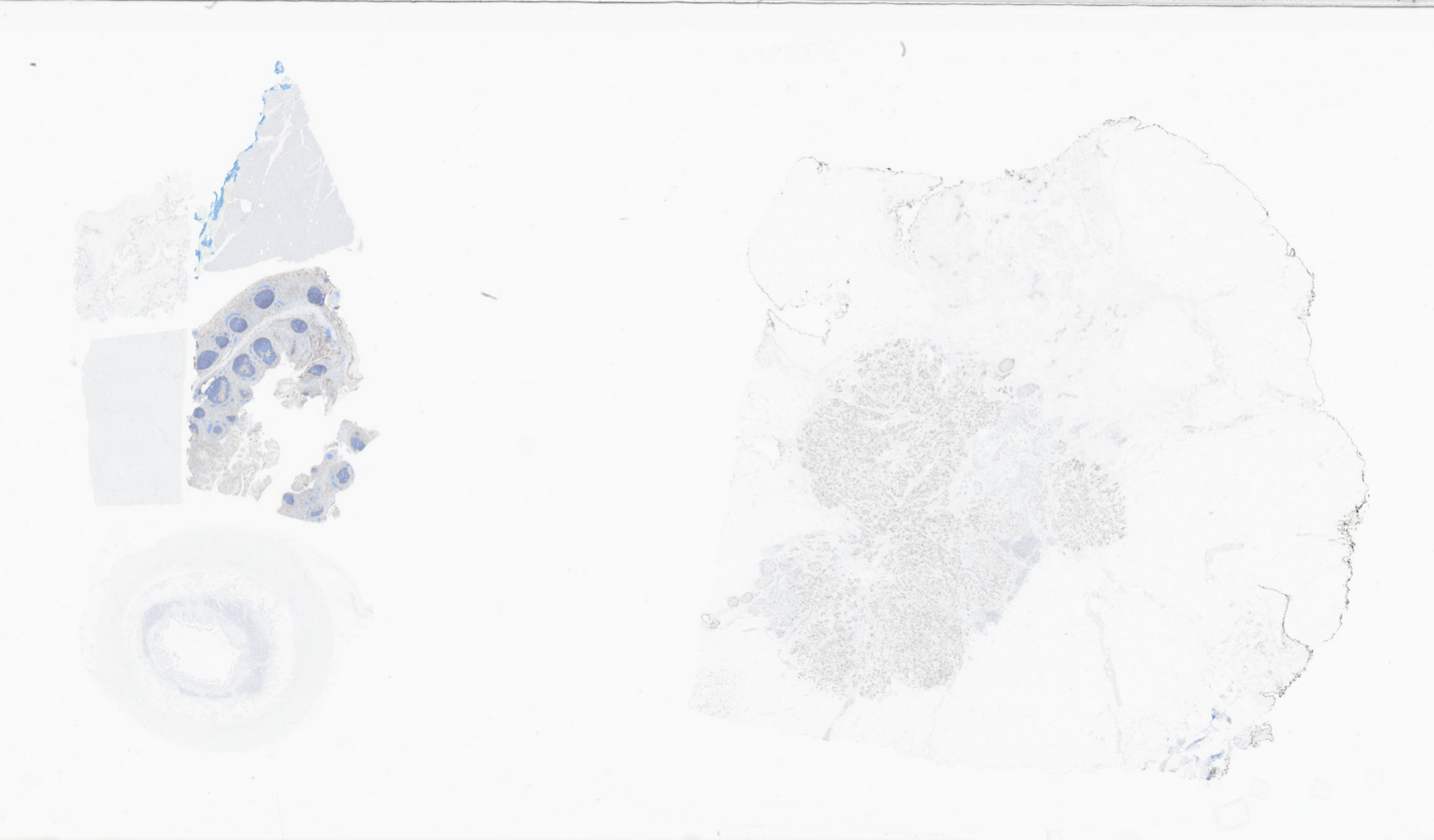}
      \caption{Otsu HSV segmentation}
      \label{fig:ki67_otsu_hsv}
  \end{subfigure}
  \hfill
  \begin{subfigure}[b]{0.32\textwidth}
      \centering
      \includegraphics[trim=0 50pt 0 50pt, clip, width=\textwidth]{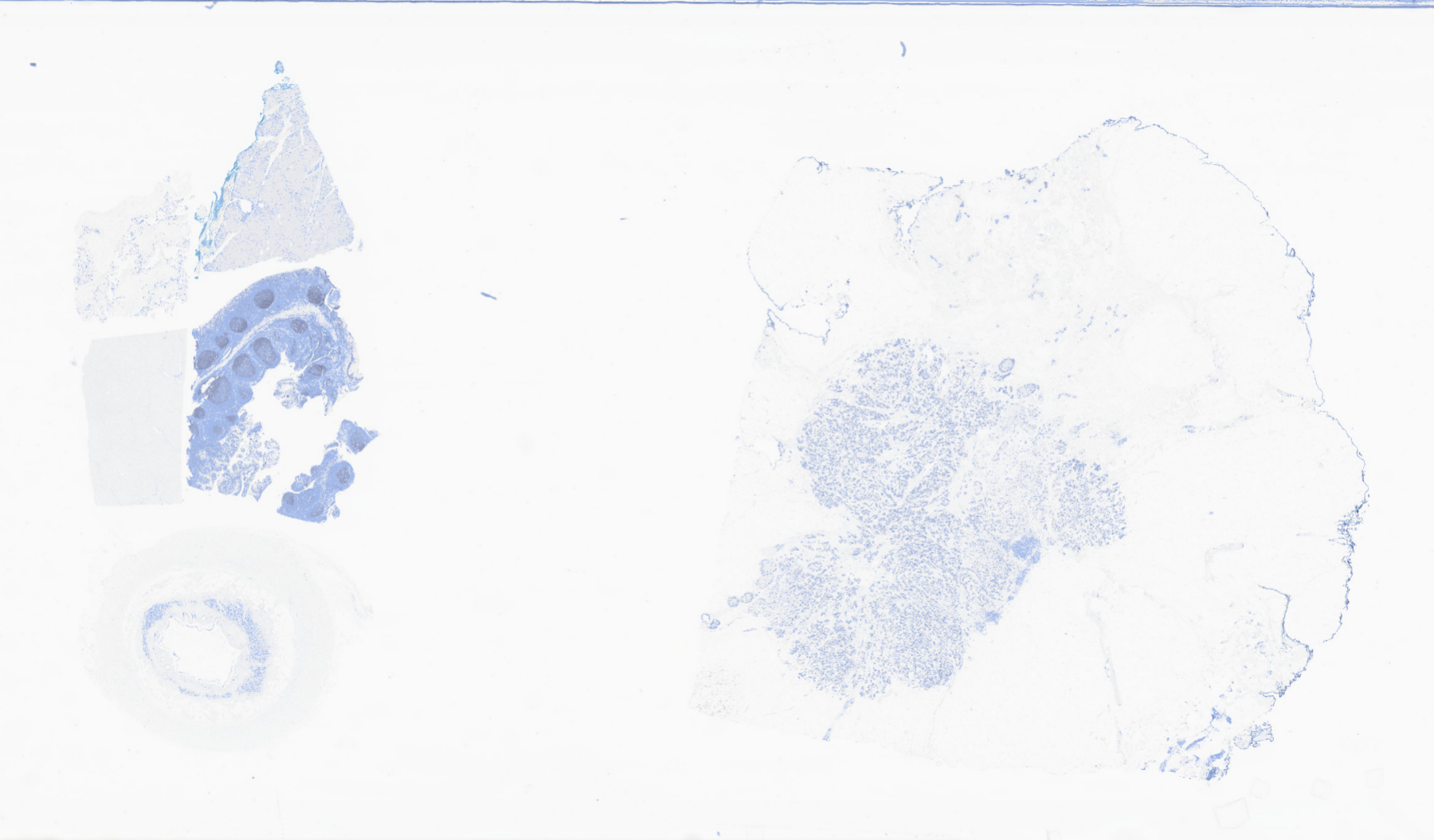}
      \caption{K-means segmentation}
      \label{fig:ki67_kmeans}
  \end{subfigure}
  \vspace{0.5em}
  % Second row: DL, Entropy, Current pipeline
  \begin{subfigure}[b]{0.32\textwidth}
      \centering
      \includegraphics[trim=0 50pt 0 50pt, clip, width=\textwidth]{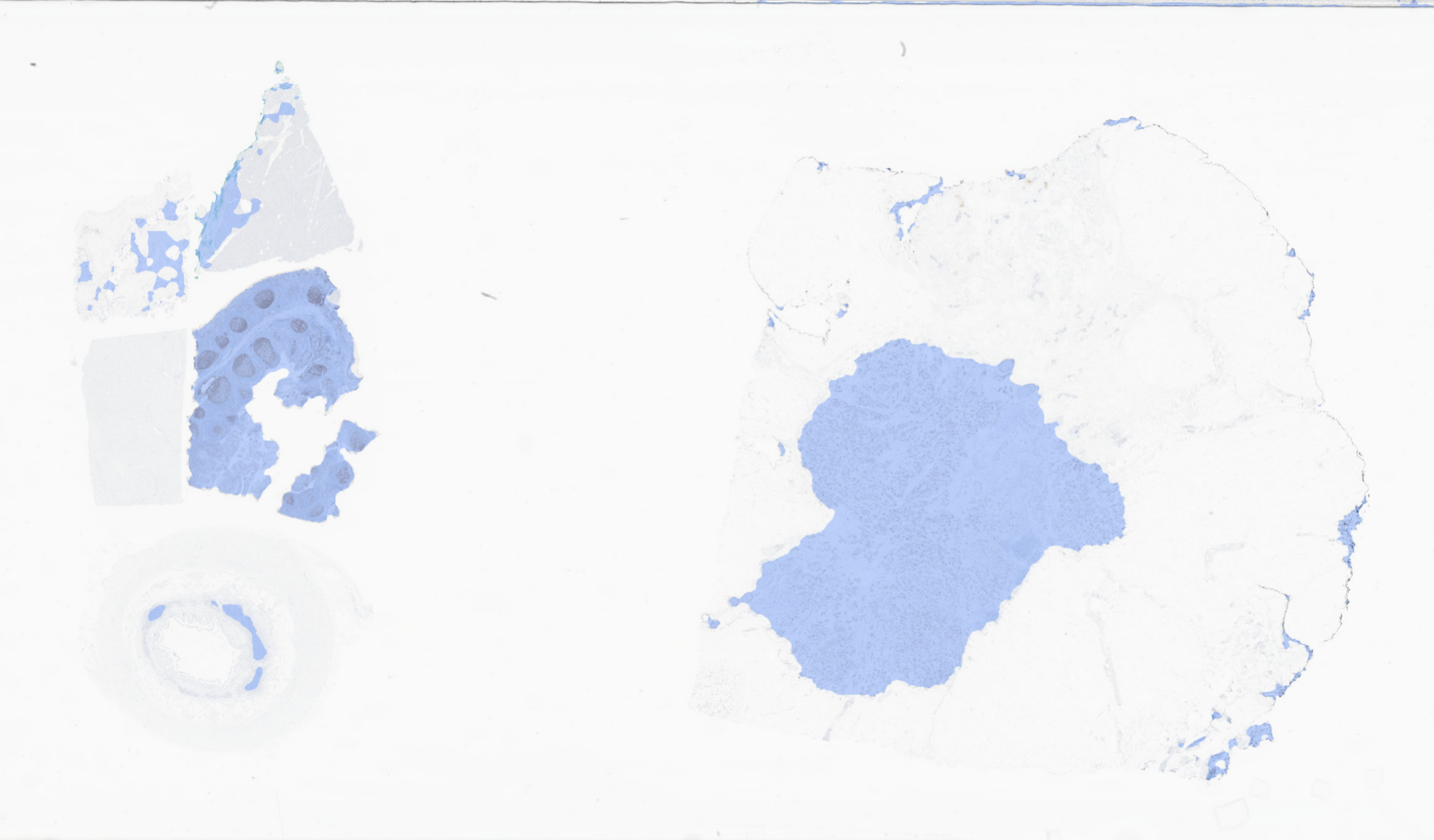}
      \caption{Deep learning-based segmentation \citep{Hoibo2026dlb}}
      \label{fig:ki67_fast}
  \end{subfigure}
  \hfill
  \begin{subfigure}[b]{0.32\textwidth}
      \centering
      \includegraphics[trim=0 50pt 0 50pt, clip, width=\textwidth]{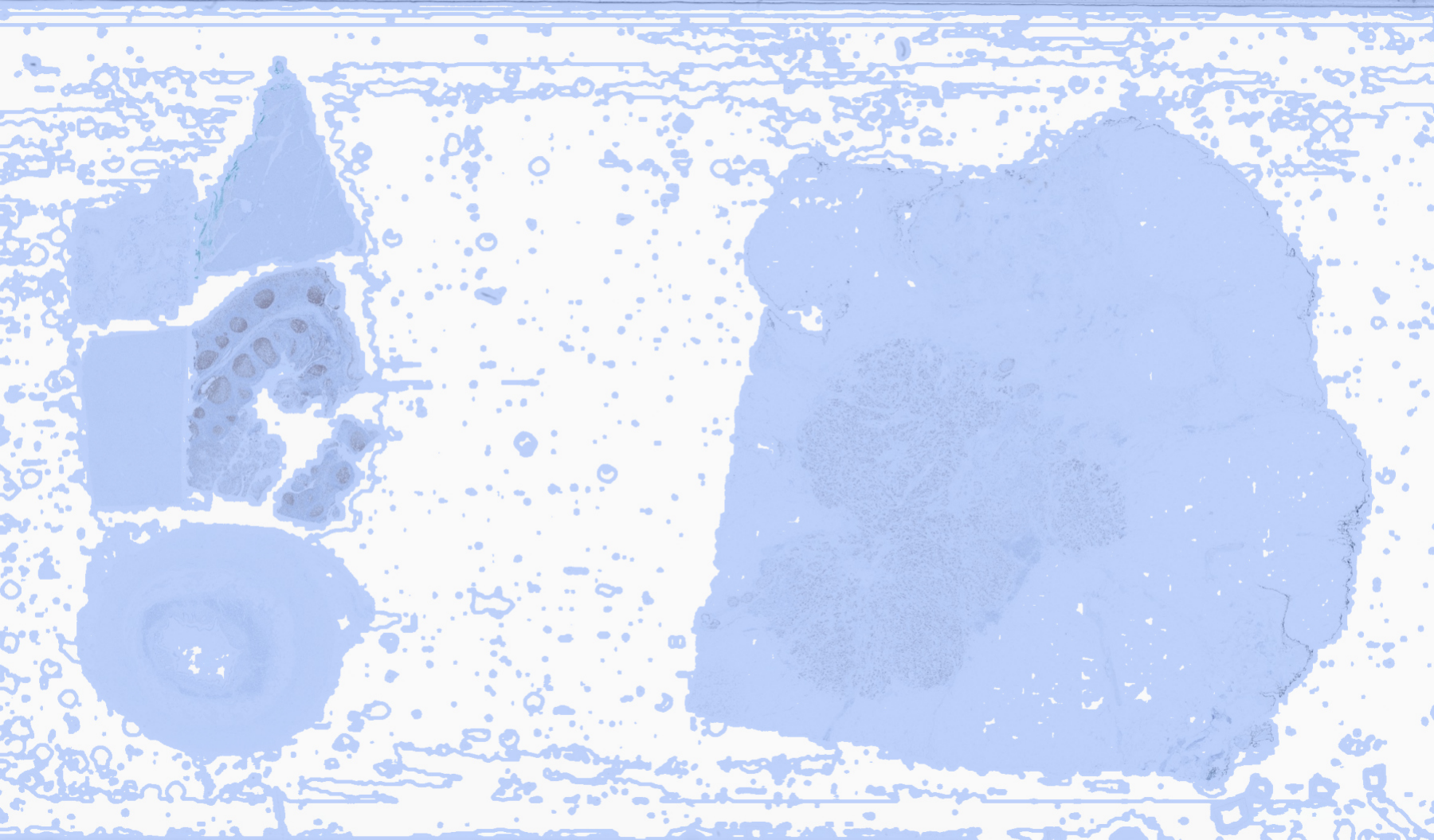}
      \caption{EntropyMasker segmentation \citep{Song2023aae}}
      \label{fig:ki67_entropy}
  \end{subfigure}
  \hfill
  \begin{subfigure}[b]{0.32\textwidth}
      \centering
      \includegraphics[trim=0 50pt 0 50pt, clip, width=\textwidth]{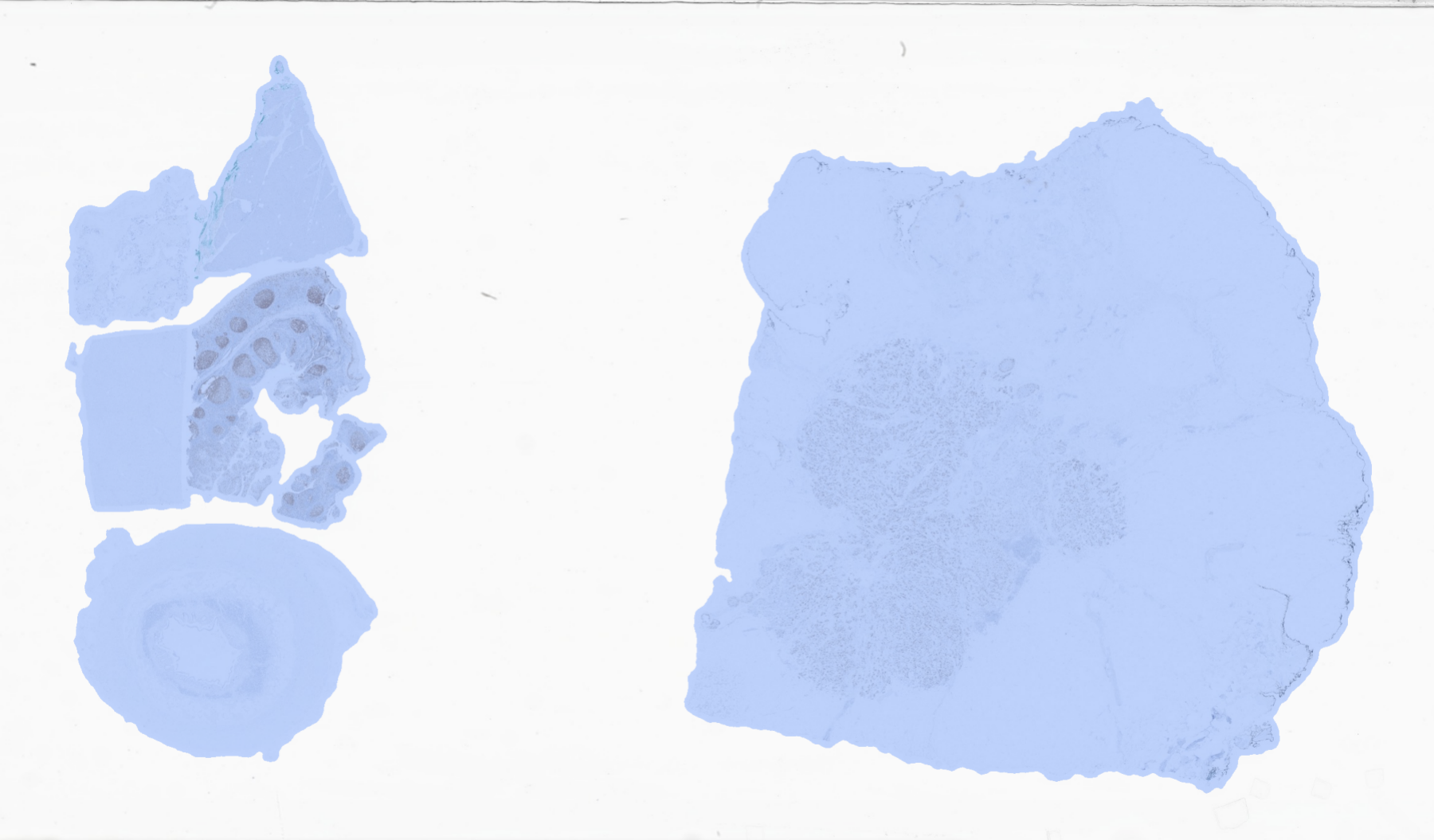}
      \caption{PEMOG segmentation}
      \label{fig:ki67_current_pipeline}
  \end{subfigure}
  \caption{Comparison of tissue segmentation methods on a WSI of a Ki-67-stained breast cancer slide with the original image (a), and segmentation results from Otsu HSV, K-means, deep learning, entropy-based, and PEMOG methods (b–f), respectively. Methods (b–d) substantially undersegment Ki-67-stained tissue, where Otsu HSV detects only strongly expressed brown Ki-67-positive nuclei, while K-means and deep learning capture slightly larger regions but miss many adipose areas with weak contrast. The EntropyMasker (e) produces numerous erroneous detections as isolated background clusters as well as false-negative gaps within the main tissue regions. In comparison, PEMOG (f) accurately segments the complete tissue regions while suppressing background artifacts despite the reduced contrast and color variability of Ki-67 staining.}
  \label{fig:ki67_segmentation_comparison}
\end{figure*}

\begin{figure*}[b!]
  \centering

  % --- Top row: Original ---
  \begin{subfigure}[t]{0.24\textwidth}
    \centering
    \includegraphics[width=\linewidth,height=3.3cm,keepaspectratio]{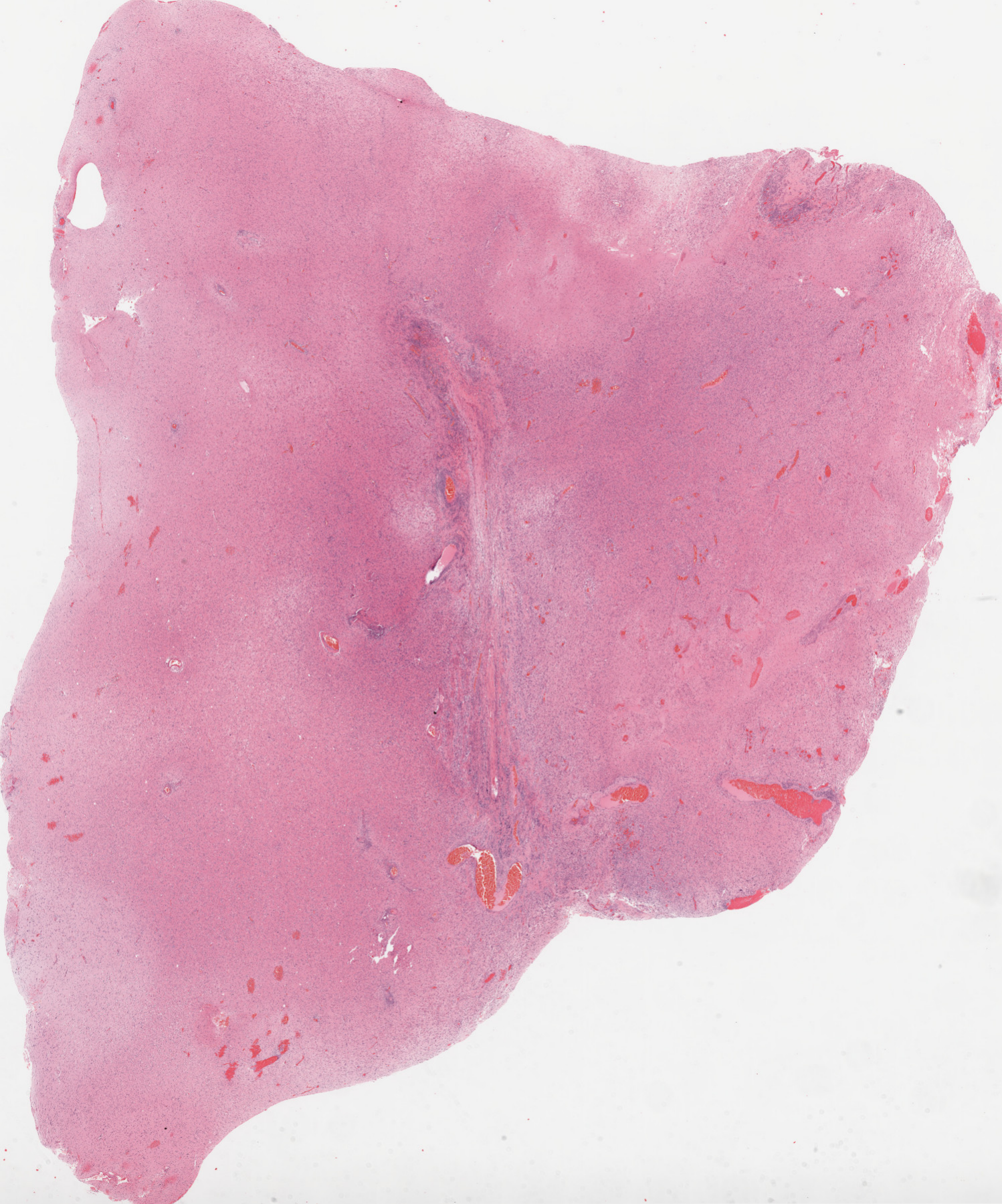}
    \caption{Brain - Original}
    \label{fig:brain_original}
  \end{subfigure}\hfill
  \begin{subfigure}[t]{0.24\textwidth}
    \centering
    \includegraphics[width=\linewidth,height=3.3cm,keepaspectratio]{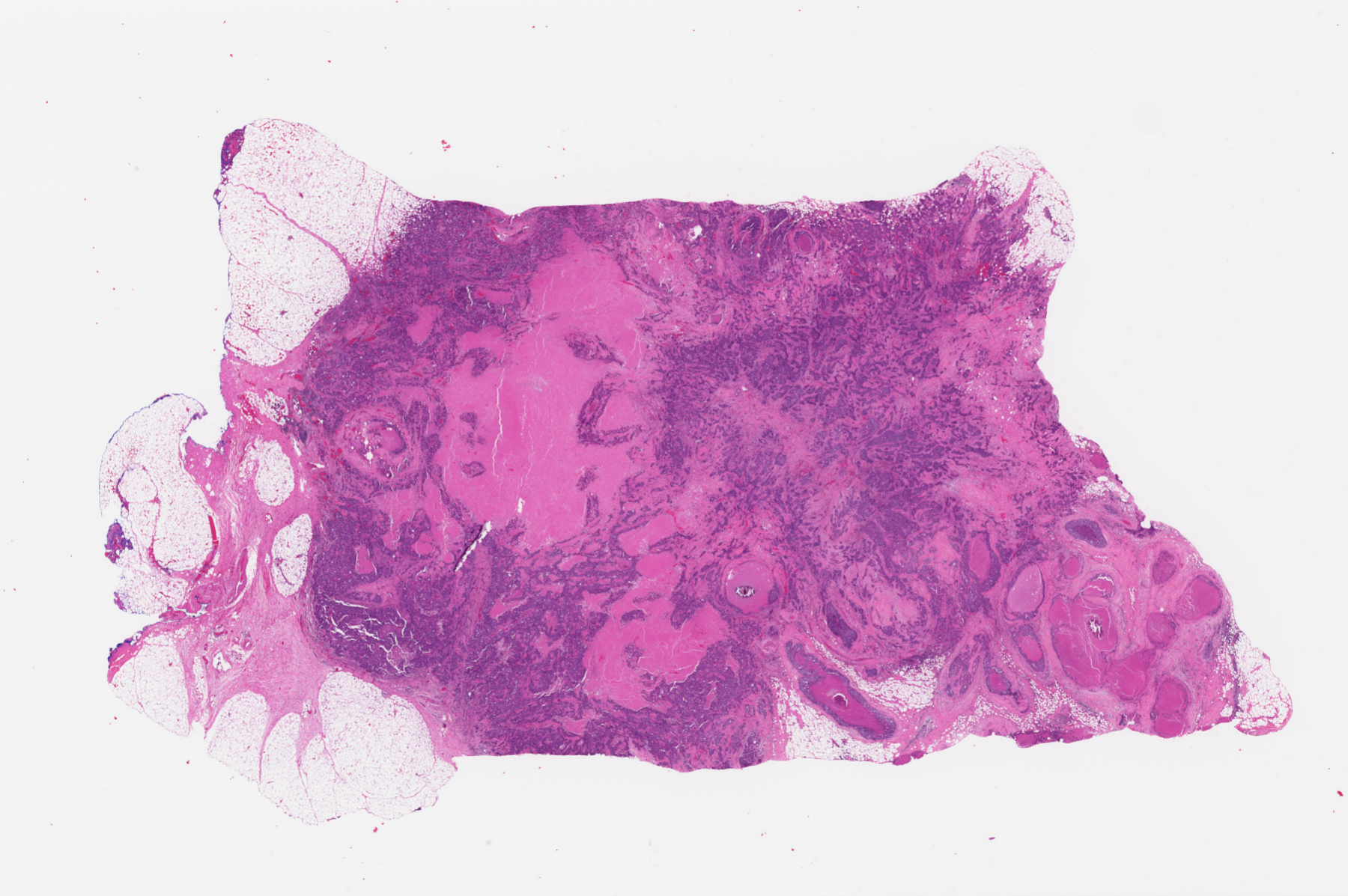}
    \caption{Breast - Original}
    \label{fig:breast_original}
  \end{subfigure}\hfill
  \begin{subfigure}[t]{0.24\textwidth}
    \centering
    \includegraphics[width=\linewidth,height=3.3cm,keepaspectratio]{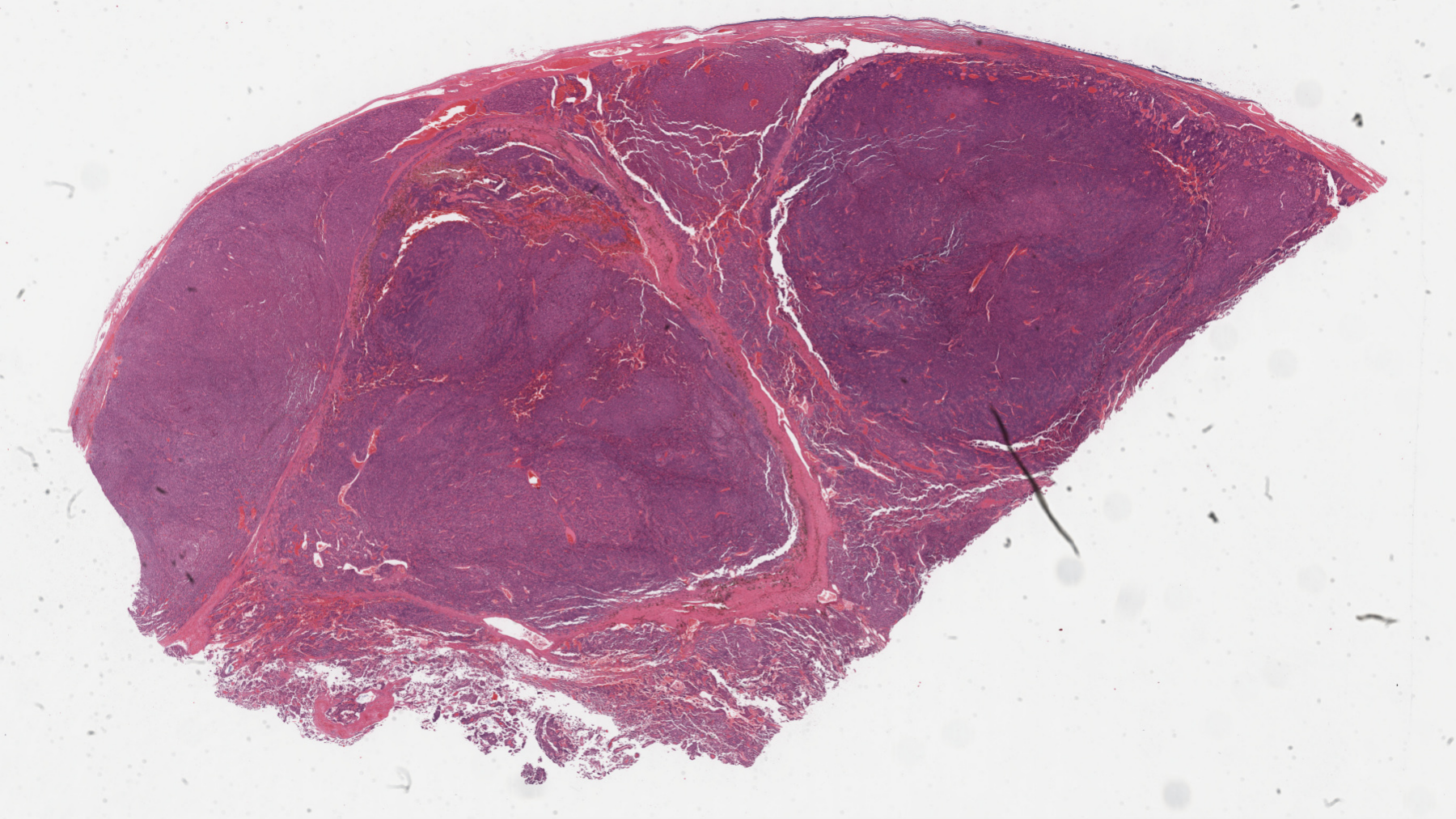}
    \caption{Kidney - Original}
    \label{fig:kidney_original}
  \end{subfigure}\hfill
  \begin{subfigure}[t]{0.24\textwidth}
    \centering
    \includegraphics[width=\linewidth,height=3.3cm,keepaspectratio]{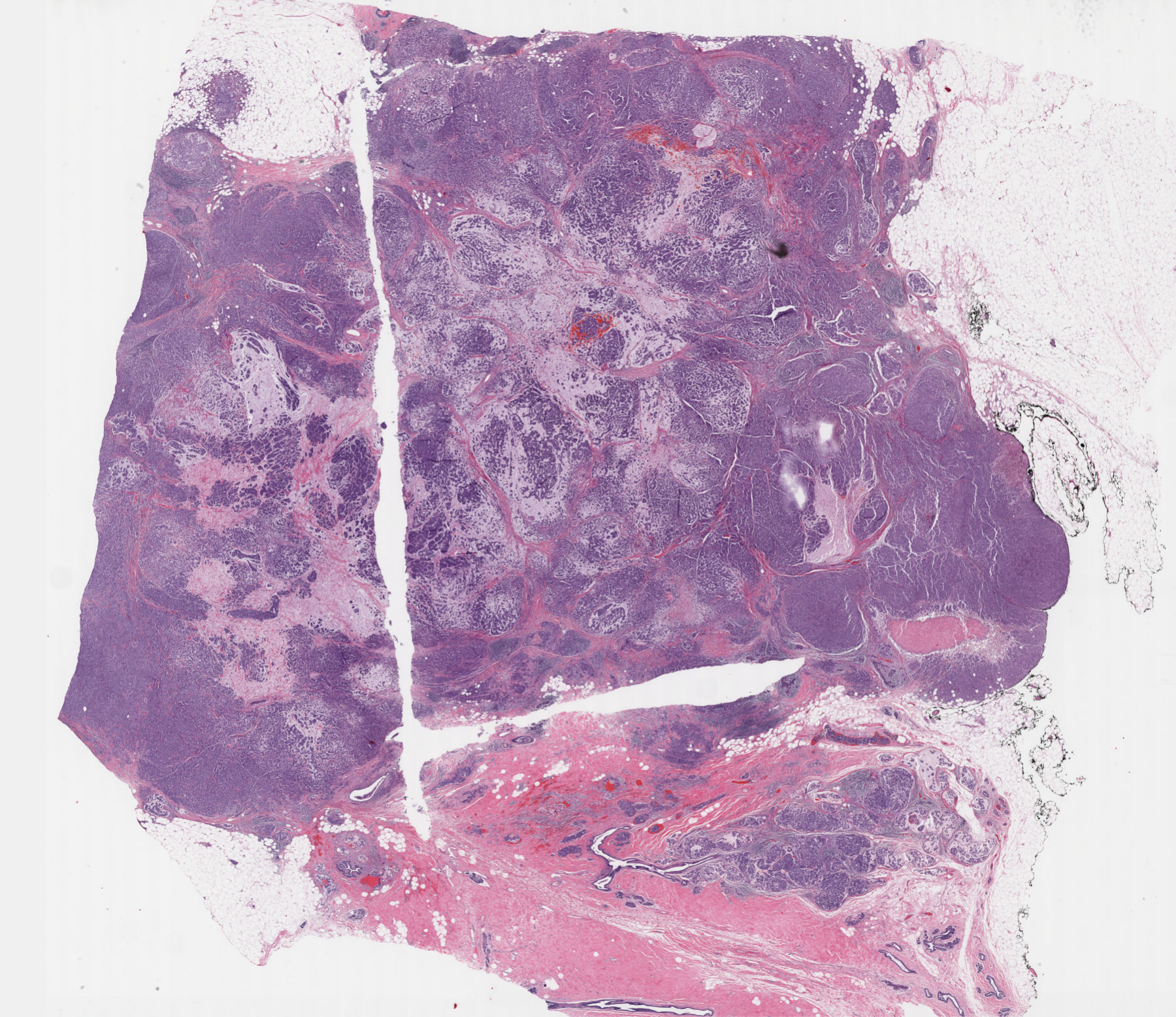}
    \caption{Lung - Original}
    \label{fig:lung_original}
  \end{subfigure}

  \vspace{0.5em}

  % --- Bottom row: Segmentation ---
  \begin{subfigure}[t]{0.24\textwidth}
    \centering
    \includegraphics[width=\linewidth,height=3.3cm,keepaspectratio]{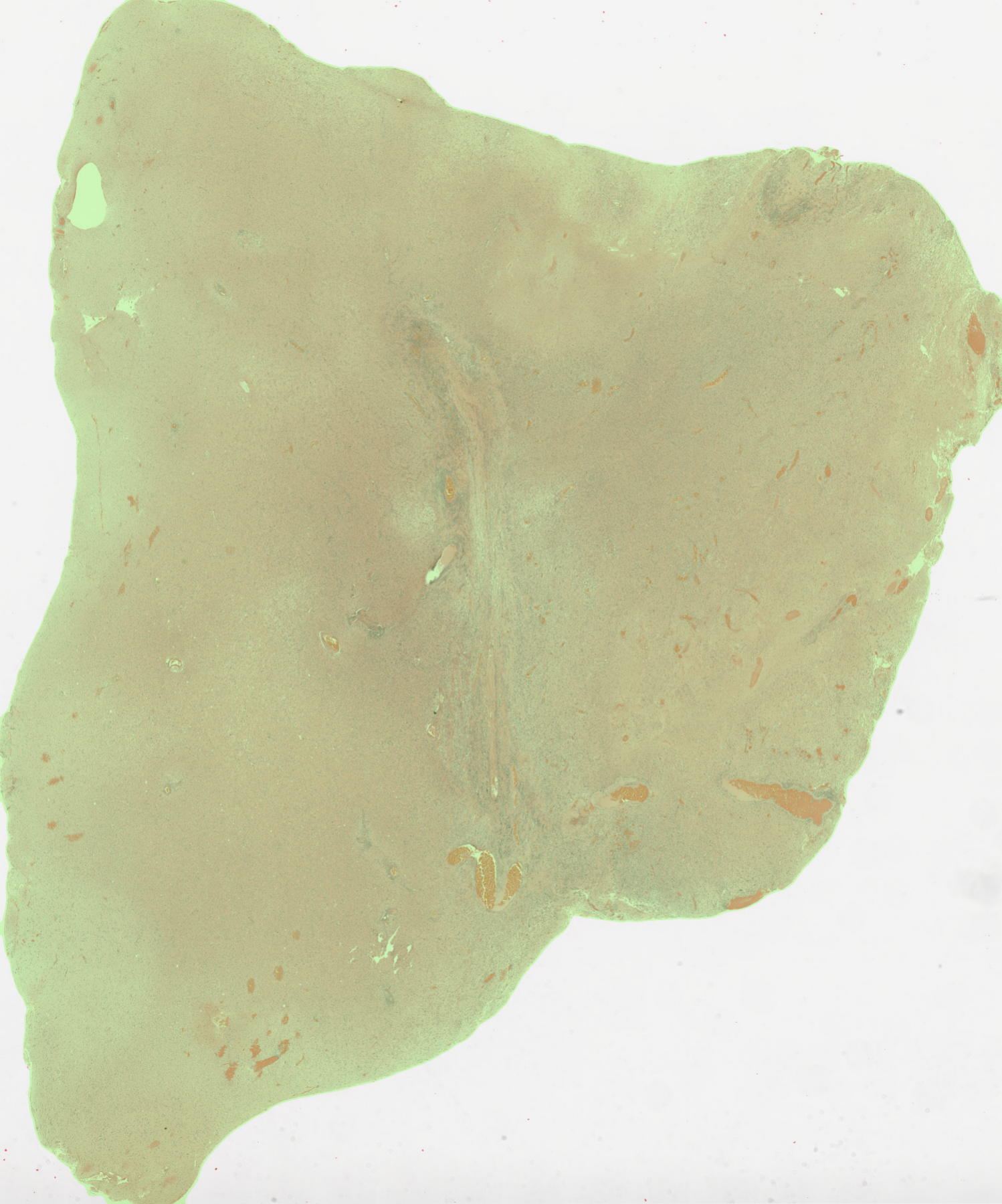}
    \caption{Brain - Segmentation}
    \label{fig:brain_segmentation}
  \end{subfigure}\hfill
  \begin{subfigure}[t]{0.24\textwidth}
    \centering
    \includegraphics[width=\linewidth,height=3.3cm,keepaspectratio]{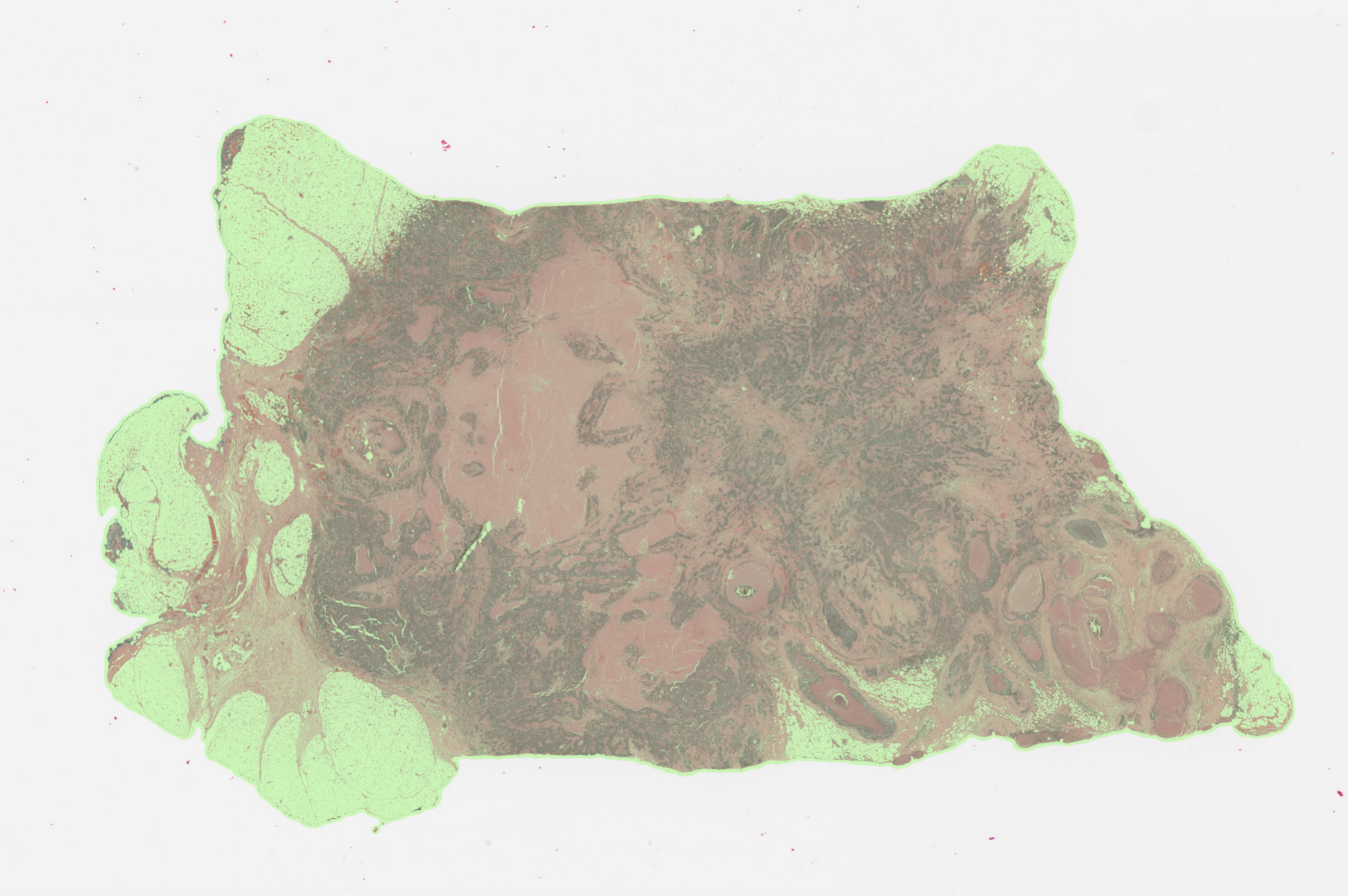}
    \caption{Breast - Segmentation}
    \label{fig:breast_segmentation}
  \end{subfigure}\hfill
  \begin{subfigure}[t]{0.24\textwidth}
    \centering
    \includegraphics[width=\linewidth,height=3.3cm,keepaspectratio]{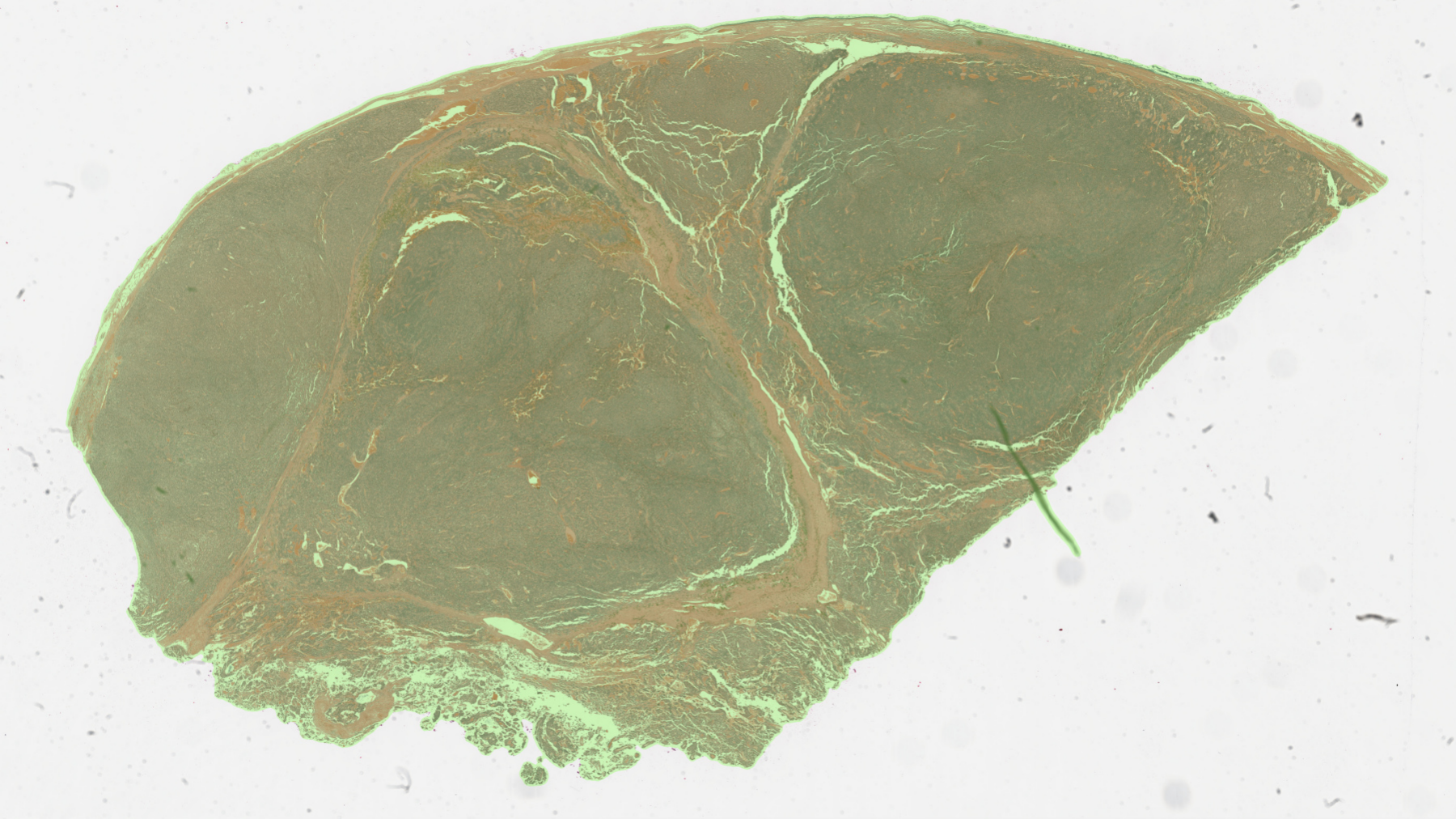}
    \caption{Kidney - Segmentation}
    \label{fig:kidney_segmentation}
  \end{subfigure}\hfill
  \begin{subfigure}[t]{0.24\textwidth}
    \centering
    \includegraphics[width=\linewidth,height=3.3cm,keepaspectratio]{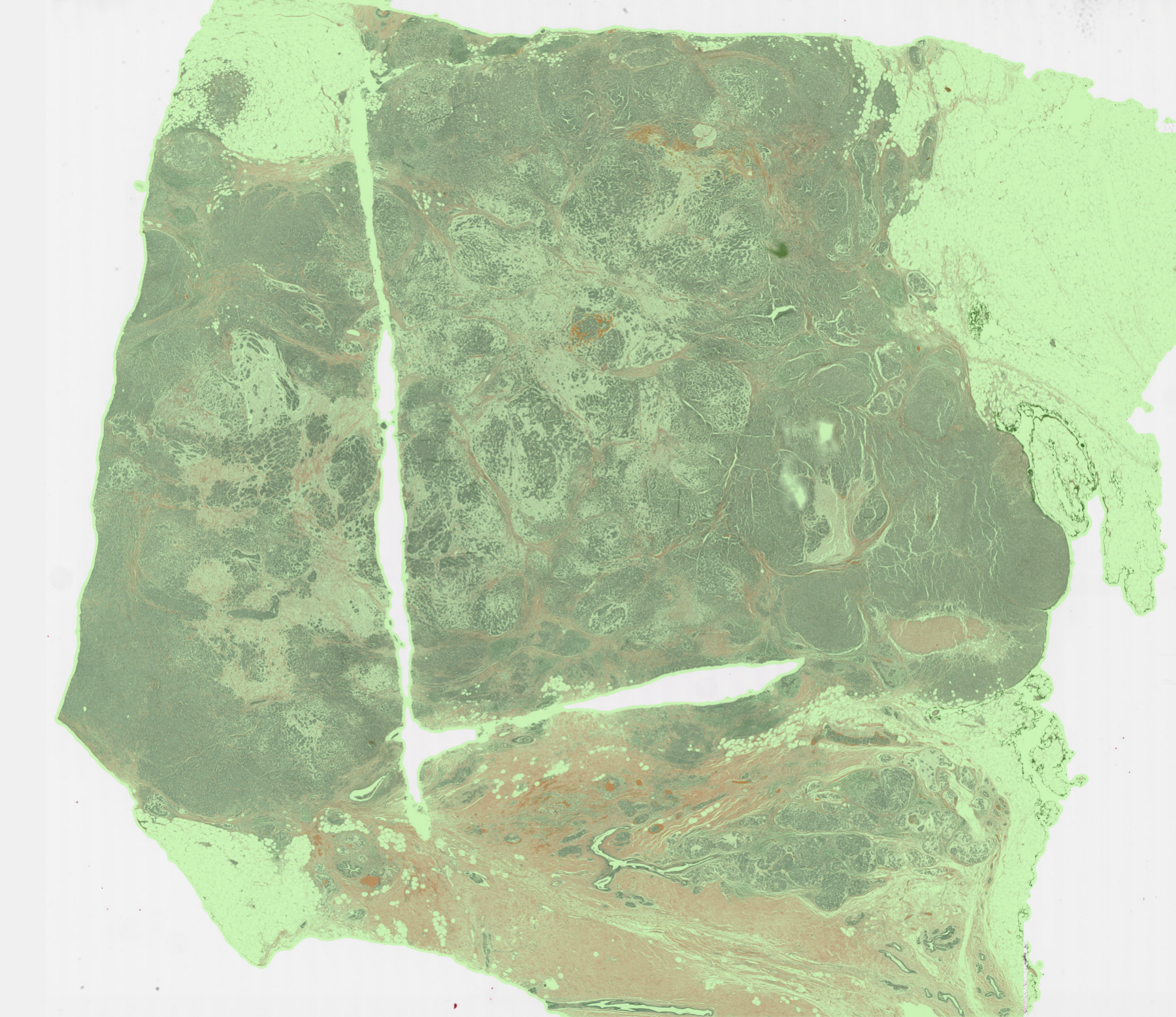}
    \caption{Lung - Segmentation}
    \label{fig:lung_segmentation}
  \end{subfigure}

  \caption{Generalizability of the PEMOG tissue segmentation across different tissue types. The top row shows original whole slide images from four organs (brain, breast, kidney, and lung), while the bottom row displays the corresponding tissue segmentation masks as green overlays generated using the proposed PEMOG pipeline.}
  \label{fig:tissue_segmentation_organs}
\end{figure*}

\subsubsection{H\&E-Stained Tissue Segmentation}
Most WSIs are derived from H\&E-stained slides because this stain is routinely used in clinical pathology, making H\&E images a standard benchmark for tissue segmentation methods. For visual comparison, one randomly selected slide is shown in Fig.~\ref{fig:he_segmentation_comparison}, alongside with tissue masks generated by different segmentation methods, including the proposed PEMOG approach. 

The Otsu HSV, K-means, and deep learning-based approaches exhibit substantial undersegmentation, resulting in tissue loss. The EntropyMasker produces numerous false positives, expressed as small isolated clusters surrounding the main tissue, in addition to false negative gaps within the primary tissue area. In contrast, the PEMOG pipeline accurately segments the main tissue clusters while effectively suppressing background fragments.

\subsubsection{Ki-67-Stained Tissue Segmentation}
To additionally evaluate performance on other staining protocols, the same set of tissue segmentation methods was applied to Ki-67-stained WSIs. Compared to H\&E, IHC staining exhibits lower tissue-background contrast and different color characteristics, causing tissue and background regions to appear more similar and making segmentation more challenging. This provides a complementary and more demanding test case for assessing method robustness. To illustrate the performance of the proposed PEMOG approach in comparison with other state-of-the-art methods, a qualitative example is shown in Fig.~\ref{fig:ki67_segmentation_comparison}.

Visual inspection of all 170 Ki-67 WSIs confirmed predominantly accurate segmentation. A small subset showed oversegmentation, with tissue regions erroneously fused to nearby background artifacts, as discussed later in Section~\ref{subsec:limitations}. 

The Otsu HSV, K-means, and DL-based approaches exhibit substantial undersegmentation in Ki-67-stained tissue and fail to detect weakly stained regions. However, it should be noted that the DL model was solely trained on WSIs of H\&E-stained slides. The EntropyMasker produces numerous false positives, expressed as small isolated clusters surrounding the main tissue and large false negative gaps within the primary tissue area. In contrast, the PEMOG pipeline accurately segments the main tissue clusters while suppressing background fragments despite the reduced overall contrast and color variability inherent to immunohistochemical Ki\mbox{-}67 staining.

\subsubsection{Tissue Segmentation Across Multiple Organs}
To assess generalizability across tissue types, the proposed segmentation pipeline is applied to WSIs from multiple organs. Visual results are shown in Fig.~\ref{fig:tissue_segmentation_organs} for brain, breast, kidney, and lung tissue, covering a range of morphological structures and tissue densities. This publicly available data is described in Section~\ref{subsec:data_digitalSlideArchive}.

\subsection{Runtime Analysis}
\begin{figure*}[t]
\centering
\includegraphics[width=0.9\textwidth]{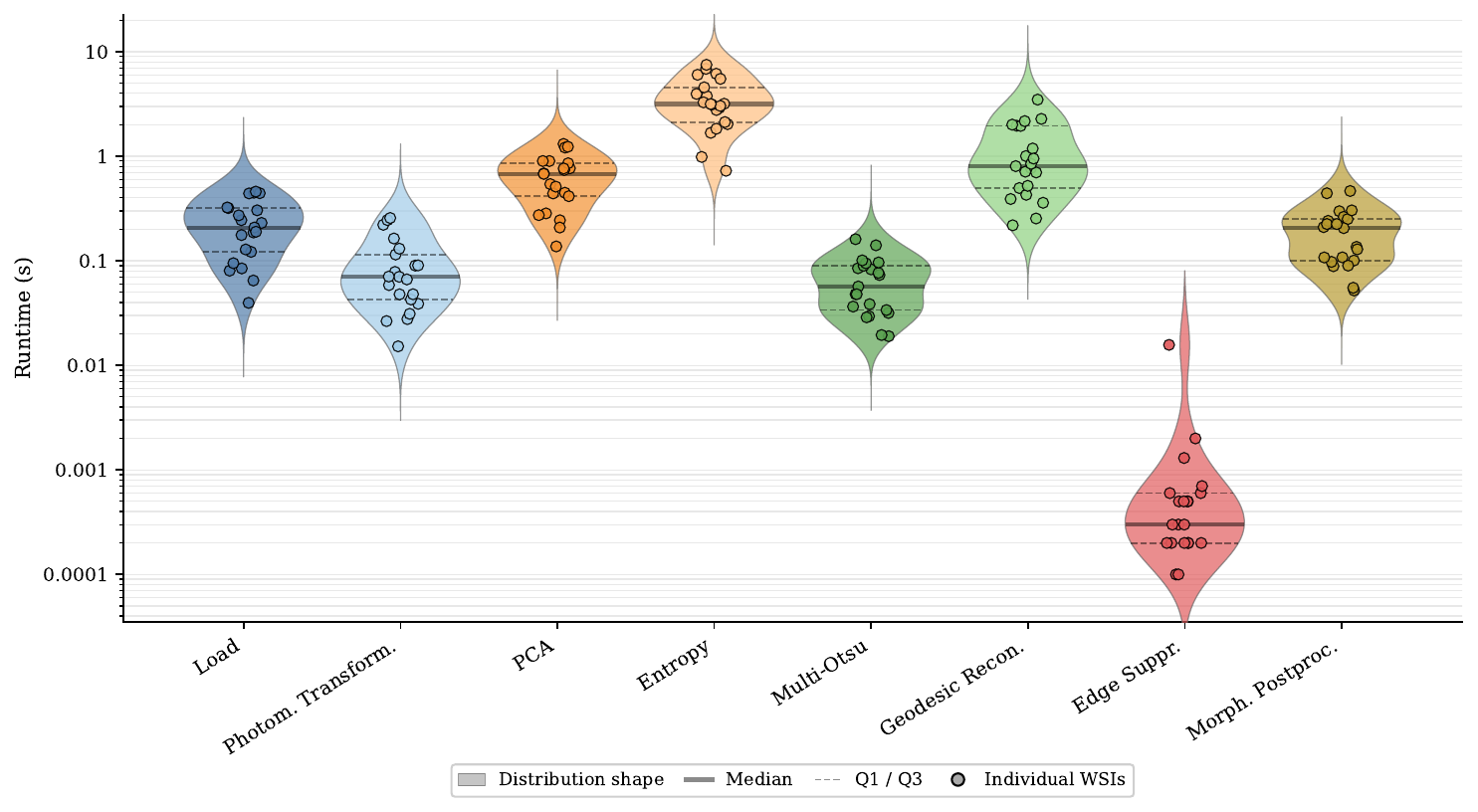}
\caption{Per-stage runtime distributions of the PEMOG pipeline ($n = 21$ WSIs), displayed on a logarithmic scale. Each violin represents the empirical density estimated by Gaussian kernel density estimation on log-transformed values. The horizontal black line marks the median, dashed horizontal lines the first and third quartiles, and individual WSIs are overlaid as points with small horizontal offsets to avoid overlap. The entropy computation dominates runtime, accounting for a mean of $60.3\%$ of total processing time, followed by geodesic reconstruction ($18.9\%$).}
\label{fig:pemog_violin}
\end{figure*}

At the lowest resolution pyramid level, PEMOG processed all 21 WSIs from the annotated dataset described in Section~\ref{subsec:data_annotated} with a mean runtime of $5.93 \pm 2.91$ seconds per slide on a single CPU core (Table~\ref{tab:pemog_runtime}). A stage-wise breakdown of the pipeline runtime is shown in Fig.~\ref{fig:pemog_violin}. The entropy computation dominated the processing time, accounting for $60.3\%$ of the total runtime, followed by geodesic reconstruction ($18.9\%$) and PCA ($10.9\%$). The remaining five stages collectively contributed less than $7\%$ of the overall runtime. Runtime scaled approximately linearly with input resolution, as illustrated in Fig.~\ref{fig:pemog_resolution_scatter}, which shows a strong linear association between image size and processing time (Pearson correlation coefficient $r = 0.985$). 

\begin{table}[h]
\centering
\caption{PEMOG pipeline runtime and input resolution statistics across $n = 21$ WSIs. All runtimes were measured on an Intel Core i7-11800H. The large standard deviations reflect inherent slide-to-slide variation in tissue area and image resolution rather than measurement noise, as evidenced by the strong linear relationship between runtime and input size, with a Pearson correlation coefficient of $r = 0.985$.}
\label{tab:pemog_runtime}

\setlength{\tabcolsep}{6pt}

\begin{tabular}{lrr}
\toprule
\textbf{Metric} & \textbf{Mean $\pm$ std} & \textbf{Min / Max} \\
\midrule

Runtime (s) 
& $5.93 \pm 2.91$ 
& $1.38$ / $12.03$ \\

Resolution (MP) 
& $5.16 \pm 2.57$ 
& $1.49$ / $10.85$ \\

\bottomrule
\end{tabular}

\end{table}

\setcounter{figure}{9}
\begin{figure*}[b!]
  \centering
  \begin{subfigure}[t]{0.3\textwidth}
    \centering
    \includegraphics[width=\linewidth]{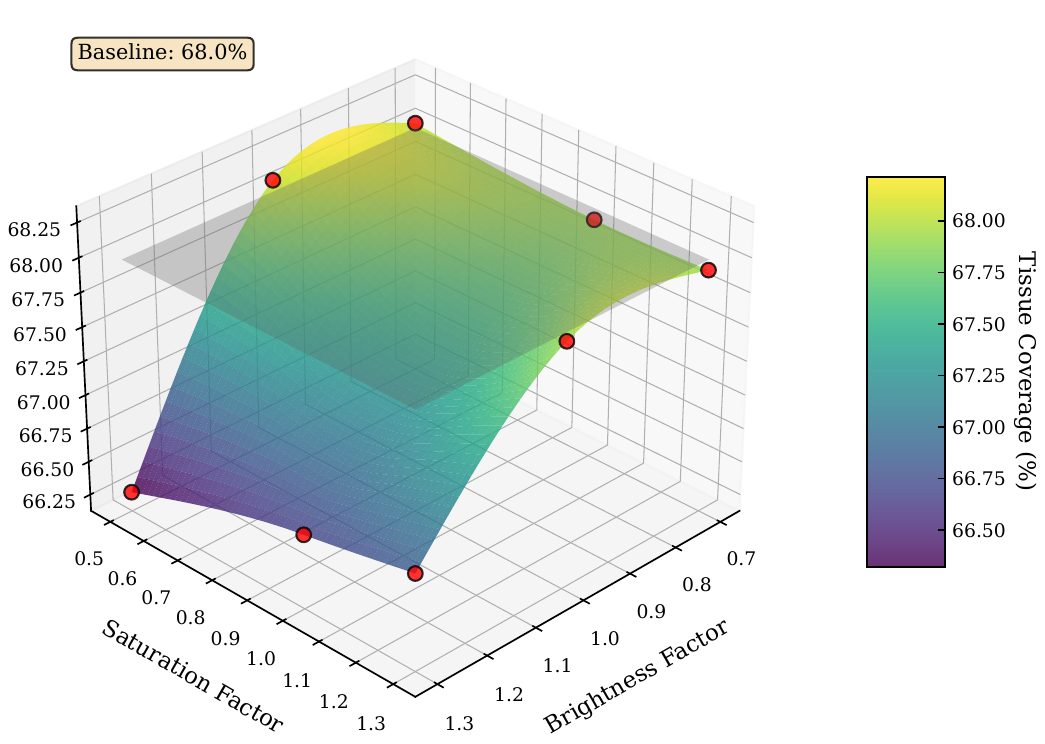}
    \caption{Brightness × Saturation}
    \label{fig:3d_surface_bright_sat}
  \end{subfigure}
  \hfill
  \begin{subfigure}[t]{0.3\textwidth}
    \centering
    \includegraphics[width=\linewidth]{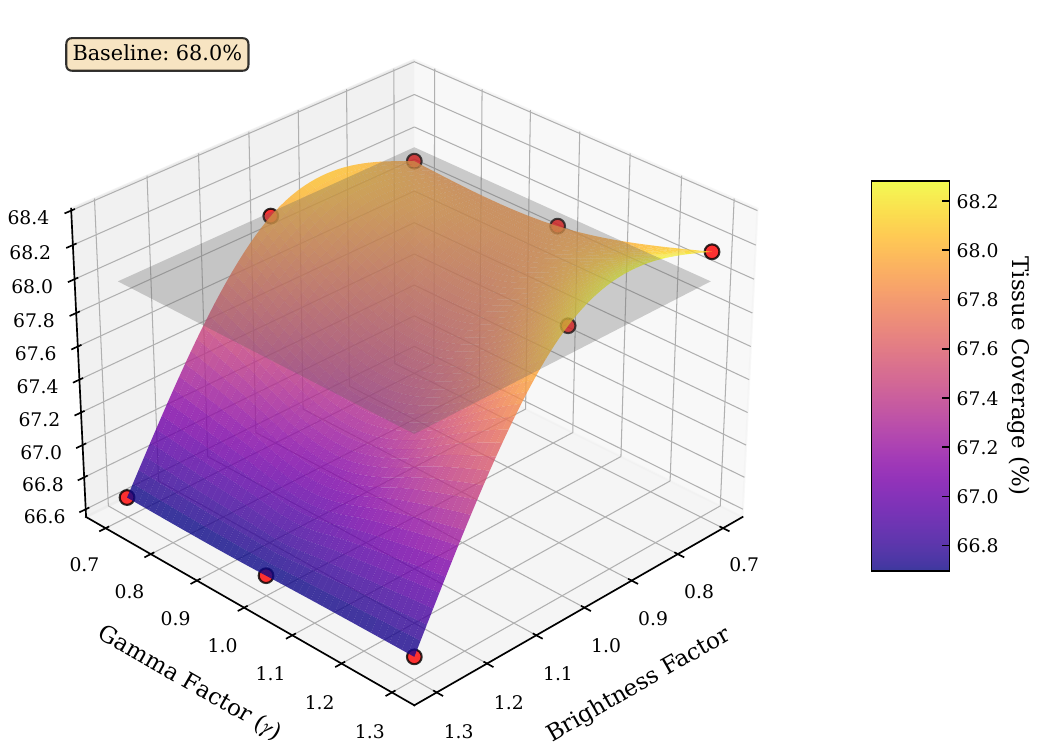}
    \caption{Brightness × Gamma}
    \label{fig:3d_surface_bright_gamma}
  \end{subfigure}
  \hfill
  \begin{subfigure}[t]{0.3\textwidth}
    \centering
    \includegraphics[width=\linewidth]{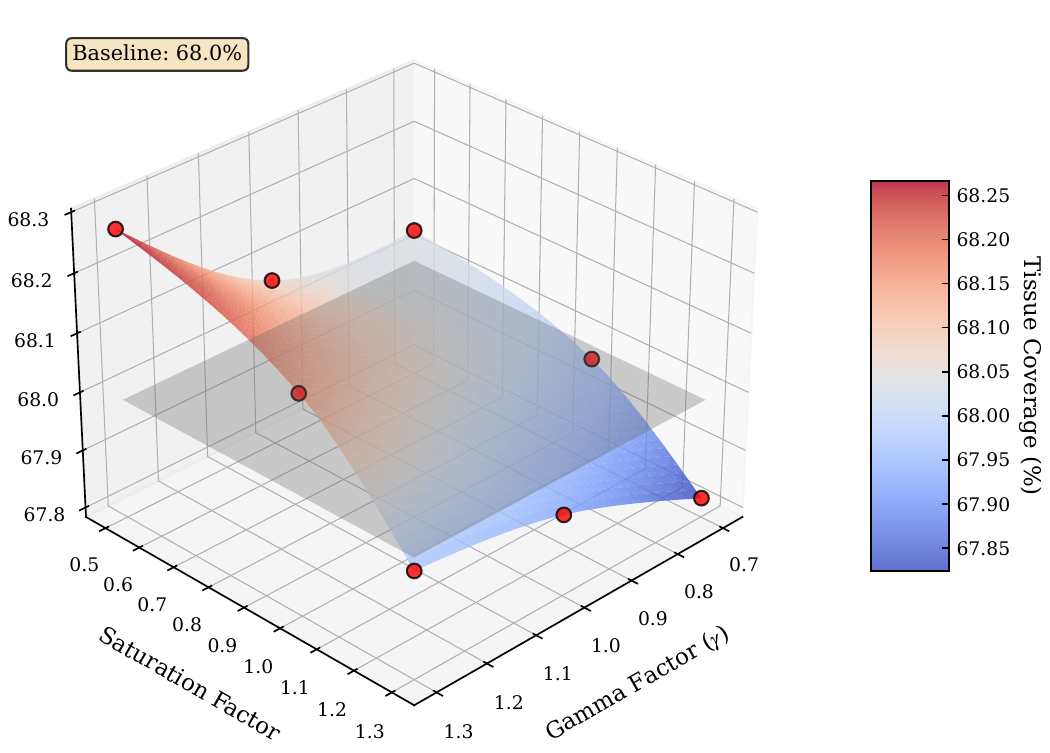}
    \caption{Gamma × Saturation}
    \label{fig:3d_surface_sat_gamma}
  \end{subfigure}
  \caption{Three-dimensional robustness surfaces for pairwise photometric perturbations. The z-axis shows tissue coverage percentage. Red points indicate measured values, while the smooth surfaces represent cubic interpolation. The gray plane indicates the baseline tissue coverage (68.0\%).}
  \label{fig:3d_robustness_surfaces}
\end{figure*}

\setcounter{figure}{8}
\begin{figure}[htb!]
\centering
\includegraphics[width=0.9\columnwidth]{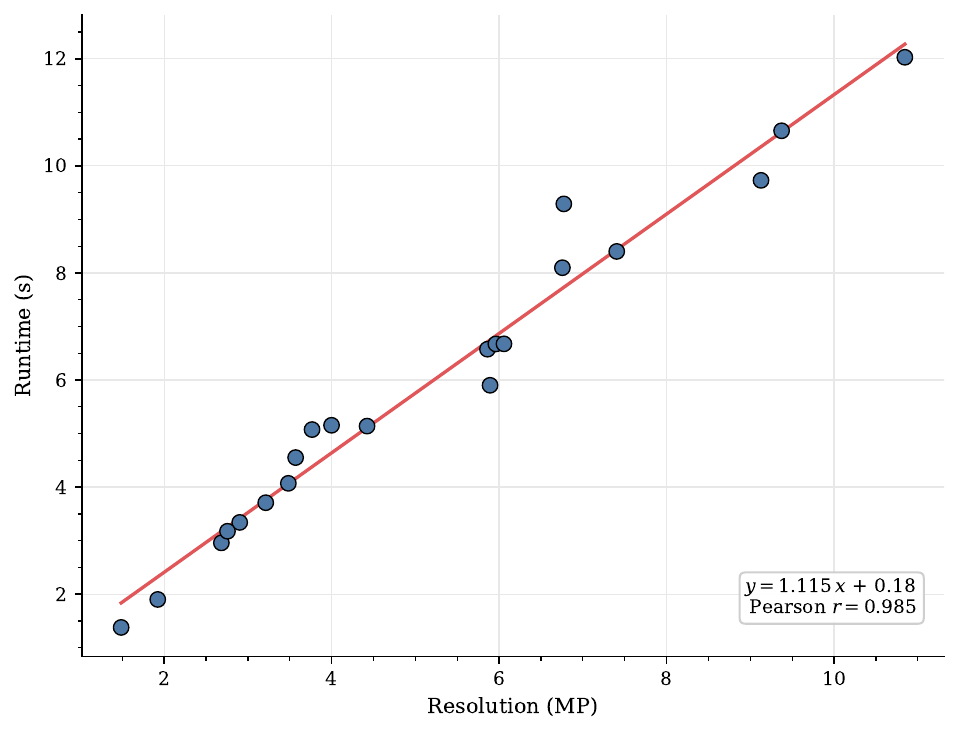}
\caption{Total wall-clock runtime of the PEMOG pipeline as a function of input image size ($n = 21$ WSIs). Each point represents one slide, while the red line shows the ordinary least-squares regression fit, annotated with the regression equation and Pearson $r$, indicating the strength of the linear association between image resolution and processing time.}
\label{fig:pemog_resolution_scatter}
\end{figure}

\setcounter{figure}{11}
\begin{figure*}[b!]
  \centering
  \includegraphics[width=0.95\linewidth]{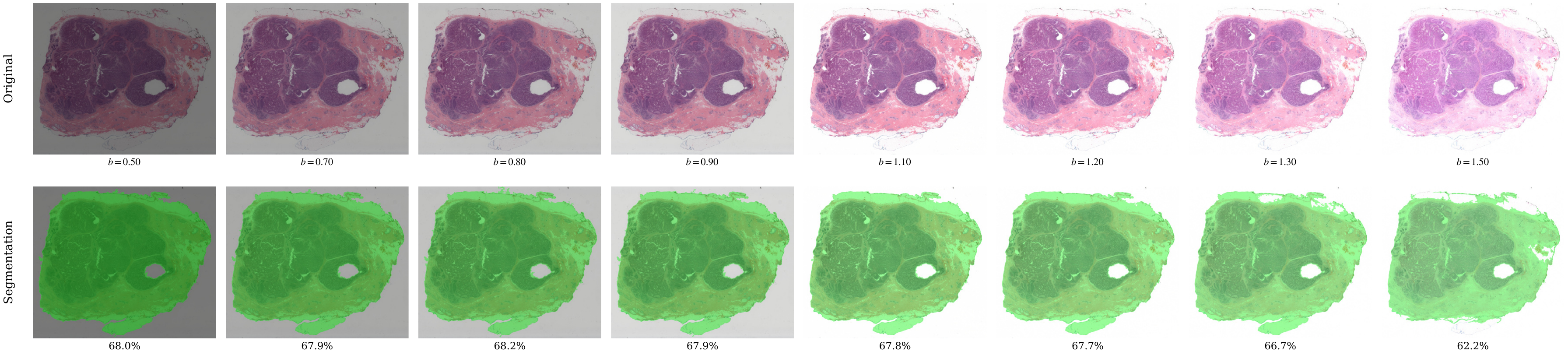}
  \caption{Brightness progression gallery demonstrating segmentation robustness across brightness scaling factors $b \in [0.50, 1.50]$. Top row: original perturbed images with brightness parameters shown below. Bottom row: corresponding tissue segmentation masks (green overlay) with coverage percentages, where the benchmark coverage at $b=1$ is 68\%. The algorithm exhibits degradation at increased brightness values ($b > 1.3$), particularly affecting adipose tissue detection.}
  \label{fig:brightness_progression}
\end{figure*}

\setcounter{figure}{10}
\begin{figure}[t!]
  \centering
  \includegraphics[width=\linewidth]{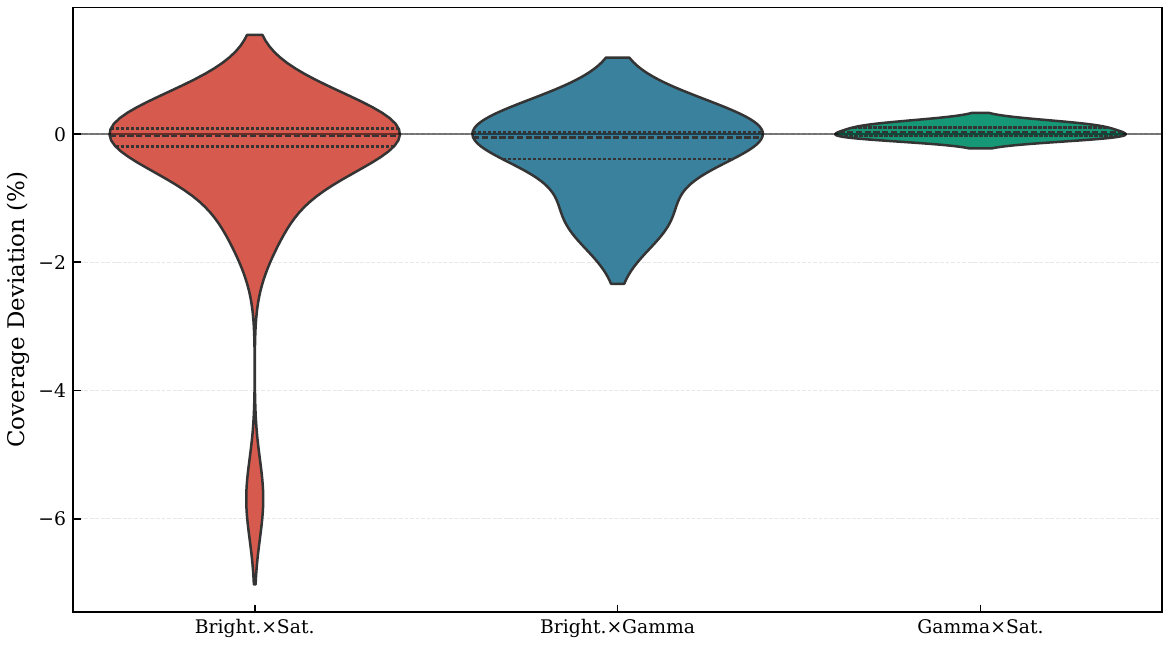}
  \caption{Distribution of coverage deviations (\%) showing oversegmentation (positive) and undersegmentation (negative) caused by pairwise interactions between brightness, saturation, and gamma parameters. Reference line at zero indicates baseline performance.}
  \label{fig:sensitivity}
\end{figure}

\setcounter{figure}{12}
\begin{figure*}[t!]
\centering
\includegraphics[width=0.95\linewidth]{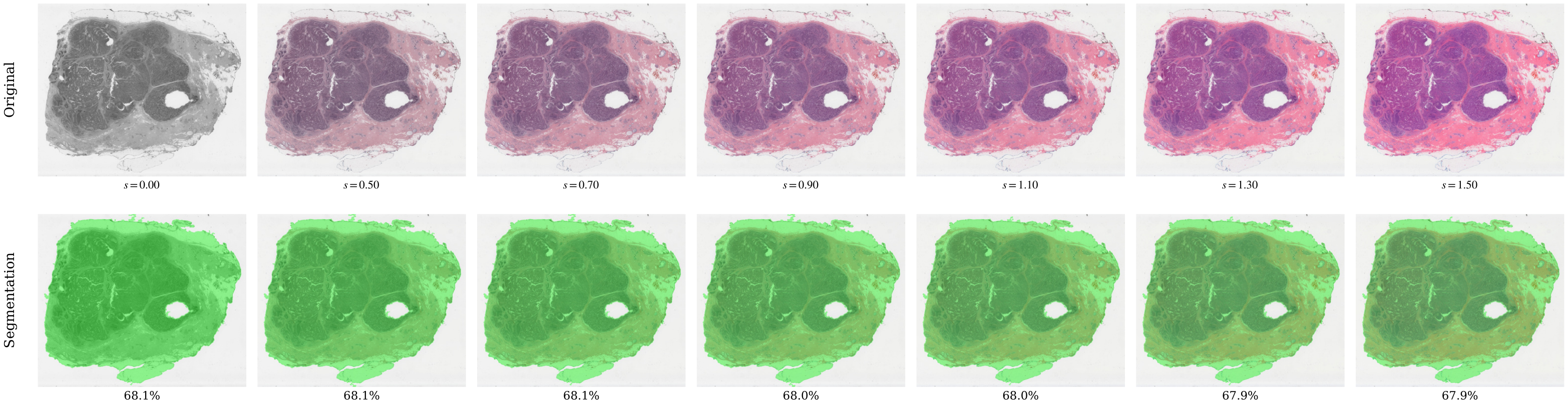}
\caption{Saturation progression gallery demonstrating segmentation robustness across saturation factors $s \in [0.0, 1.5]$, where $s=0$ yields grayscale and $s>1.0$ increases color intensity. Top row: original perturbed images with saturation parameters shown below. Bottom row: corresponding tissue segmentation masks (green overlay) with coverage percentages, where the benchmark coverage at $s=1$ is 68\%. The algorithm demonstrates strong invariance to saturation perturbations across the entire range from completely desaturated to highly oversaturated images.}
\label{fig:saturation_progression}
\end{figure*}

\begin{figure*}[t!]
  \centering
  \includegraphics[width=0.95\linewidth]{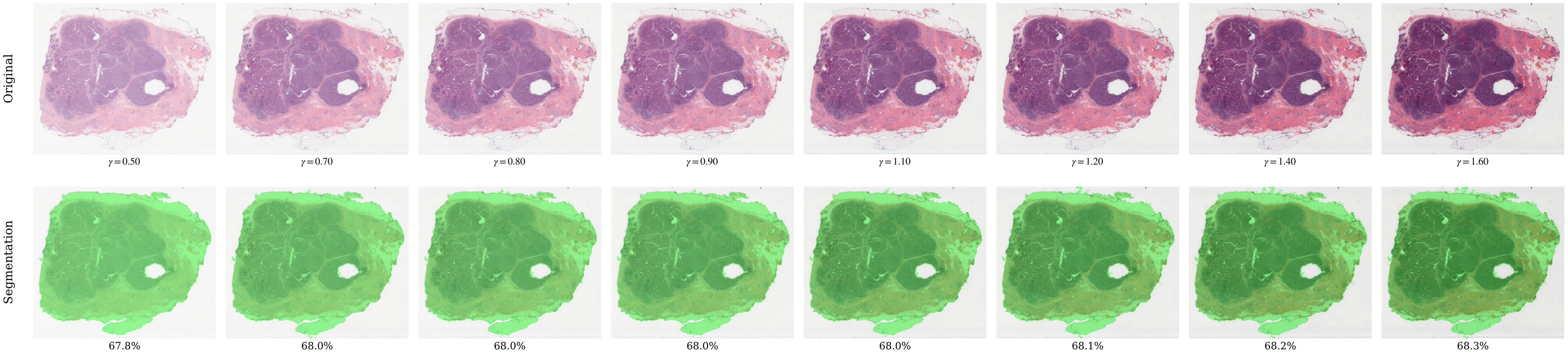}
  \caption{Gamma correction progression gallery demonstrating segmentation robustness across gamma values $\gamma \in [0.50, 1.60]$, where $\gamma < 1.0$ brightens shadows and $\gamma > 1.0$ darkens midtones. Top row: original perturbed images with gamma parameters shown below. Bottom row: corresponding tissue segmentation masks (green overlay) with coverage percentages, where the benchmark coverage at $\gamma=1$ is 68\%. The algorithm maintains stable segmentation performance across the tested gamma range.}
  \label{fig:gamma_progression}
\end{figure*}

\subsection{Robustness Analysis}
\label{subsec:robustness_analysis}
To simulate scanner-specific variation, the robustness of the proposed method was assessed by applying controlled photometric perturbations to WSIs at the highest resolution level. The resulting segmentation stability was analyzed after downsampling, allowing systematic assessment of sensitivity to brightness, saturation, and gamma variations.

To enable benchmarking, this robustness analysis is conducted on a publicly available WSI of an H\&E-stained breast cancer slide from the Digital Slide Archive, as described in Section~\ref{subsec:data_digitalSlideArchive}. The selected slide exhibits heterogeneity since it contains hematoxylin-stained purple nuclei, eosin-stained pink stromal regions, and white, optically transparent adipose tissue.

For the robustness analysis, the preprocessing step described in Section~\ref{subsec:robustification} is neglected such that $\mathbf{I}' = \mathbf{I}$.

The robustness of the tissue segmentation algorithm to the three photometric perturbation parameters brightness ($b$), saturation ($s$), and gamma ($\gamma$) are systematically evaluated using three-dimensional robustness surfaces presented in Fig.~\ref{fig:3d_robustness_surfaces}. In these visualizations, the $x$ and $y$ axes represent two perturbation parameters varied simultaneously, while the $z$-axis quantifies the resulting tissue coverage (expressed as a percentage of the total image area). A horizontal reference plane (depicted in gray) indicates the baseline tissue coverage obtained under nominal conditions ($b=1.0$, $s=1.0$, $\gamma=1.0$), i.e., without applied photometric perturbations.

Analysis of the robustness surfaces reveals characteristic sensitivity patterns. Fig.~\ref{fig:3d_surface_bright_sat} and Fig.~\ref{fig:3d_surface_bright_gamma} demonstrate a distinct degradation in segmentation performance when brightness is increased above the baseline ($b>1.0$). In contrast, the method exhibits good robustness to variations in saturation ($s \neq 1.0$) and gamma ($\gamma \neq 1.0$). Fig.~\ref{fig:3d_surface_sat_gamma} depicts the joint influence of gamma and saturation perturbations, where the robustness surface exhibits minimal deviation.
To quantify the joint-parameter distributions of sensitivities across different perturbation modes, Fig.~\ref{fig:sensitivity} presents violin plots showing the absolute coverage deviations for all three pairwise parameter interactions ($b \times s$, $b \times \gamma$, and $\gamma \times s$). These distributions reveal that brightness-coupled perturbations consistently produce the largest deviations, where the combination of increased brightness and reduced saturation ($b>1.0$, $s<1.0$) shows particularly unfavorable behavior (Fig.~\ref{fig:3d_surface_bright_sat}).

The isolated effects of individual perturbation parameters are examined in detail through parametric sweep analyses. Fig.~\ref{fig:brightness_progression} illustrates tissue coverage as a function of brightness scaling, Fig.~\ref{fig:saturation_progression} depicts the response to saturation modulation, and Fig.~\ref{fig:gamma_progression} characterizes the gamma-dependent behavior. These single-parameter analyses reveal that segmentation quality begins to degrade at brightness values $b \geq 1.3$. In contrast, the PEMOG algorithm maintains stable performance across the full range of tested saturation and gamma values.

\section{Discussion}
This section interprets the quantitative and qualitative evaluation results and examines the robustness, computational efficiency, and limitations of the proposed PEMOG pipeline in comparison with supervised and unsupervised tissue segmentation approaches. Across diverse datasets, staining protocols, and organ types, the results consistently indicate that PEMOG provides accurate and stable tissue segmentation without requiring annotated training data.

\subsection{Quantitative Analysis}
The quantitative evaluation on annotated WSIs shows that PEMOG achieves the highest overall segmentation performance across the evaluated metrics despite the experimental setup favoring the supervised DL baseline.
The quantitative evaluation on annotated WSIs inherently favors the DL model, since it was trained, and likely partially overfitted, on this same dataset. Evidence of such overfitting is reflected in the reduced performance of the neural network on previously unseen data, as demonstrated in Fig.~\ref{fig:he_segmentation_comparison} and Fig.~\ref{fig:ki67_segmentation_comparison}. In contrast, the proposed PEMOG method operates without any prior training and relies solely on explicit and mathematically transparent operations, thereby avoiding black box behavior. As a result, PEMOG can be directly applied to arbitrary whole slide images without retraining.

Given that the DL network was exposed to most of the evaluated WSIs during training and validation, superior average performance on this dataset would generally be expected. However, as shown in Table~\ref{tab:quantitative_analysis} and Table~\ref{tab:quantitative_analysis_compact}, PEMOG achieves higher average performance than the supervised DL approach and the strongest unsupervised comparator, EntropyMasker. In particular, PEMOG achieves the highest Dice score ($0.989 \pm 0.009$) and precision ($0.983 \pm 0.014$) while maintaining a near-perfect recall ($0.995 \pm 0.009$), indicating accurate boundary delineation and reliable tissue detection across the dataset. The consistently low standard deviations further suggest stable performance across heterogeneous WSIs. The high recall is primarily associated with a slight tendency toward oversegmentation, while exhibiting negligible undersegmentation. 

In addition, Fig.~\ref{fig:violin_quantitative_analysis} shows that PEMOG, particularly after parameter tuning, exhibits no outliers across the evaluated metrics, in contrast to the other compared methods.
Improved metric performance and alternative metric trade-offs, for example prioritizing precision over recall, could be achieved by adjusting the post-processing parameters for morphological opening and closing.

\subsection{Qualitative Analysis}
The qualitative scoring results in Table~\ref{tab:qualitative_results_summary} confirm the quantitative findings and provide additional insight into the practical segmentation behavior across staining protocols and organ types. 

The qualitative results verified the intended recall-oriented behavior of the pipeline. Across both staining protocols, undersegmentation is rare, while minor oversegmentation is occasionally observed, consistent with the high recall and slightly lower precision reported in the quantitative evaluation. This behavior is desirable in downstream computational pathology workflows, where preservation of all tissue regions is typically preferred over tissue loss. Overall, the qualitative assessment indicates that PEMOG provides robust and clinically acceptable segmentation across diverse staining conditions, with the majority of cases receiving the highest quality score.

\subsubsection{Generalization Across Staining Modalities}
For WSIs of H\&E-stained samples, PEMOG achieves consistently high scores with an aggregated mean of $4.78 \pm 0.41$, and the vast majority of cases rated as Score~5 (excellent segmentation) by all reviewers. This indicates that complete tissue coverage is reliably achieved with only minimal inclusion of non-target regions. The low inter-reviewer variability further suggests that segmentation quality is consistently perceived across clinical and technical observers.

For Ki-67-stained slides, a slight reduction in mean score ($4.65 \pm 0.62$) and an increased spread of ratings are observed. This reflects the inherently more challenging characteristics of Ki-67 staining, including reduced contrast, heterogeneous expression, and frequent preparation artefacts (such as included air bubbles). The occurrence of Score~0 cases appears only in WSIs of Ki-67-stained samples, highlighting that severe artefacts such as air bubbles can render certain regions non-assessable, independent of the segmentation method. An example is presented in Section~\ref{subsec:limitations}. Nevertheless, the predominance of Scores~4 and~5 indicates that PEMOG maintains high sensitivity to true tissue regions even under these challenging conditions.

In H\&E-stained slides, the observed undersegmentation of Otsu HSV, K-means, and the deep learning-based approach demonstrates a limited ability to capture weakly stained adipose tissue regions (Fig.~\ref{fig:he_segmentation_comparison}). This is likely because these methods primarily rely on the strong eosin-stained cytoplasm and hematoxylin-stained nuclei (expressed as pink and purple) that characterize the epithelial and stromal compartments in H\&E-stained tissue. It is important to note that the EMIT dataset consists solely of breast tissue slides, which often contain large adipose regions. Such regions exhibit intensity and color characteristics similar to the glass background, making tissue-background separation more challenging. In contrast, the EntropyMasker incorporates unwanted background artefacts, indicating a different behavior with reduced segmentation quality.

A similar pattern is observed for WSIs of Ki-67-stained slides. The Otsu HSV, K-means, and deep learning-based approaches again exhibit substantial undersegmentation and fail to detect weakly stained regions (Fig.~\ref{fig:ki67_segmentation_comparison}). This behavior arises because these methods primarily rely on the strong brown chromogenic signal of Ki-67-positive nuclei, while missing tissue areas characterized by weaker immunohistochemical expression and the more subtle hematoxylin counterstain of Ki-67-negative cells. In contrast, the EntropyMasker clearly oversegments and incorporates numerous background artefacts, whereas PEMOG remains effective despite the reduced overall contrast and color variability inherent to immunohistochemical Ki-67 staining.

Considering Fig.~\ref{fig:he_segmentation_comparison} and Fig.~\ref{fig:ki67_segmentation_comparison}, one might argue that additional morphological post-processing applied to the EntropyMasker method \citep{Song2023aae} would yield comparable performance. However, this assumption does not hold in all cases, as demonstrated in Fig.~\ref{fig:pemog_vs_entropy}. In this example, the EntropyMasker fails due to its two class thresholding strategy and despite additional post processing steps. The results highlight that multi-Otsu thresholding combined with geodesic reconstruction plays an essential role in improving segmentation quality.

\subsubsection{Generalization Across Organs}
The qualitative results across brain, breast, kidney, and lung WSIs, presented in Fig.~\ref{fig:tissue_segmentation_organs}, further suggest that the proposed pipeline generalizes beyond the breast tissue composition represented in EMIT. Since these organs cover a range of morphological structures and tissue densities, the results demonstrate that PEMOG is not tied to a single organ-specific tissue morphology.

\subsection{Runtime Analysis}
The near perfect linear scaling of PEMOG runtime with image size (Pearson correlation coefficient $r = 0.985$) indicates that computational cost is predictable and approximately proportional to input resolution, which is desirable for large scale cohort studies. Higher resolution levels increase computation time (Fig.~\ref{fig:pemog_resolution_scatter}), while potentially enabling finer tissue delineation due to the increased image detail. At the lowest resolution pyramid level, a mean runtime of under six seconds per slide on a single CPU core makes PEMOG practical for routine preprocessing without requiring specialised hardware. As shown in Fig.~\ref{fig:pemog_violin}, the entropy computation dominates the runtime, reflecting the inherently pixel-wise nature of local entropy estimation, which requires repeatedly scanning neighborhoods of pixels across the image. Consequently, targeted optimisation of this stage, for example through GPU acceleration or by reducing the entropy disk radius, would yield the largest performance gains. Given that PEMOG requires only a few seconds per WSI while removing large amounts of uninformative background, its computational cost is negligible for most practical workflows. 

\setcounter{figure}{14}
\begin{figure}[t!]
    \centering
    \captionsetup[subfigure]{
        labelformat=simple,
        labelsep=period,
        font=footnotesize,
        justification=centering
    }

    % ---------- Block heading: EntropyMasker ----------
    \noindent\color{gray}\makebox[\linewidth][l]{\textbf{EntropyMasker} \citep{Song2023aae}}\par
    \vspace{2pt}

    % Row 1
    \begin{subfigure}[t]{0.315\linewidth}
        \centering
        \includegraphics[width=\linewidth]{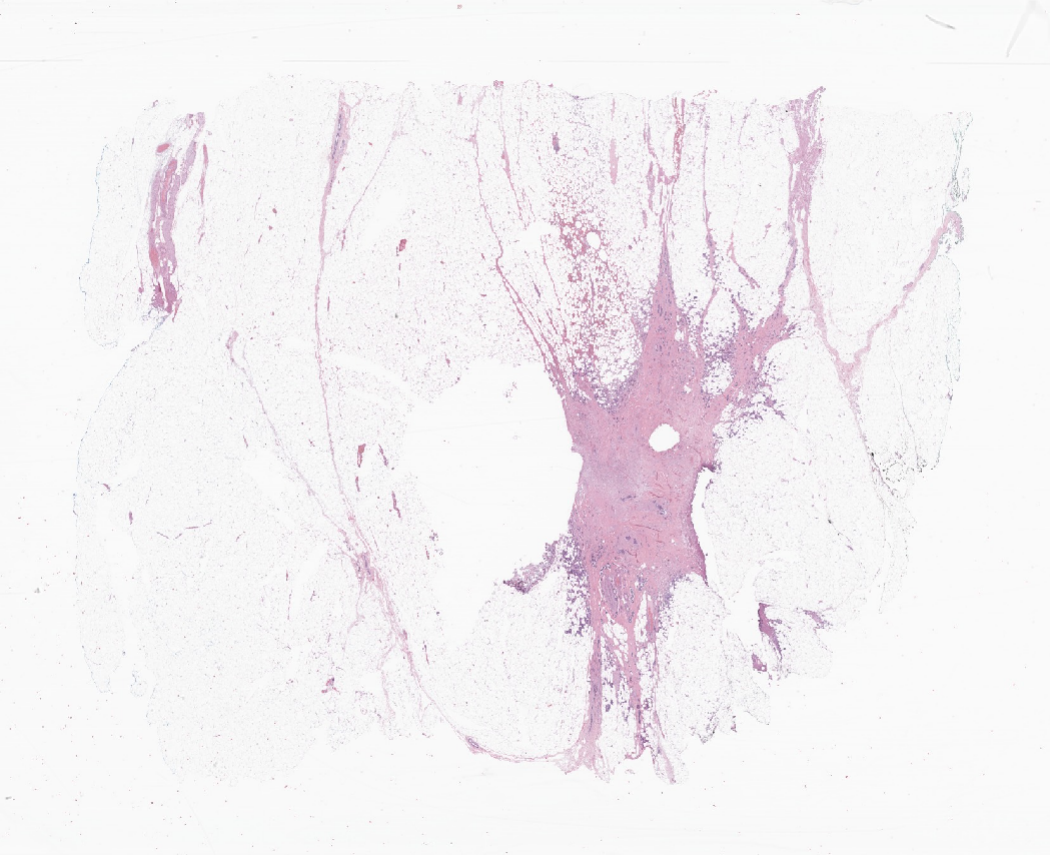}
        \caption{Input WSI}
        \label{fig:mc:ent:wsi}
    \end{subfigure}\hfill
    \begin{subfigure}[t]{0.315\linewidth}
        \centering
        \includegraphics[width=\linewidth]{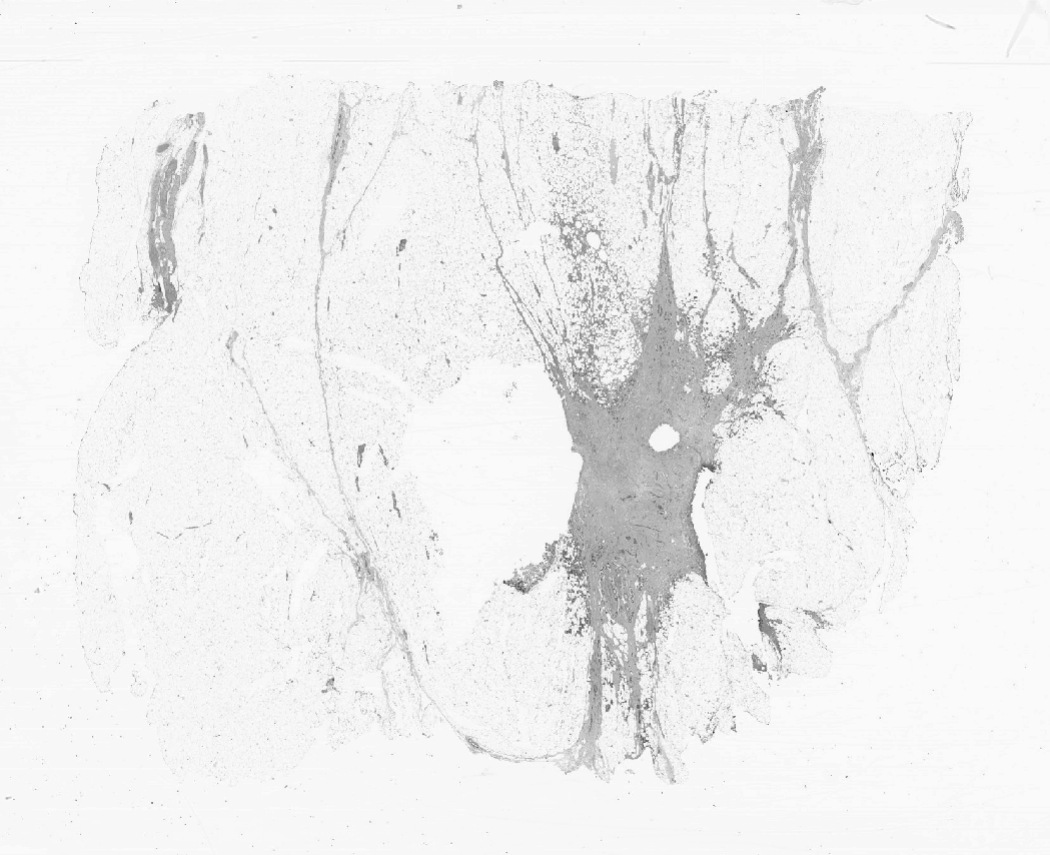}
        \caption{Grayscale}
        \label{fig:mc:ent:gray}
    \end{subfigure}\hfill
    \begin{subfigure}[t]{0.315\linewidth}
        \centering
        \includegraphics[width=\linewidth]{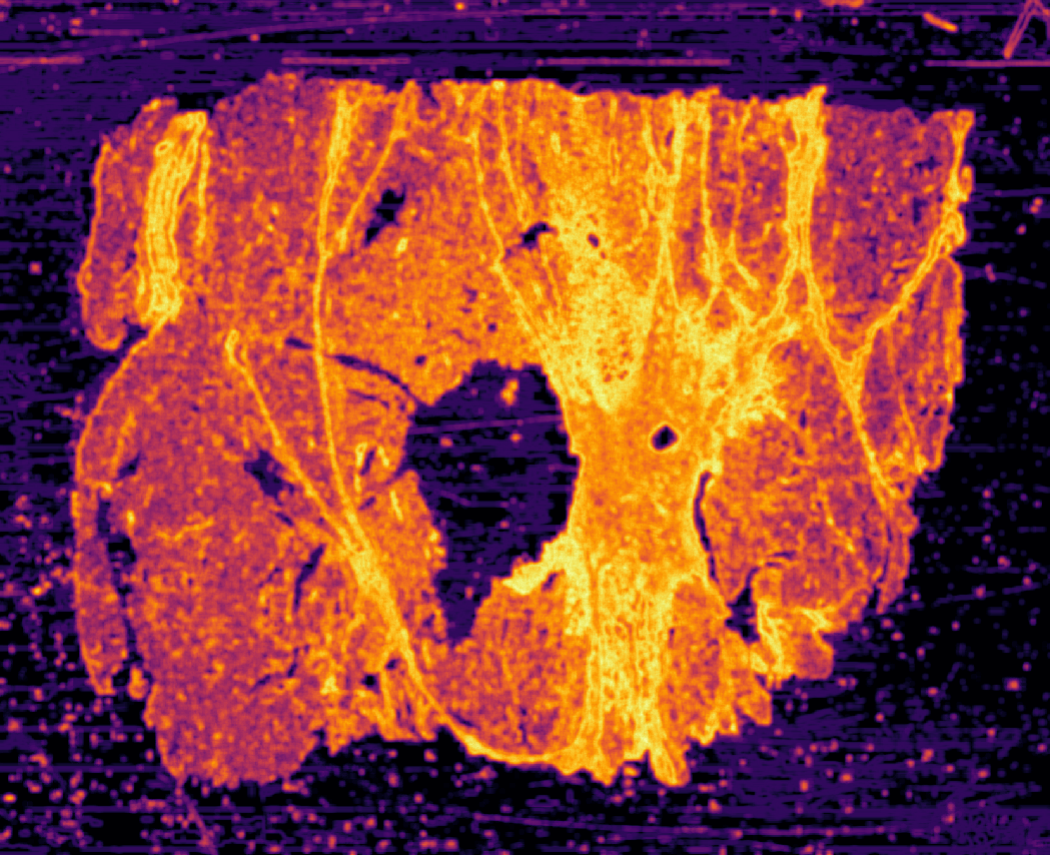}
        \caption{Local entropy}
        \label{fig:mc:ent:entropy}
    \end{subfigure}

    \vspace{4pt}

    % Row 2
    \begin{subfigure}[t]{0.315\linewidth}
        \centering
        \includegraphics[width=\linewidth]{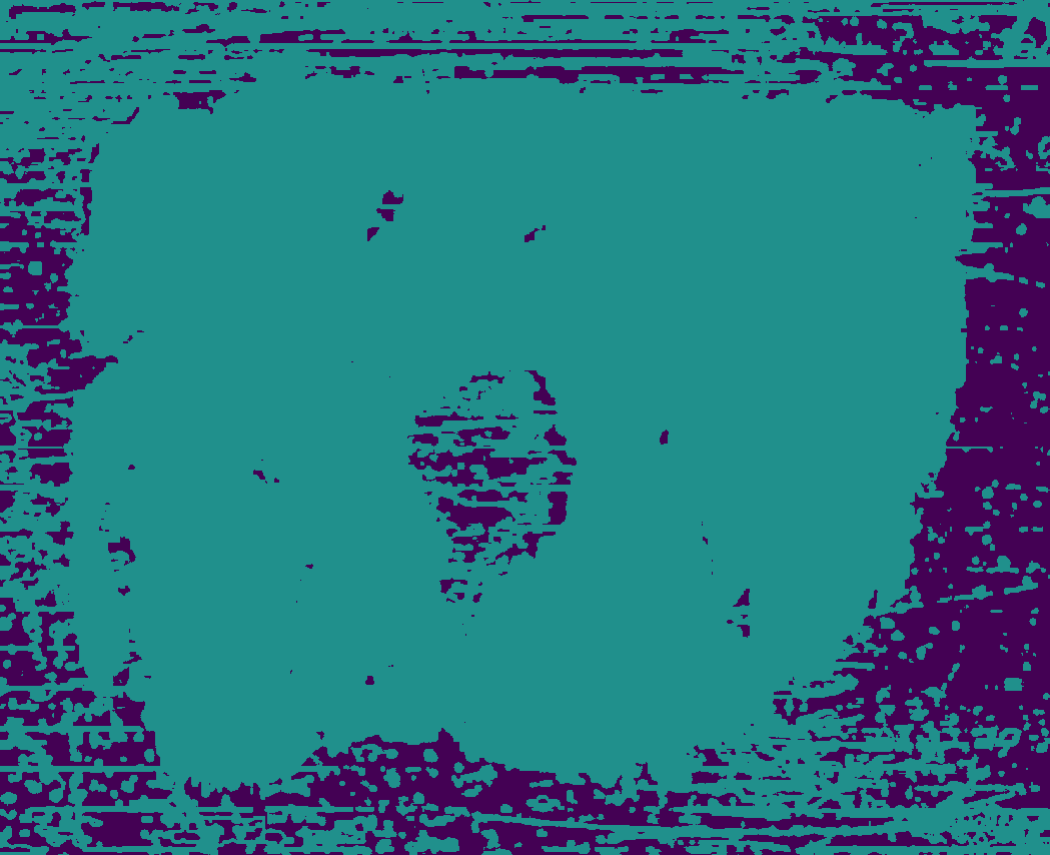}
        \caption{Histogram-valley thresholding (2 classes)}
        \label{fig:mc:ent:threshold}
    \end{subfigure}\hfill
    \begin{subfigure}[t]{0.315\linewidth}
        \centering
        \includegraphics[width=\linewidth]{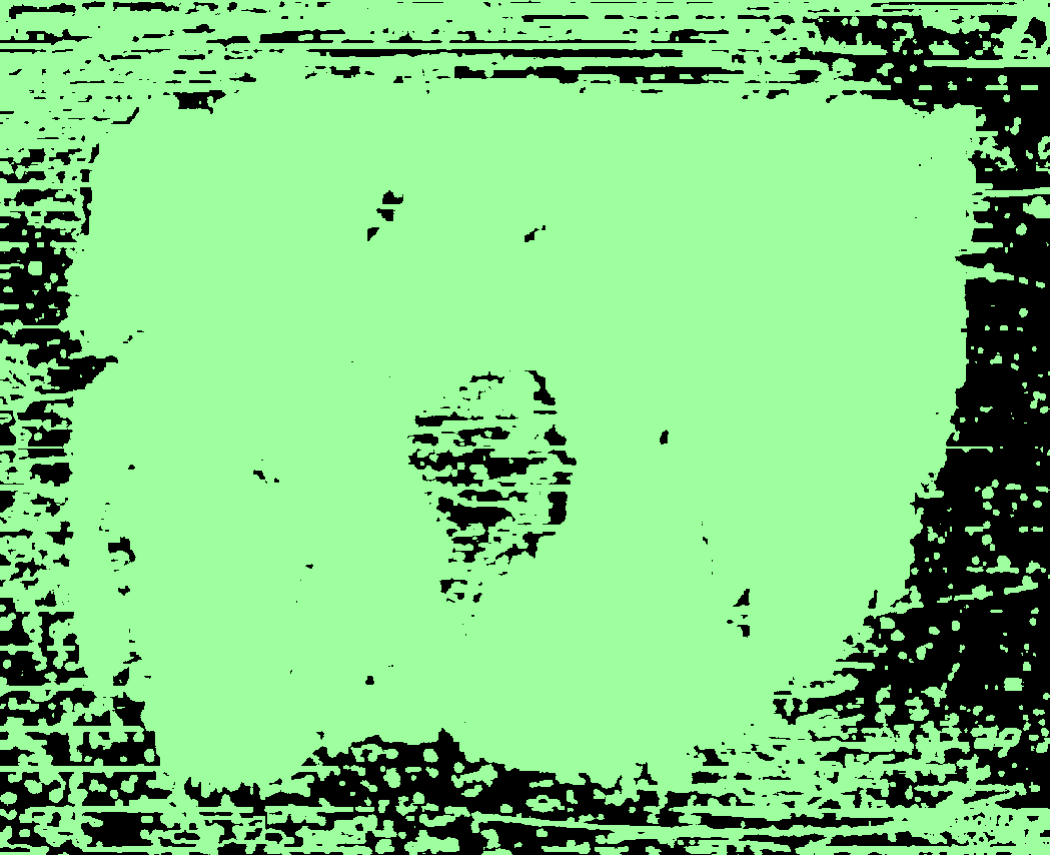}
        \caption{Binary mask}
        \label{fig:mc:ent:mask}
    \end{subfigure}\hfill
    \begin{subfigure}[t]{0.315\linewidth}
        \centering
        \includegraphics[width=\linewidth]{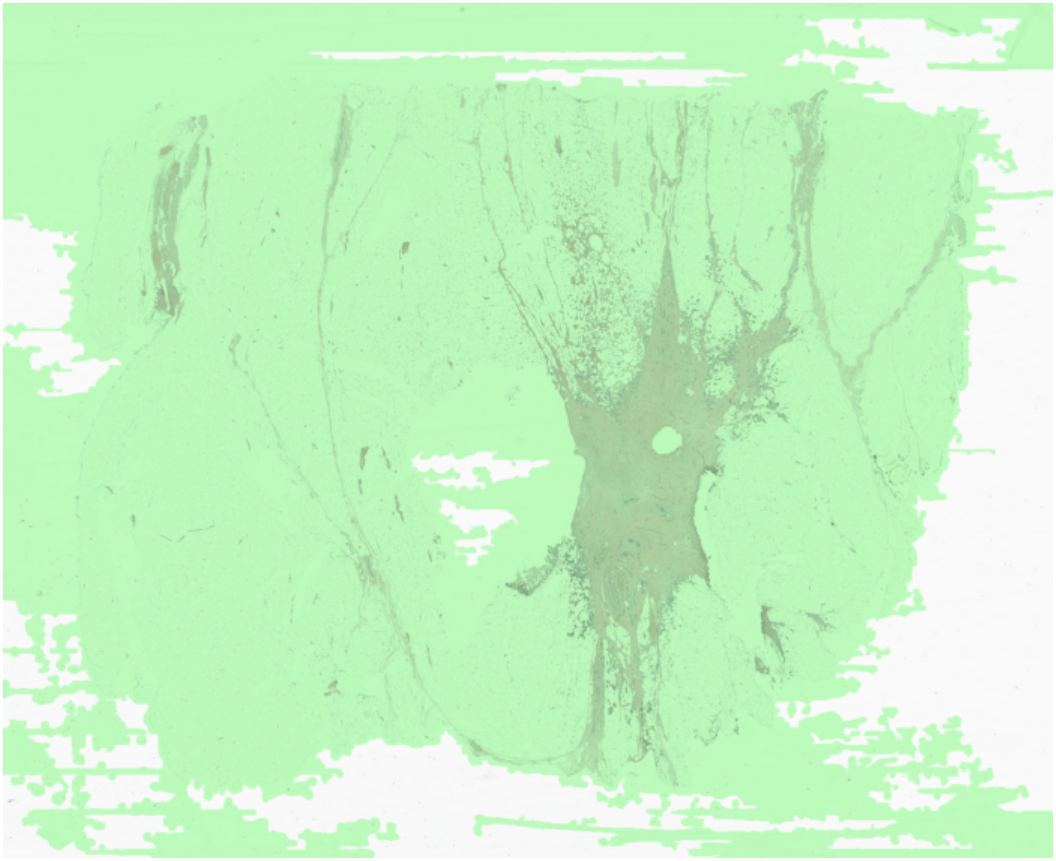}
        \caption{EntropyMasker + post-processing: overlay}
        \label{fig:mc:ent:overlay}
    \end{subfigure}

    % ---------- Visual separator ----------
    \vspace{8pt}

    \noindent\color{gray}\rule{\linewidth}{0.4pt}

    \vspace{6pt}

    % ---------- Block heading: PEMOG ----------
    \noindent\makebox[\linewidth][l]{\textbf{PEMOG} (proposed)}\par
    \vspace{2pt}

    % Row 3
    \begin{subfigure}[t]{0.315\linewidth}
        \centering
        \includegraphics[width=\linewidth]{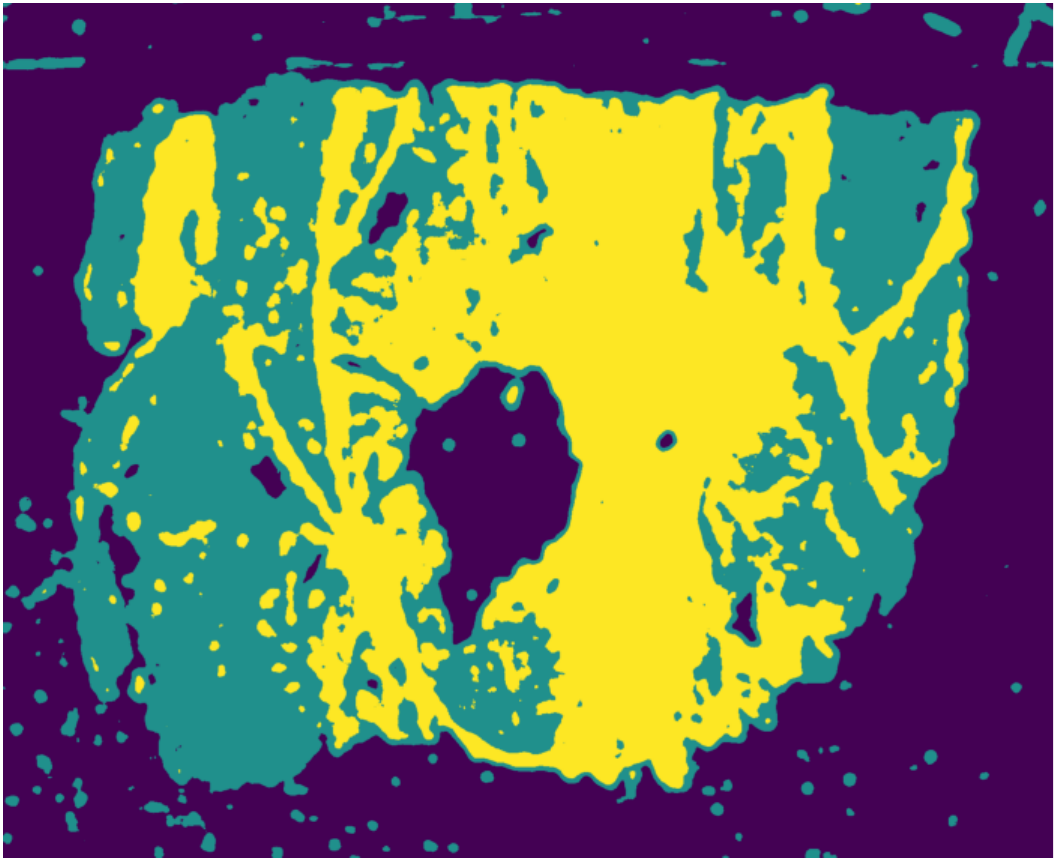}
        \caption{Multi-Otsu thresholding (3 classes)}
        \label{fig:mc:pemog:multiotsu}
    \end{subfigure}\hfill
    \begin{subfigure}[t]{0.315\linewidth}
        \centering
        \includegraphics[width=\linewidth]{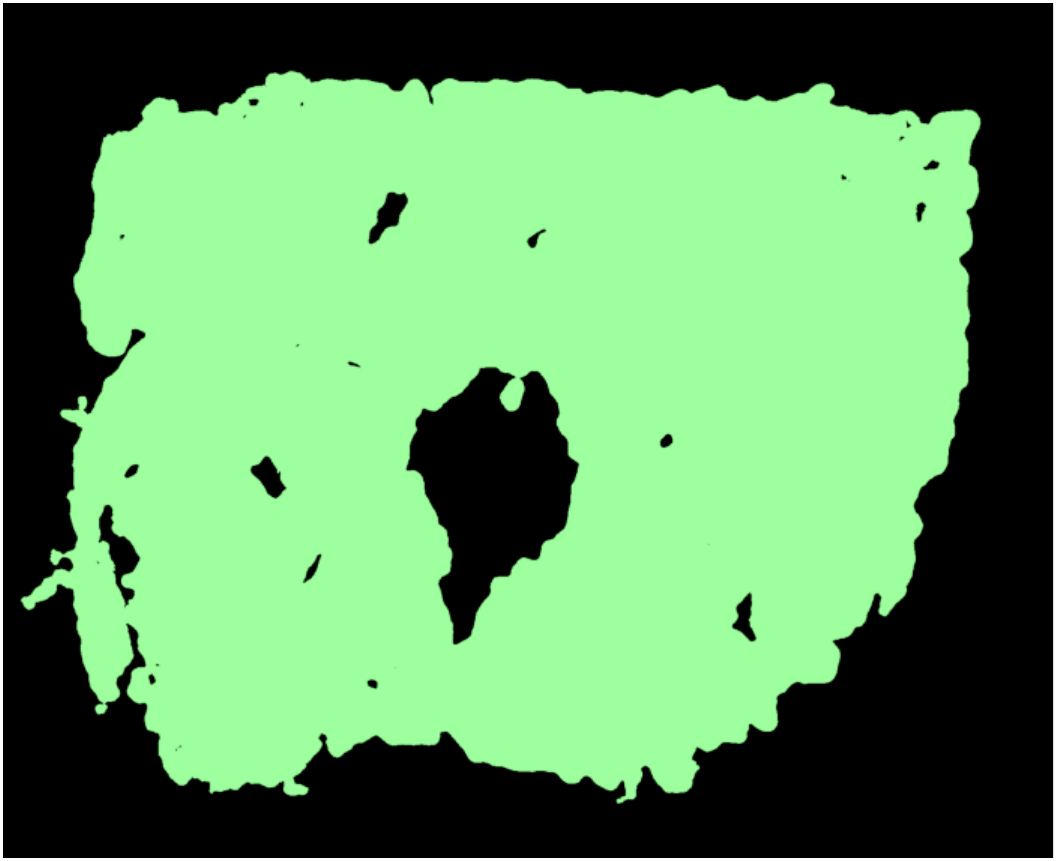}
        \caption{Geodesic reconstruction}
        \label{fig:mc:pemog:geodesic}
    \end{subfigure}\hfill
    \begin{subfigure}[t]{0.315\linewidth}
        \centering
        \includegraphics[width=\linewidth]{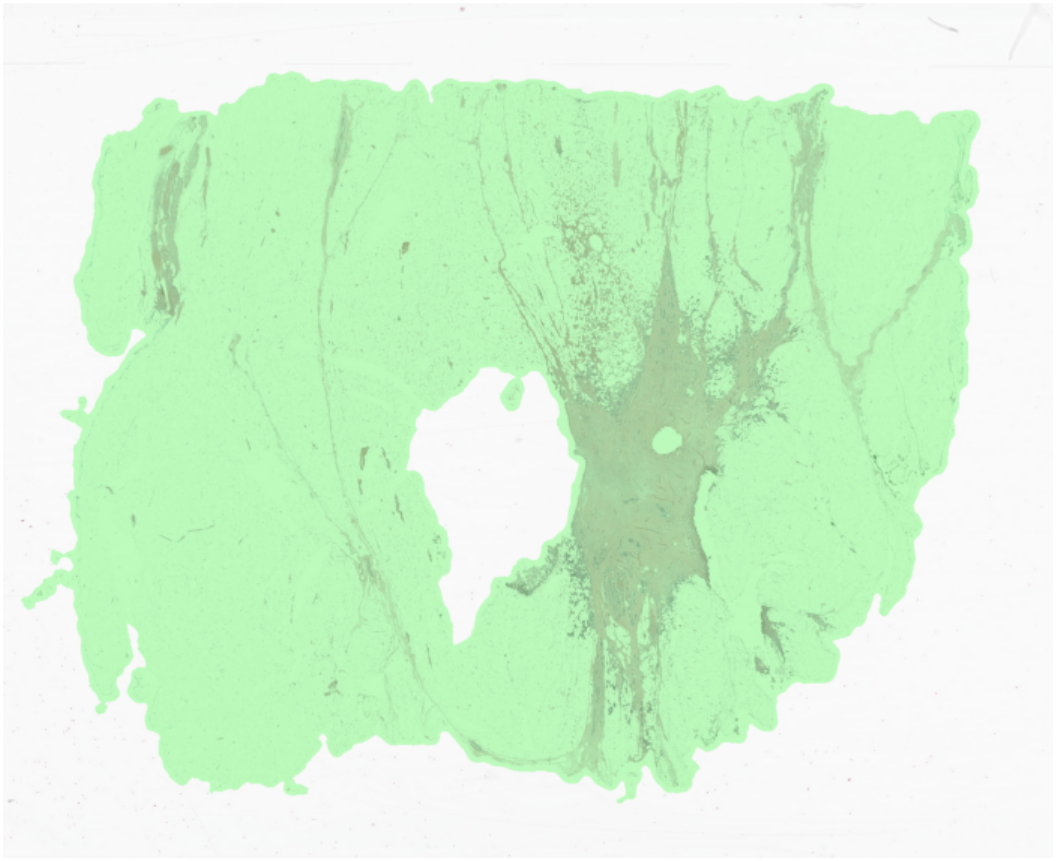}
        \caption{PEMOG: overlay}
        \label{fig:mc:pemog:overlay}
    \end{subfigure}

    \caption{
        Stepwise comparison of tissue segmentation pipelines on a representative
        H\&E whole slide image.
        \textbf{(a)--(f)} EntropyMasker \citep{Song2023aae}:
        (a) input WSI at the processing pyramid level,
        (b) luminance weighted grayscale conversion,
        (c) local entropy map with disk radius $r=5$,
        (d) two class entropy thresholding,
        (e) binary mask prior to morphological post-processing,
        and (f) final segmentation overlay.
        \textbf{(g)--(i)} PEMOG:
        (g) PCA entropy image partitioned into three classes via Multi-Otsu thresholding,
        (h) geodesic reconstruction from the high entropy seed class,
        and (i) final segmentation overlay, demonstrating improved boundary fidelity
        and reduced false positive tissue detection.
    }
    \label{fig:pemog_vs_entropy}
\end{figure}

\begin{figure*}[t!]
    \centering
    \newcommand{\imgheight}{3.0cm}
    % ---------- First row ----------
    \begin{subfigure}[t]{0.32\textwidth}
        \centering
        \includegraphics[
            width=\linewidth,
            height=\imgheight,
            keepaspectratio=false
        ]{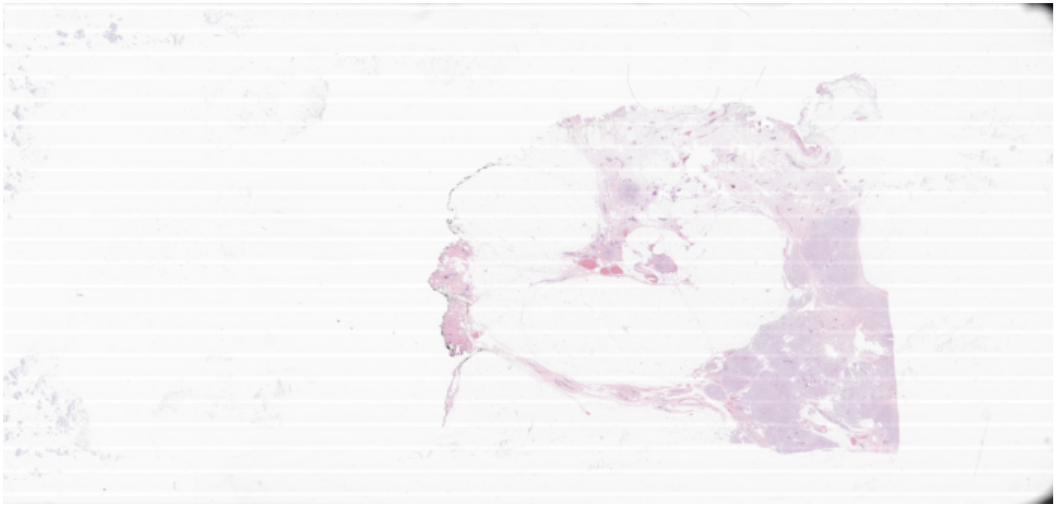}
        \caption{Original WSI}
        \label{fig:pemog:a}
    \end{subfigure}
    \hfill
    \begin{subfigure}[t]{0.32\textwidth}
        \centering
        \includegraphics[
            width=\linewidth,
            height=\imgheight,
            keepaspectratio=false
        ]{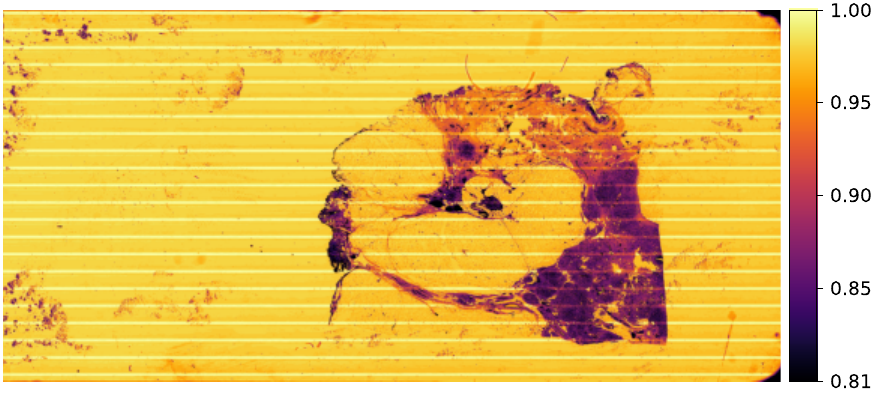}
        \caption{PC1 image}
        \label{fig:pemog:b}
    \end{subfigure}
    \hfill
    \begin{subfigure}[t]{0.32\textwidth}
        \centering
        \includegraphics[
            width=\linewidth,
            height=\imgheight,
            keepaspectratio=false
        ]{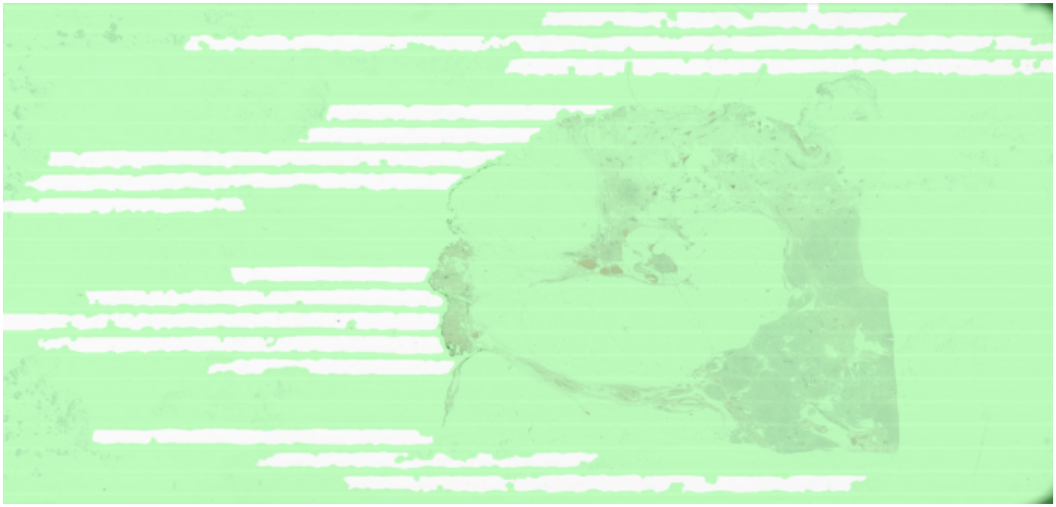}
        \caption{Segmentation overlay}
        \label{fig:pemog:c}
    \end{subfigure}

    \vspace{0.5em}
    % ---------- Second row ----------
    \begin{subfigure}[t]{0.32\textwidth}
        \centering
        \includegraphics[
            width=\linewidth,
            height=\imgheight,
            keepaspectratio=false
        ]{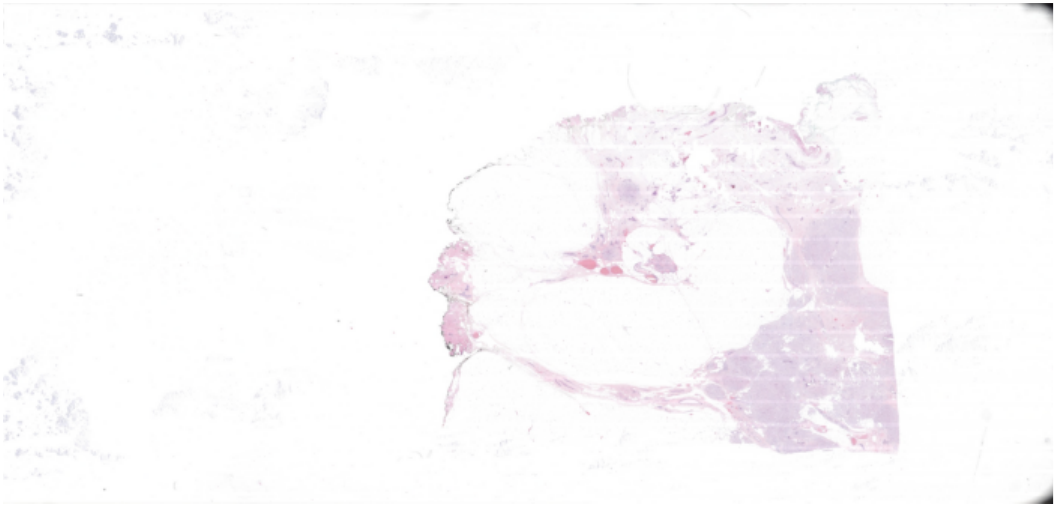}
        \caption{Photometrically adjusted WSI}
        \label{fig:pemog:d}
    \end{subfigure}
    \hfill
    \begin{subfigure}[t]{0.32\textwidth}
        \centering
        \includegraphics[
            width=\linewidth,
            height=\imgheight,
            keepaspectratio=false
        ]{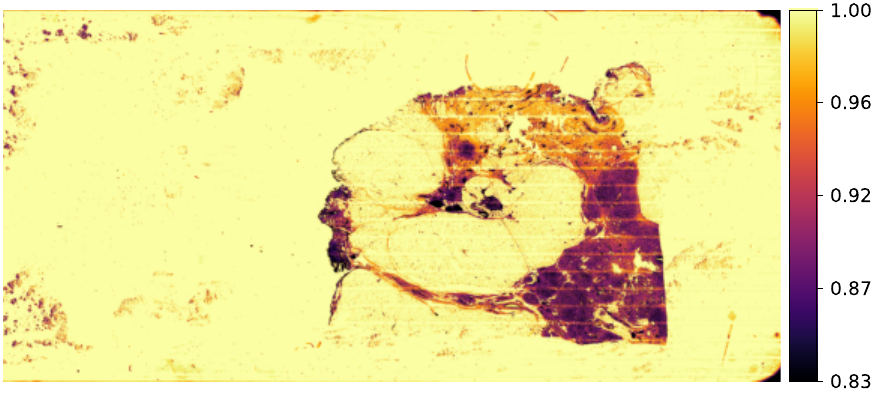}
        \caption{Adjusted PC1 image}
        \label{fig:pemog:e}
    \end{subfigure}
    \hfill
    \begin{subfigure}[t]{0.32\textwidth}
        \centering
        \includegraphics[
            width=\linewidth,
            height=\imgheight,
            keepaspectratio=false
        ]{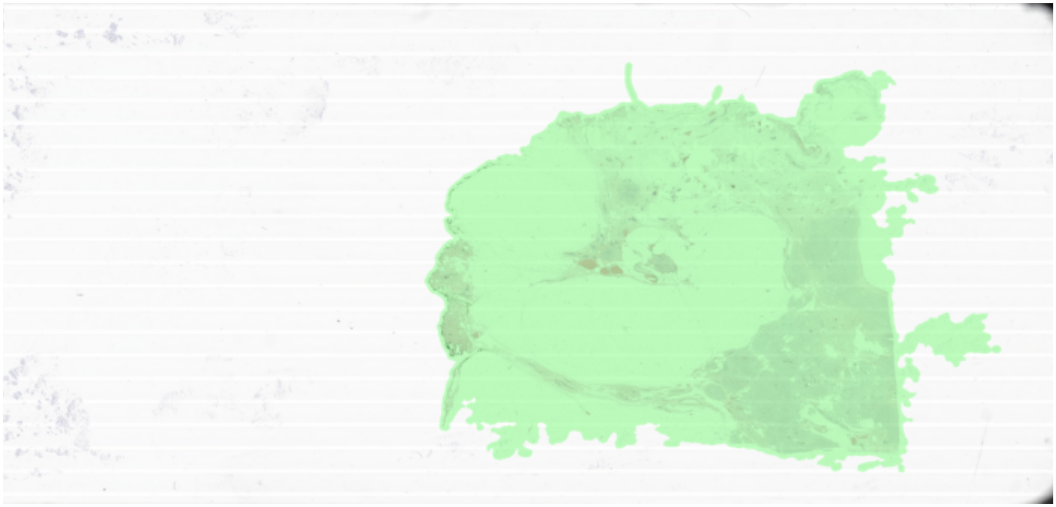}
        \caption{Adjusted segmentation overlay}
        \label{fig:pemog:f}
    \end{subfigure}
    \caption{Comparison of PEMOG segmentation before and after photometric preprocessing on a WSI affected by horizontal scanner artefacts and global intensity bias. The first row shows the original WSI and the corresponding PC1 image and segmentation overlay, whereas the second row shows the photometrically adjusted image $\mathbf{I}'$ and the resulting PC1 image and segmentation overlay. The preprocessing step improves suppression of scanner-induced artefacts and enhances tissue-background separation in the PC1 representation, resulting in more accurate tissue segmentation.}
    \label{fig:pemog_scanner_bias}
\end{figure*}

\begin{figure*}[b!]
    \centering
    \setlength{\tabcolsep}{2pt}
    \captionsetup[subfigure]{skip=2pt}

    \newcommand{\panelheight}{2.5cm}
    \newcommand{\panelwidth}{0.24\textwidth}

    \begin{tabular}{cccc}

    % ---------- First row ----------
    \begin{subfigure}[t]{\panelwidth}
        \centering
        \includegraphics[
            width=\linewidth,
            height=\panelheight,
            keepaspectratio=false
        ]{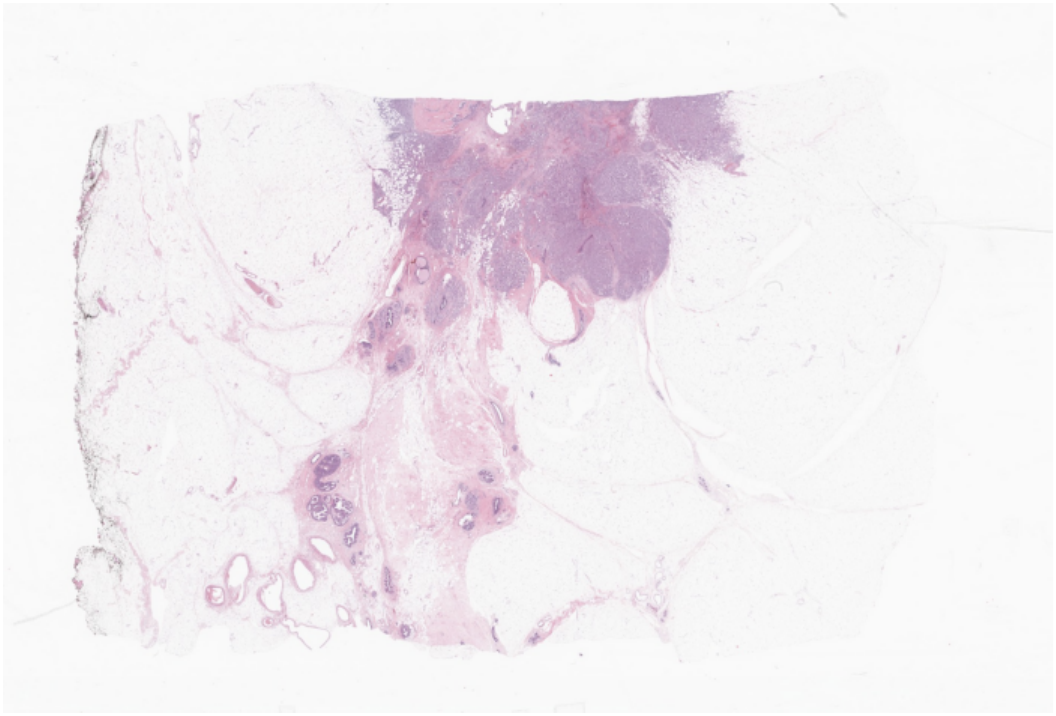}
        \caption{WSI (H\&E -- connected artefact)}
        \label{fig:lim:a}
    \end{subfigure}
    &
    \begin{subfigure}[t]{\panelwidth}
        \centering
        \includegraphics[
            width=\linewidth,
            height=\panelheight,
            keepaspectratio=false
        ]{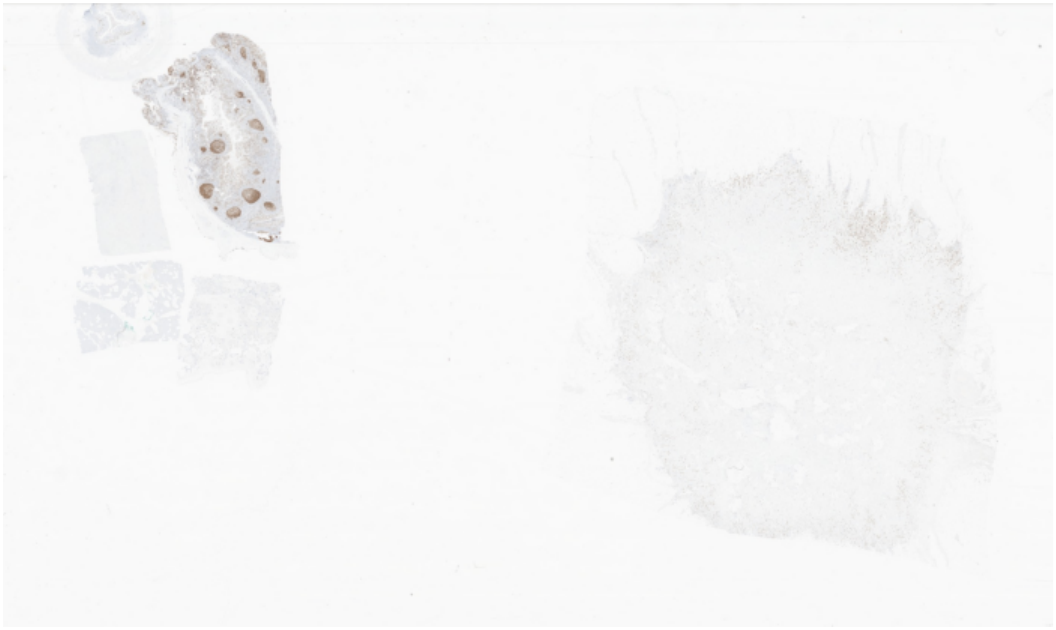}
        \caption{WSI (Ki-67 -- brightness saturation)}
        \label{fig:lim:b}
    \end{subfigure}
    &
    \begin{subfigure}[t]{\panelwidth}
        \centering
        \includegraphics[
            width=\linewidth,
            height=\panelheight,
            keepaspectratio=false
        ]{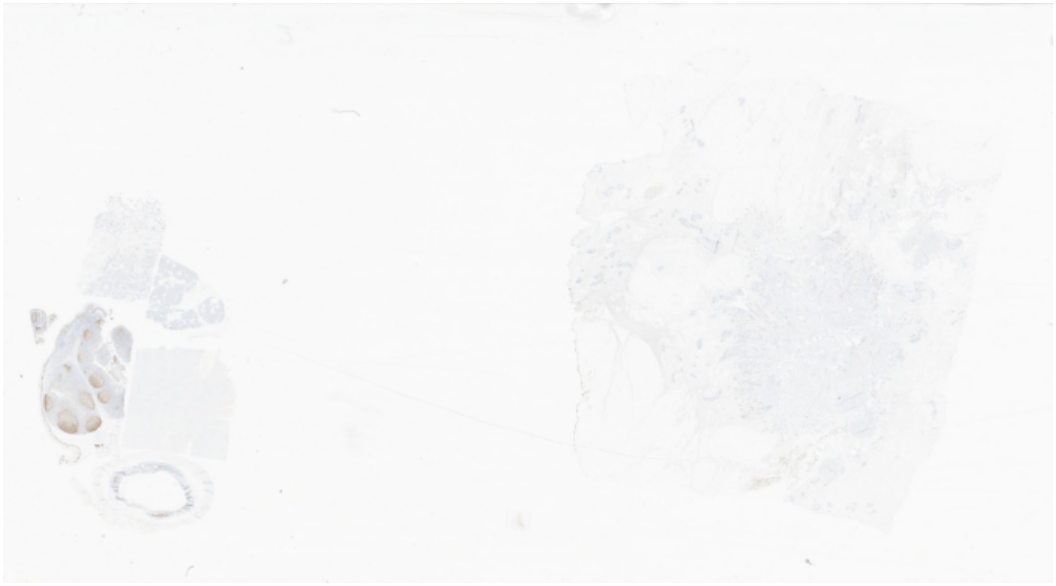}
        \caption{WSI (Ki-67 -- connected artefact)}
        \label{fig:lim:c}
    \end{subfigure}
    &
    \begin{subfigure}[t]{\panelwidth}
        \centering
        \includegraphics[
            width=\linewidth,
            height=\panelheight,
            keepaspectratio=false
        ]{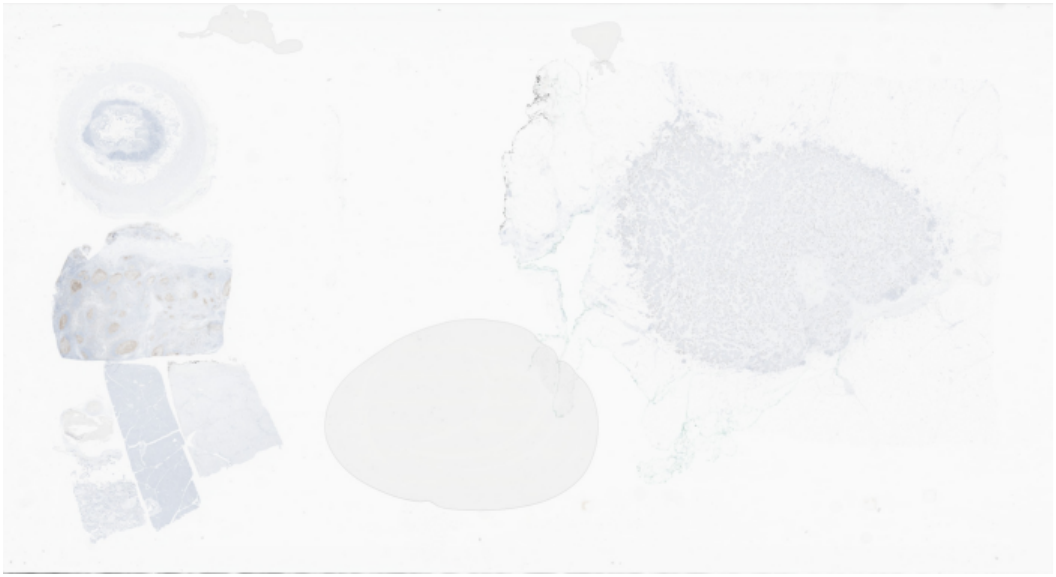}
        \caption{WSI (Ki-67 -- air bubble)}
        \label{fig:lim:d}
    \end{subfigure}

    \\[10pt]

    % ---------- Second row ----------
    \begin{subfigure}[t]{\panelwidth}
        \centering
        \includegraphics[
            width=\linewidth,
            height=\panelheight,
            keepaspectratio=false
        ]{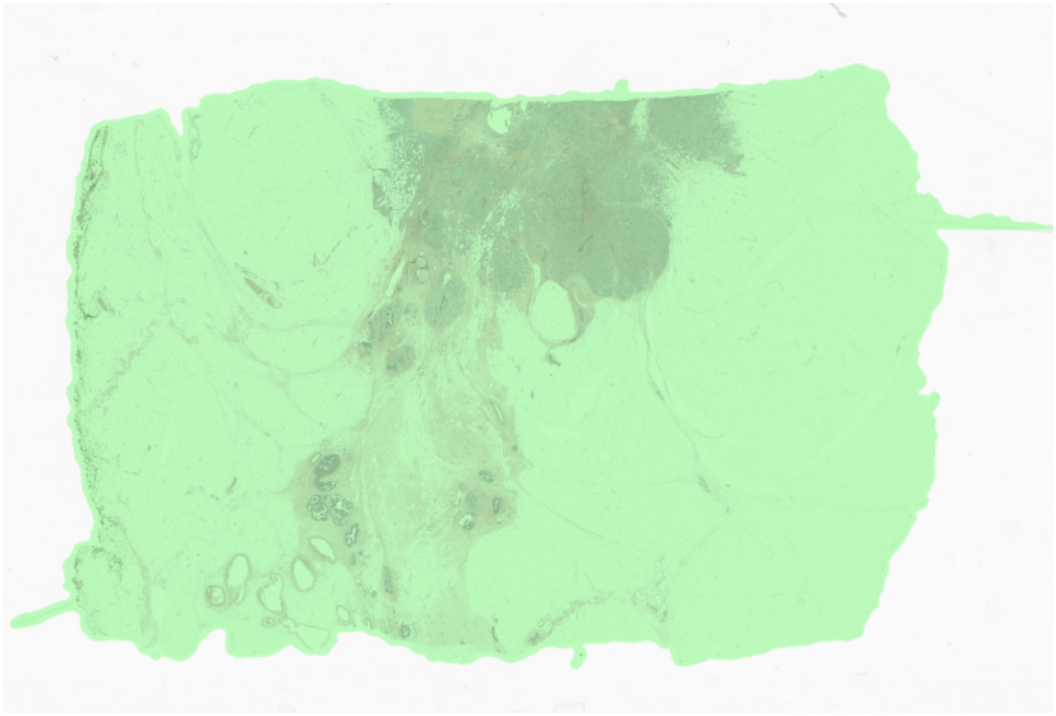}
        \caption{PEMOG segmentation mask}
        \label{fig:lim:e}
    \end{subfigure}
    &
    \begin{subfigure}[t]{\panelwidth}
        \centering
        \includegraphics[
            width=\linewidth,
            height=\panelheight,
            keepaspectratio=false
        ]{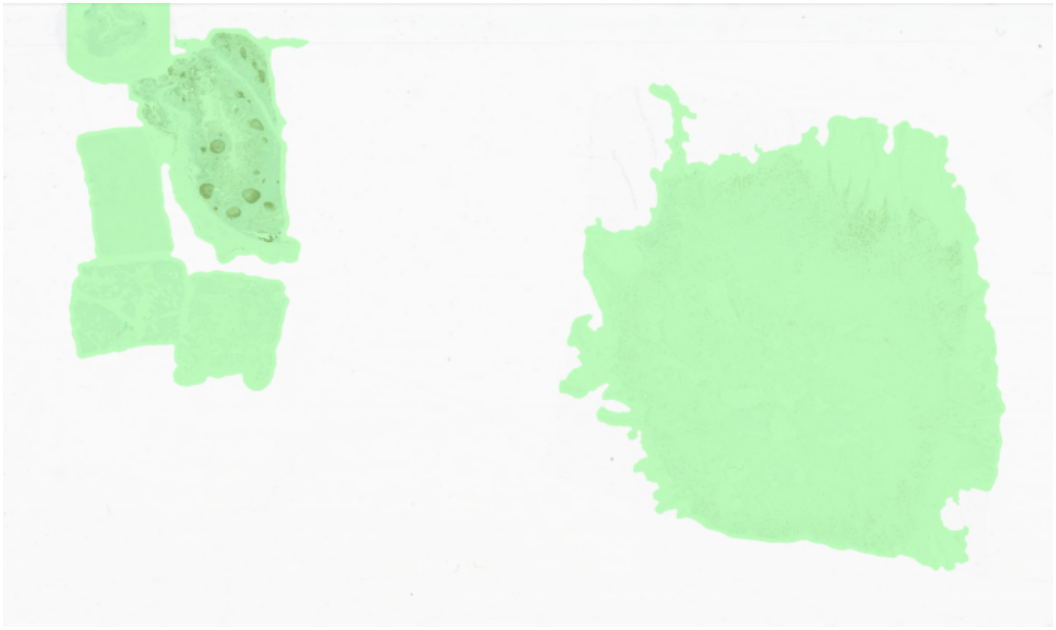}
        \caption{PEMOG segmentation mask}
        \label{fig:lim:f}
    \end{subfigure}
    &
    \begin{subfigure}[t]{\panelwidth}
        \centering
        \includegraphics[
            width=\linewidth,
            height=\panelheight,
            keepaspectratio=false
        ]{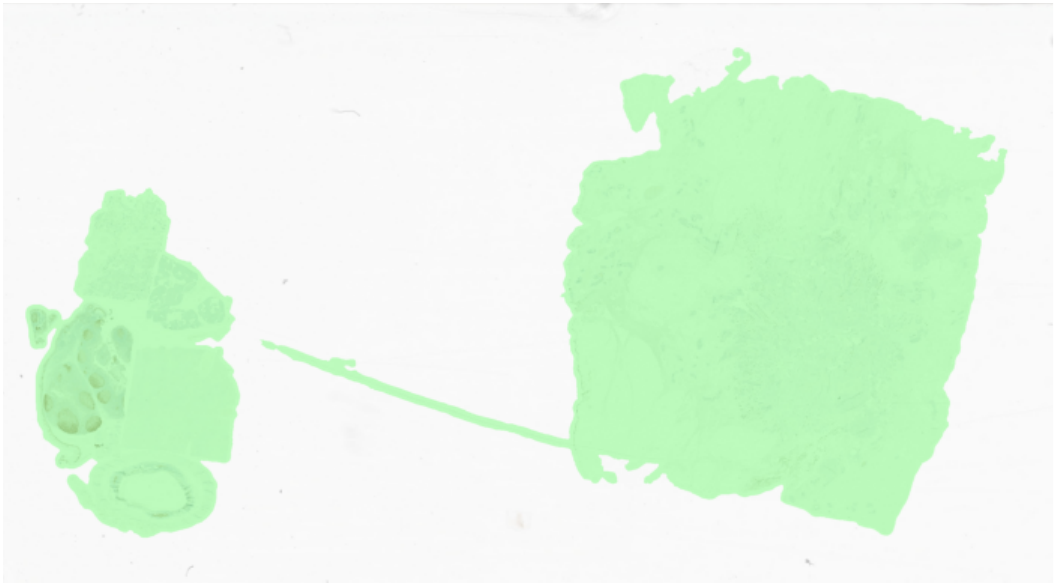}
        \caption{PEMOG segmentation mask}
        \label{fig:lim:g}
    \end{subfigure}
    &
    \begin{subfigure}[t]{\panelwidth}
        \centering
        \includegraphics[
            width=\linewidth,
            height=\panelheight,
            keepaspectratio=false
        ]{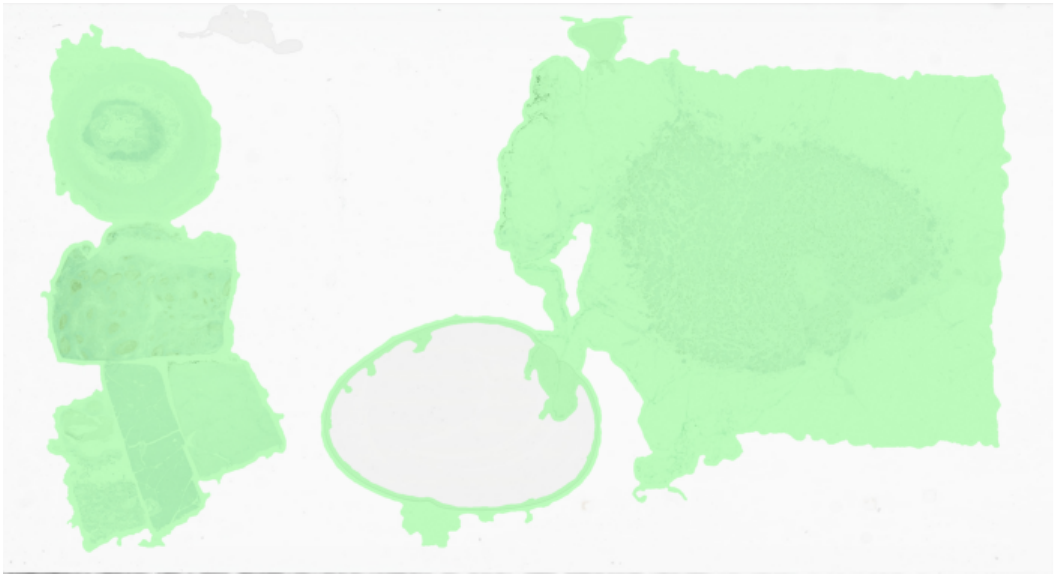}
        \caption{PEMOG segmentation mask}
        \label{fig:lim:h}
    \end{subfigure}

    \end{tabular}

    \caption{Representative failure cases of PEMOG tissue segmentation across H\&E and Ki-67 WSIs.
    \textbf{(a,e)}~A scanner artefact located along the tissue boundary is incorporated into the segmentation mask. The resulting oversegmentation remains spatially limited and has negligible influence on downstream analysis.
    \textbf{(b,f)}~Severe brightness saturation in a Ki-67 WSI causes adipose tissue intensities to become nearly identical to the background. As a result, tissue background contrast is substantially reduced in the PC1 and entropy space, leading to undersegmentation of weakly expressed tissue regions (qualitative score~3).
    \textbf{(c,g)}~A linear scanner artefact extending across a large background region is incorrectly segmented as tissue and becomes connected to the adjacent tissue fragment during geodesic reconstruction, resulting in oversegmentation of non-tissue background.
    \textbf{(d,h)}~An air bubble produces a spatially homogeneous PC1 response together with near-zero local entropy within its interior, making the region difficult to distinguish from the background. Only the bubble boundary, where optical discontinuities generate entropy, is incorrectly segmented as tissue.}
    \label{fig:pemog_limitations}
\end{figure*}

\subsection{Robustness Analysis}
The robustness analysis shows that the method is largely invariant to saturation and gamma perturbations, whereas increased brightness has a more evident negative effect. The selected breast cancer slide provides a particularly informative stress test because it contains adipose tissue, which is weakly expressed and therefore highly susceptible to photometric perturbations. Under extreme brightness-related perturbations, the segmentation algorithm fails to accurately detect adipose tissue regions, resulting in undersegmented tissue masks. However, the preprocessing step described in Section~\ref{subsec:robustification} is specifically designed to mitigate even substantial scanner-induced photometric distortions by adjusting the parameters $b$, $s$, and $\gamma$ and processing the augmented image $\mathbf{I}' \neq \mathbf{I}$ through the PEMOG pipeline. Fig.~\ref{fig:pemog_scanner_bias} illustrates a representative scanner-induced failure case and demonstrates how photometric preprocessing improves tissue-background separation and segmentation quality.

\subsection{Limitations}
\label{subsec:limitations}
Although PEMOG demonstrates robust segmentation performance across diverse WSIs, a small subset of samples exhibits characteristic failure cases arising from scanner artefacts, photometric distortions, and the propagation behavior of geodesic reconstruction. In particular, background structures located close to the tissue support region $\mathbf{G}$ may occasionally be incorporated into the segmentation mask during reconstruction and subsequent morphological post-processing. In addition, severe brightness saturation can substantially reduce tissue-background contrast, particularly in weakly stained adipose tissue regions, leading to local undersegmentation. Similar limitations are observed in WSIs containing large air bubbles, where the altered image appearance interferes with reliable tissue detection and segmentation. However, such severe acquisition and preparation artefacts generally reduce the diagnostic and computational usability of the affected regions independent of the segmentation method itself. Representative examples of these limitations are shown in Fig.~\ref{fig:pemog_limitations}.

While the method demonstrates strong robustness to saturation and gamma variations, extreme increases in brightness can lead to performance degradation, primarily affecting adipose tissue segmentation, as discussed in Section~\ref{subsec:robustness_analysis}.

The morphological operations inherently favor sensitivity over specificity, resulting in high recall with marginally reduced precision. This trade-off reflects the smoothing characteristics of morphological post-processing while preserving high overall accuracy and specificity. These metrics can be further tuned by adjusting morphological operation parameters to favor either higher recall (more inclusive segmentation) or higher precision (stricter artifact suppression).

\section{Conclusion}

This work introduces PEMOG, a fully unsupervised framework for tissue segmentation of whole-slide images that does not require manual annotations. The method enables robust separation of tissue and background while preserving low-contrast tissue regions that are challenging for existing approaches to segment.

Experiments across multiple tissue types, staining protocols, and organs demonstrate strong generalizability, including difficult adipose-rich specimens. Robustness analyses further confirm stable segmentation performance under controlled photometric perturbations, indicating resilience to scanner variability and staining heterogeneity.

Compared with classical unsupervised techniques and supervised deep learning approaches, PEMOG achieves competitive or superior segmentation performance while avoiding the need for annotated training data. The framework consistently achieves high accuracy and recall while maintaining interpretability and computational efficiency.

Summarized, PEMOG provides a reliable and mathematically transparent preprocessing step for large-scale digital pathology pipelines, particularly in settings where annotation resources are limited and robust generalization across heterogeneous datasets is required.

\section*{Acknowledgments}
This work was supported by Samarbeidsorganet, the regional cooperation body for education, research, and innovation between the Central Norway Regional Health Authority (Helse Midt-Norge RHF) and universities in the region, under grant numbers 2024/882-12173/2024 (Postdoctoral Fellowship) and 2024/882-12274/2024 (Project Funding), as part of the project `Using AI for more personalized treatment approaches in breast cancer: the EMIT trial'. We also thank Melinda Lillesand at Stavanger University Hospital for assistance with scanning the EMIT material.

The authors acknowledge TCIA for hosting the imaging datasets used in this study. Several datasets were originally generated by the Clinical Proteomic Tumor Analysis Consortium (CPTAC) and the Cancer Moonshot Biobank, and are made publicly available through TCIA in accordance with their respective data usage policies under the \href{https://creativecommons.org/licenses/by/3.0/}{CC BY 3.0 license}.

In addition, some results presented in this study are based on data generated by the TCGA Research Network (\url{https://www.cancer.gov/tcga}).

\section*{Ethical Statement}
Use of the EMIT dataset was approved by the Regional Committees for Medical and Health Research Ethics (REK 2017/2180), Norway. Participating patients signed informed consents approved by Regional Committees for Medical and Health Research Ethics, before study specific analyses were performed. The EMIT dataset presented in this article is not readily available because the dataset generated and/or analyzed is not publicly available according to the ethical approval for the study. Requests to access the dataset should be directed to Bjørn Naume, email \url{BNA@ous-hf.no}.

\bibliographystyle{elsarticle-harv}%% .bst file
\bibliography{references_zotero, references}%% <=== change this to name of your bib file
%\clearpage

%%%  APPENDICES  %%%%%%%%%%%%%%%%%%%%%%%%%%%%%%%%
\appendix
\section{Tables}
\begin{table}[htbp]
\centering
\caption{Standard parameter configuration of the PEMOG tissue segmentation pipeline, demonstrating robust performance across diverse staining conditions and specimen types.}
\label{tab:pemog_parameters}

\renewcommand{\arraystretch}{1.6}
\setlength{\tabcolsep}{6pt}

\begin{tabular}{|l|l|l|}
\hline
\textbf{Stage} & \textbf{Parameter} & \textbf{Default} \\
\hline
Entropy
& $r_E$ & 11 \\
\hline
Multi-Otsu Thresholding & $L$ & 256 \\
\hline
Morphological Post-Processing
& $r_B$ & 2 \\
& $A_{\min} / N$ & $5 \times 10^{-4}$ \\
& $H_{\min} / N$ & $5 \times 10^{-3}$ \\
\hline
Edge Artefacts
& $\theta$ & 0.05 \\
\hline
Augmentation (Optional)
& $b$ & 1.0 (identity)\\
& $s$ & 1.0 (identity)\\
& $\gamma$ & 1.0 (identity)\\
\hline
\end{tabular}

\vspace{0.5ex}
\raggedright
\end{table}

\end{document}